\pdfoutput=1
\def\arxivbuild{}
\documentclass[10pt,twocolumn,letterpaper]{article}

  \usepackage[pagenumbers]{cvpr}
  \def\fullbuild{}

\input{preamble}

\ifdefined\fullbuild\else\usepackage{xr-hyper}\fi
\definecolor{cvprblue}{rgb}{0.21,0.49,0.74}
\usepackage[pagebackref,breaklinks,colorlinks,allcolors=cvprblue]{hyperref}
\makeatletter
\def\crossdoc@ext{\externaldocument[][nocite]}
\newcommand{\crossdocument}[2]{\def\crossdoc@pdf{#2}\@for\crossdoc@f:=#1\do{%
  \ifx\crossdoc@first\@undefined\let\crossdoc@first\crossdoc@f\fi
  \ifx\crossdoc@done\relax\else\IfFileExists{\crossdoc@f.aux}{%
    \expandafter\crossdoc@ext\expandafter{\crossdoc@f}[\crossdoc@pdf]\let\crossdoc@done\relax}{}\fi}%
  \ifx\crossdoc@done\relax\else\typeout{No file \crossdoc@first.aux.}\fi}
\ifdefined\fullbuild\else\ifdefined\suppbuild
  \crossdocument{build/main,main,output}{main.pdf}
\else
  \crossdocument{build/supp,supp}{supp.pdf}
\fi\fi
\makeatother

\newcommand{\method}{OrthoDiT\xspace}
\newcommand{\dataset}{OrthoCities\xspace}

\xspaceaddexceptions{\,}

\newcommand{\numbuildings}{487{,}332\xspace}
\newcommand{\numcities}{12\xspace}
\newcommand{\numcountries}{5\xspace}
\newcommand{\numtrain}{462{,}091\xspace}
\newcommand{\numval}{13{,}848\xspace}
\newcommand{\numtest}{11{,}269\xspace}

\newcommand{\numregions}{2{,}672\xspace}

\newcommand{\pctflat}{13.7\,\%\xspace}
\newcommand{\pctbigthree}{68.4\,\%\xspace}

\newcommand{\numtestrelief}{8{,}340\xspace}  %

\newcommand{\numheldoutregions}{397\xspace}
\newcommand{\numheldoutper}{10\xspace}

\makeatletter
\newcommand{\res}[1]{%
  \@ifundefined{res@#1}%
    {\textcolor{red}{\texttt{??\detokenize{#1}}}%
     \PackageWarning{macros}{Unknown result key `\detokenize{#1}'}}%
    {\@nameuse{res@#1}}}
\makeatother

\newcommand{\alnmark}{\textsuperscript{$\ast$}\xspace}
\newcommand{\tighttable}{\renewcommand{\arraystretch}{0.92}\setlength{\aboverulesep}{0.25ex}\setlength{\belowrulesep}{0.35ex}}
\newcommand{\cbest}[1]{\textbf{#1}}
\newcommand{\csecond}[1]{\underline{#1}}
\definecolor{oursbg}{gray}{0.92}
\newcommand{\oursrow}{\rowcolor{oursbg}}
\newcommand{\pgap}[1]{{\scriptsize\textcolor{black!60}{(#1)}}}
\definecolor{grpA}{RGB}{230,159,0}
\definecolor{grpCGY}{RGB}{86,180,233}
\definecolor{grpMTL}{RGB}{0,158,115}
\definecolor{grpNRW}{RGB}{213,94,0}
\definecolor{grpCH}{RGB}{204,121,167}
\definecolor{grpCPT}{RGB}{0,114,178}
\newcommand{\grphead}[2]{\cellcolor{grp#1!45}#2}
\newcommand{\grpcell}[2]{\cellcolor{grp#1!22}#2}
\newcommand{\grpdot}[1]{\textcolor{grp#1}{\rule{1.2ex}{1.2ex}}\,}
\newcommand{\nogrpdot}{\hphantom{\rule{1.2ex}{1.2ex}\,}}

\newcommand{\R}{\mathbb{R}}

\DeclareMathOperator*{\argmin}{arg\,min}

\newcommand{\ptspred}{\hat{\mathcal{P}}}
\newcommand{\ptsref}{\mathcal{P}}
\newcommand{\nrmpred}{\hat{\mathcal{N}}}
\newcommand{\nrmref}{\mathcal{N}}
\newcommand{\ez}{\mathbf{e}_z}
\newcommand{\zshift}{d^{\ast}}
\newcommand{\ximg}{\mathbf{I}}
\newcommand{\xmask}{\mathbf{M}}
\newcommand{\cloud}{\mathbf{x}}
\newcommand{\npts}{N}
\newcommand{\base}{b}
\newcommand{\basehat}{\hat{b}}
\newcommand{\tokens}{\mathbf{F}}
\newcommand{\gemb}{\mathbf{g}}
\newcommand{\hmap}{\hat{H}}
\newcommand{\occmap}{\hat{O}}

\newcommand{\proj}{\pi}
\newcommand{\sxy}{\sigma_{xy}}
\newcommand{\mur}{\mu_{r}}
\newcommand{\sr}{\sigma_{r}}
\newcommand{\nblocks}{L}
\newcommand{\dmodel}{C}
\newcommand{\nheads}{n_h}

\expandafter\def\csname res@ablation_components/A/f1\endcsname{0.352}
\expandafter\def\csname res@ablation_components/A/f1-hi\endcsname{0.359}
\expandafter\def\csname res@ablation_components/A/f1-lo\endcsname{0.346}
\expandafter\def\csname res@ablation_components/A/height\endcsname{1.19}
\expandafter\def\csname res@ablation_components/A/height-hi\endcsname{1.23}
\expandafter\def\csname res@ablation_components/A/height-lo\endcsname{1.15}
\expandafter\def\csname res@ablation_components/A/kid\endcsname{61.0}
\expandafter\def\csname res@ablation_components/A/krd\endcsname{0.104}
\expandafter\def\csname res@ablation_components/A/orient\endcsname{8.9}
\expandafter\def\csname res@ablation_components/A/orient-hi\endcsname{9.0}
\expandafter\def\csname res@ablation_components/A/orient-lo\endcsname{8.8}
\expandafter\def\csname res@ablation_components/C-ft-B-ms/f1\endcsname{0.553}
\expandafter\def\csname res@ablation_components/C-ft-B-ms/f1-hi\endcsname{0.562}
\expandafter\def\csname res@ablation_components/C-ft-B-ms/f1-lo\endcsname{0.545}
\expandafter\def\csname res@ablation_components/C-ft-B-ms/height\endcsname{0.78}
\expandafter\def\csname res@ablation_components/C-ft-B-ms/height-hi\endcsname{0.81}
\expandafter\def\csname res@ablation_components/C-ft-B-ms/height-lo\endcsname{0.75}
\expandafter\def\csname res@ablation_components/C-ft-B-ms/kid\endcsname{19.5}
\expandafter\def\csname res@ablation_components/C-ft-B-ms/krd\endcsname{0.030}
\expandafter\def\csname res@ablation_components/C-ft-B-ms/orient\endcsname{5.7}
\expandafter\def\csname res@ablation_components/C-ft-B-ms/orient-hi\endcsname{5.8}
\expandafter\def\csname res@ablation_components/C-ft-B-ms/orient-lo\endcsname{5.5}
\expandafter\def\csname res@ablation_components/C-ft-B/f1\endcsname{0.517}
\expandafter\def\csname res@ablation_components/C-ft-B/f1-hi\endcsname{0.525}
\expandafter\def\csname res@ablation_components/C-ft-B/f1-lo\endcsname{0.510}
\expandafter\def\csname res@ablation_components/C-ft-B/height\endcsname{0.79}
\expandafter\def\csname res@ablation_components/C-ft-B/height-hi\endcsname{0.82}
\expandafter\def\csname res@ablation_components/C-ft-B/height-lo\endcsname{0.76}
\expandafter\def\csname res@ablation_components/C-ft-B/kid\endcsname{26.3}
\expandafter\def\csname res@ablation_components/C-ft-B/krd\endcsname{0.038}
\expandafter\def\csname res@ablation_components/C-ft-B/orient\endcsname{6.3}
\expandafter\def\csname res@ablation_components/C-ft-B/orient-hi\endcsname{6.4}
\expandafter\def\csname res@ablation_components/C-ft-B/orient-lo\endcsname{6.2}
\expandafter\def\csname res@ablation_components/C-ft/f1\endcsname{0.493}
\expandafter\def\csname res@ablation_components/C-ft/f1-hi\endcsname{0.501}
\expandafter\def\csname res@ablation_components/C-ft/f1-lo\endcsname{0.485}
\expandafter\def\csname res@ablation_components/C-ft/height\endcsname{0.88}
\expandafter\def\csname res@ablation_components/C-ft/height-hi\endcsname{0.91}
\expandafter\def\csname res@ablation_components/C-ft/height-lo\endcsname{0.85}
\expandafter\def\csname res@ablation_components/C-ft/kid\endcsname{24.6}
\expandafter\def\csname res@ablation_components/C-ft/krd\endcsname{0.035}
\expandafter\def\csname res@ablation_components/C-ft/orient\endcsname{6.4}
\expandafter\def\csname res@ablation_components/C-ft/orient-hi\endcsname{6.5}
\expandafter\def\csname res@ablation_components/C-ft/orient-lo\endcsname{6.3}
\expandafter\def\csname res@ablation_components/C/f1\endcsname{0.439}
\expandafter\def\csname res@ablation_components/C/f1-hi\endcsname{0.446}
\expandafter\def\csname res@ablation_components/C/f1-lo\endcsname{0.432}
\expandafter\def\csname res@ablation_components/C/height\endcsname{1.06}
\expandafter\def\csname res@ablation_components/C/height-hi\endcsname{1.10}
\expandafter\def\csname res@ablation_components/C/height-lo\endcsname{1.03}
\expandafter\def\csname res@ablation_components/C/kid\endcsname{33.4}
\expandafter\def\csname res@ablation_components/C/krd\endcsname{0.051}
\expandafter\def\csname res@ablation_components/C/orient\endcsname{7.4}
\expandafter\def\csname res@ablation_components/C/orient-hi\endcsname{7.5}
\expandafter\def\csname res@ablation_components/C/orient-lo\endcsname{7.2}
\expandafter\def\csname res@ablation_components/final/f1\endcsname{0.522}
\expandafter\def\csname res@ablation_components/final/f1-hi\endcsname{0.530}
\expandafter\def\csname res@ablation_components/final/f1-lo\endcsname{0.514}
\expandafter\def\csname res@ablation_components/final/height\endcsname{0.77}
\expandafter\def\csname res@ablation_components/final/height-hi\endcsname{0.80}
\expandafter\def\csname res@ablation_components/final/height-lo\endcsname{0.74}
\expandafter\def\csname res@ablation_components/final/kid\endcsname{25.0}
\expandafter\def\csname res@ablation_components/final/krd\endcsname{0.018}
\expandafter\def\csname res@ablation_components/final/orient\endcsname{5.2}
\expandafter\def\csname res@ablation_components/final/orient-hi\endcsname{5.3}
\expandafter\def\csname res@ablation_components/final/orient-lo\endcsname{5.1}
\expandafter\def\csname res@ablation_components_v2/D/f1\endcsname{0.362}
\expandafter\def\csname res@ablation_components_v2/D/f1-hi\endcsname{0.367}
\expandafter\def\csname res@ablation_components_v2/D/f1-lo\endcsname{0.358}
\expandafter\def\csname res@ablation_components_v2/D/height\endcsname{0.99}
\expandafter\def\csname res@ablation_components_v2/D/height-hi\endcsname{1.01}
\expandafter\def\csname res@ablation_components_v2/D/height-lo\endcsname{0.97}
\expandafter\def\csname res@ablation_components_v2/D/kid\endcsname{84.9}
\expandafter\def\csname res@ablation_components_v2/D/orient\endcsname{9.1}
\expandafter\def\csname res@ablation_components_v2/D/orient-hi\endcsname{9.2}
\expandafter\def\csname res@ablation_components_v2/D/orient-lo\endcsname{9.0}
\expandafter\def\csname res@ablation_components_v2/hcons/f1\endcsname{0.635}
\expandafter\def\csname res@ablation_components_v2/hcons/f1-hi\endcsname{0.641}
\expandafter\def\csname res@ablation_components_v2/hcons/f1-lo\endcsname{0.629}
\expandafter\def\csname res@ablation_components_v2/hcons/height\endcsname{0.73}
\expandafter\def\csname res@ablation_components_v2/hcons/height-hi\endcsname{0.75}
\expandafter\def\csname res@ablation_components_v2/hcons/height-lo\endcsname{0.71}
\expandafter\def\csname res@ablation_components_v2/hcons/kid\endcsname{13.9}
\expandafter\def\csname res@ablation_components_v2/hcons/orient\endcsname{3.9}
\expandafter\def\csname res@ablation_components_v2/hcons/orient-hi\endcsname{4.0}
\expandafter\def\csname res@ablation_components_v2/hcons/orient-lo\endcsname{3.8}
\expandafter\def\csname res@ablation_components_v2/ms/f1\endcsname{0.549}
\expandafter\def\csname res@ablation_components_v2/ms/f1-hi\endcsname{0.554}
\expandafter\def\csname res@ablation_components_v2/ms/f1-lo\endcsname{0.544}
\expandafter\def\csname res@ablation_components_v2/ms/height\endcsname{0.68}
\expandafter\def\csname res@ablation_components_v2/ms/height-hi\endcsname{0.70}
\expandafter\def\csname res@ablation_components_v2/ms/height-lo\endcsname{0.67}
\expandafter\def\csname res@ablation_components_v2/ms/kid\endcsname{19.4}
\expandafter\def\csname res@ablation_components_v2/ms/orient\endcsname{5.5}
\expandafter\def\csname res@ablation_components_v2/ms/orient-hi\endcsname{5.6}
\expandafter\def\csname res@ablation_components_v2/ms/orient-lo\endcsname{5.5}
\expandafter\def\csname res@ablation_components_v2/normal/f1\endcsname{0.518}
\expandafter\def\csname res@ablation_components_v2/normal/f1-hi\endcsname{0.524}
\expandafter\def\csname res@ablation_components_v2/normal/f1-lo\endcsname{0.513}
\expandafter\def\csname res@ablation_components_v2/normal/height\endcsname{0.73}
\expandafter\def\csname res@ablation_components_v2/normal/height-hi\endcsname{0.74}
\expandafter\def\csname res@ablation_components_v2/normal/height-lo\endcsname{0.71}
\expandafter\def\csname res@ablation_components_v2/normal/kid\endcsname{22.4}
\expandafter\def\csname res@ablation_components_v2/normal/orient\endcsname{5.1}
\expandafter\def\csname res@ablation_components_v2/normal/orient-hi\endcsname{5.1}
\expandafter\def\csname res@ablation_components_v2/normal/orient-lo\endcsname{5.0}
\expandafter\def\csname res@ablation_components_v2/relief/f1\endcsname{0.639}
\expandafter\def\csname res@ablation_components_v2/relief/f1-hi\endcsname{0.645}
\expandafter\def\csname res@ablation_components_v2/relief/f1-lo\endcsname{0.634}
\expandafter\def\csname res@ablation_components_v2/relief/height\endcsname{0.74}
\expandafter\def\csname res@ablation_components_v2/relief/height-hi\endcsname{0.75}
\expandafter\def\csname res@ablation_components_v2/relief/height-lo\endcsname{0.72}
\expandafter\def\csname res@ablation_components_v2/relief/kid\endcsname{11.5}
\expandafter\def\csname res@ablation_components_v2/relief/orient\endcsname{3.9}
\expandafter\def\csname res@ablation_components_v2/relief/orient-hi\endcsname{4.0}
\expandafter\def\csname res@ablation_components_v2/relief/orient-lo\endcsname{3.8}
\expandafter\def\csname res@ablation_components_v2/upsampler/f1\endcsname{0.490}
\expandafter\def\csname res@ablation_components_v2/upsampler/f1-hi\endcsname{0.495}
\expandafter\def\csname res@ablation_components_v2/upsampler/f1-lo\endcsname{0.485}
\expandafter\def\csname res@ablation_components_v2/upsampler/height\endcsname{0.75}
\expandafter\def\csname res@ablation_components_v2/upsampler/height-hi\endcsname{0.77}
\expandafter\def\csname res@ablation_components_v2/upsampler/height-lo\endcsname{0.74}
\expandafter\def\csname res@ablation_components_v2/upsampler/kid\endcsname{23.6}
\expandafter\def\csname res@ablation_components_v2/upsampler/orient\endcsname{6.3}
\expandafter\def\csname res@ablation_components_v2/upsampler/orient-hi\endcsname{6.3}
\expandafter\def\csname res@ablation_components_v2/upsampler/orient-lo\endcsname{6.2}
\expandafter\def\csname res@ablation_components_v2/vitb/f1\endcsname{0.516}
\expandafter\def\csname res@ablation_components_v2/vitb/f1-hi\endcsname{0.521}
\expandafter\def\csname res@ablation_components_v2/vitb/f1-lo\endcsname{0.511}
\expandafter\def\csname res@ablation_components_v2/vitb/height\endcsname{0.70}
\expandafter\def\csname res@ablation_components_v2/vitb/height-hi\endcsname{0.72}
\expandafter\def\csname res@ablation_components_v2/vitb/height-lo\endcsname{0.69}
\expandafter\def\csname res@ablation_components_v2/vitb/kid\endcsname{25.0}
\expandafter\def\csname res@ablation_components_v2/vitb/orient\endcsname{6.1}
\expandafter\def\csname res@ablation_components_v2/vitb/orient-hi\endcsname{6.2}
\expandafter\def\csname res@ablation_components_v2/vitb/orient-lo\endcsname{6.1}
\expandafter\def\csname res@ablation_sampling/accuracy/cfg\endcsname{1.5}
\expandafter\def\csname res@ablation_sampling/accuracy/f1\endcsname{0.716}
\expandafter\def\csname res@ablation_sampling/accuracy/f1-hi\endcsname{0.725}
\expandafter\def\csname res@ablation_sampling/accuracy/f1-lo\endcsname{0.707}
\expandafter\def\csname res@ablation_sampling/accuracy/height\endcsname{0.70}
\expandafter\def\csname res@ablation_sampling/accuracy/height-hi\endcsname{0.73}
\expandafter\def\csname res@ablation_sampling/accuracy/height-lo\endcsname{0.67}
\expandafter\def\csname res@ablation_sampling/accuracy/krd\endcsname{0.009}
\expandafter\def\csname res@ablation_sampling/accuracy/orient\endcsname{3.9}
\expandafter\def\csname res@ablation_sampling/accuracy/orient-hi\endcsname{4.0}
\expandafter\def\csname res@ablation_sampling/accuracy/orient-lo\endcsname{3.8}
\expandafter\def\csname res@ablation_sampling/accuracy/steps\endcsname{100}
\expandafter\def\csname res@ablation_sampling/cfg1.0/cfg\endcsname{1.0}
\expandafter\def\csname res@ablation_sampling/cfg1.0/f1\endcsname{0.711}
\expandafter\def\csname res@ablation_sampling/cfg1.0/f1-hi\endcsname{0.720}
\expandafter\def\csname res@ablation_sampling/cfg1.0/f1-lo\endcsname{0.702}
\expandafter\def\csname res@ablation_sampling/cfg1.0/height\endcsname{0.71}
\expandafter\def\csname res@ablation_sampling/cfg1.0/height-hi\endcsname{0.74}
\expandafter\def\csname res@ablation_sampling/cfg1.0/height-lo\endcsname{0.68}
\expandafter\def\csname res@ablation_sampling/cfg1.0/krd\endcsname{0.008}
\expandafter\def\csname res@ablation_sampling/cfg1.0/orient\endcsname{3.8}
\expandafter\def\csname res@ablation_sampling/cfg1.0/orient-hi\endcsname{4.0}
\expandafter\def\csname res@ablation_sampling/cfg1.0/orient-lo\endcsname{3.7}
\expandafter\def\csname res@ablation_sampling/cfg1.0/steps\endcsname{100}
\expandafter\def\csname res@ablation_sampling/cfg2.0/cfg\endcsname{2.0}
\expandafter\def\csname res@ablation_sampling/cfg2.0/f1\endcsname{0.716}
\expandafter\def\csname res@ablation_sampling/cfg2.0/f1-hi\endcsname{0.725}
\expandafter\def\csname res@ablation_sampling/cfg2.0/f1-lo\endcsname{0.707}
\expandafter\def\csname res@ablation_sampling/cfg2.0/height\endcsname{0.70}
\expandafter\def\csname res@ablation_sampling/cfg2.0/height-hi\endcsname{0.73}
\expandafter\def\csname res@ablation_sampling/cfg2.0/height-lo\endcsname{0.67}
\expandafter\def\csname res@ablation_sampling/cfg2.0/krd\endcsname{0.009}
\expandafter\def\csname res@ablation_sampling/cfg2.0/orient\endcsname{3.9}
\expandafter\def\csname res@ablation_sampling/cfg2.0/orient-hi\endcsname{4.0}
\expandafter\def\csname res@ablation_sampling/cfg2.0/orient-lo\endcsname{3.8}
\expandafter\def\csname res@ablation_sampling/cfg2.0/steps\endcsname{100}
\expandafter\def\csname res@ablation_sampling/ddim25/cfg\endcsname{1.5}
\expandafter\def\csname res@ablation_sampling/ddim25/f1\endcsname{0.711}
\expandafter\def\csname res@ablation_sampling/ddim25/f1-hi\endcsname{0.720}
\expandafter\def\csname res@ablation_sampling/ddim25/f1-lo\endcsname{0.703}
\expandafter\def\csname res@ablation_sampling/ddim25/height\endcsname{0.73}
\expandafter\def\csname res@ablation_sampling/ddim25/height-hi\endcsname{0.76}
\expandafter\def\csname res@ablation_sampling/ddim25/height-lo\endcsname{0.70}
\expandafter\def\csname res@ablation_sampling/ddim25/krd\endcsname{0.011}
\expandafter\def\csname res@ablation_sampling/ddim25/orient\endcsname{3.9}
\expandafter\def\csname res@ablation_sampling/ddim25/orient-hi\endcsname{4.0}
\expandafter\def\csname res@ablation_sampling/ddim25/orient-lo\endcsname{3.8}
\expandafter\def\csname res@ablation_sampling/ddim25/steps\endcsname{25}
\expandafter\def\csname res@ablation_sampling/ddim50/cfg\endcsname{1.5}
\expandafter\def\csname res@ablation_sampling/ddim50/f1\endcsname{0.716}
\expandafter\def\csname res@ablation_sampling/ddim50/f1-hi\endcsname{0.725}
\expandafter\def\csname res@ablation_sampling/ddim50/f1-lo\endcsname{0.707}
\expandafter\def\csname res@ablation_sampling/ddim50/height\endcsname{0.71}
\expandafter\def\csname res@ablation_sampling/ddim50/height-hi\endcsname{0.74}
\expandafter\def\csname res@ablation_sampling/ddim50/height-lo\endcsname{0.68}
\expandafter\def\csname res@ablation_sampling/ddim50/krd\endcsname{0.009}
\expandafter\def\csname res@ablation_sampling/ddim50/orient\endcsname{3.9}
\expandafter\def\csname res@ablation_sampling/ddim50/orient-hi\endcsname{4.0}
\expandafter\def\csname res@ablation_sampling/ddim50/orient-lo\endcsname{3.8}
\expandafter\def\csname res@ablation_sampling/ddim50/steps\endcsname{50}
\expandafter\def\csname res@ablation_sampling/off/cfg\endcsname{1.5}
\expandafter\def\csname res@ablation_sampling/off/f1\endcsname{0.637}
\expandafter\def\csname res@ablation_sampling/off/f1-hi\endcsname{0.646}
\expandafter\def\csname res@ablation_sampling/off/f1-lo\endcsname{0.629}
\expandafter\def\csname res@ablation_sampling/off/height\endcsname{0.76}
\expandafter\def\csname res@ablation_sampling/off/height-hi\endcsname{0.79}
\expandafter\def\csname res@ablation_sampling/off/height-lo\endcsname{0.72}
\expandafter\def\csname res@ablation_sampling/off/krd\endcsname{0.006}
\expandafter\def\csname res@ablation_sampling/off/orient\endcsname{3.9}
\expandafter\def\csname res@ablation_sampling/off/orient-hi\endcsname{4.0}
\expandafter\def\csname res@ablation_sampling/off/orient-lo\endcsname{3.8}
\expandafter\def\csname res@ablation_sampling/off/steps\endcsname{100}
\expandafter\def\csname res@ablation_sampling/structure/cfg\endcsname{1.5}
\expandafter\def\csname res@ablation_sampling/structure/f1\endcsname{0.705}
\expandafter\def\csname res@ablation_sampling/structure/f1-hi\endcsname{0.714}
\expandafter\def\csname res@ablation_sampling/structure/f1-lo\endcsname{0.696}
\expandafter\def\csname res@ablation_sampling/structure/height\endcsname{0.70}
\expandafter\def\csname res@ablation_sampling/structure/height-hi\endcsname{0.73}
\expandafter\def\csname res@ablation_sampling/structure/height-lo\endcsname{0.67}
\expandafter\def\csname res@ablation_sampling/structure/krd\endcsname{0.003}
\expandafter\def\csname res@ablation_sampling/structure/orient\endcsname{3.4}
\expandafter\def\csname res@ablation_sampling/structure/orient-hi\endcsname{3.5}
\expandafter\def\csname res@ablation_sampling/structure/orient-lo\endcsname{3.3}
\expandafter\def\csname res@ablation_sampling/structure/steps\endcsname{100}
\expandafter\def\csname res@aimplace/gtc/f1\endcsname{0.414}
\expandafter\def\csname res@aimplace/gtc/height\endcsname{0.00}
\expandafter\def\csname res@aimplace/gtc/orient\endcsname{7.9}
\expandafter\def\csname res@aimplace/mask/f1\endcsname{0.410}
\expandafter\def\csname res@aimplace/mask/height\endcsname{6.42}
\expandafter\def\csname res@aimplace/mask/orient\endcsname{7.9}
\expandafter\def\csname res@c3v2/R1-91k/rows\endcsname{90{,}645}
\expandafter\def\csname res@c3v2/R1-91k/steps\endcsname{160k}
\expandafter\def\csname res@c3v2/R1/rows\endcsname{40{,}000}
\expandafter\def\csname res@c3v2/R1/steps\endcsname{80k}
\expandafter\def\csname res@c3v2/R2/rows\endcsname{40{,}000}
\expandafter\def\csname res@c3v2/R2/steps\endcsname{80k}
\expandafter\def\csname res@c3v2/R3-91k/rows\endcsname{90{,}645}
\expandafter\def\csname res@c3v2/R3-91k/steps\endcsname{160k}
\expandafter\def\csname res@c3v2/R3/rows\endcsname{40{,}000}
\expandafter\def\csname res@c3v2/R3/steps\endcsname{80k}
\expandafter\def\csname res@c3v2/R4/rows\endcsname{40{,}000}
\expandafter\def\csname res@c3v2/R4/steps\endcsname{80k}
\expandafter\def\csname res@c3v2/R5/rows\endcsname{336{,}209}
\expandafter\def\csname res@c3v2/R5/steps\endcsname{160k}
\expandafter\def\csname res@c3v2/steps\endcsname{80k}
\expandafter\def\csname res@c3v2_f1/R1-91k/A\endcsname{0.665}
\expandafter\def\csname res@c3v2_f1/R1-91k/CGY\endcsname{0.507}
\expandafter\def\csname res@c3v2_f1/R1-91k/CH\endcsname{0.414}
\expandafter\def\csname res@c3v2_f1/R1-91k/CPT\endcsname{0.562}
\expandafter\def\csname res@c3v2_f1/R1-91k/MTL\endcsname{0.628}
\expandafter\def\csname res@c3v2_f1/R1-91k/NRW\endcsname{0.410}
\expandafter\def\csname res@c3v2_f1/R1-91k/mean\endcsname{0.492}
\expandafter\def\csname res@c3v2_f1/R1/A\endcsname{0.667}
\expandafter\def\csname res@c3v2_f1/R1/CGY\endcsname{0.521}
\expandafter\def\csname res@c3v2_f1/R1/CH\endcsname{0.405}
\expandafter\def\csname res@c3v2_f1/R1/CPT\endcsname{0.557}
\expandafter\def\csname res@c3v2_f1/R1/MTL\endcsname{0.626}
\expandafter\def\csname res@c3v2_f1/R1/NRW\endcsname{0.395}
\expandafter\def\csname res@c3v2_f1/R1/mean\endcsname{0.485}
\expandafter\def\csname res@c3v2_f1/R2/A\endcsname{0.637}
\expandafter\def\csname res@c3v2_f1/R2/CGY\endcsname{0.845}
\expandafter\def\csname res@c3v2_f1/R2/CH\endcsname{0.445}
\expandafter\def\csname res@c3v2_f1/R2/CPT\endcsname{0.553}
\expandafter\def\csname res@c3v2_f1/R2/MTL\endcsname{0.743}
\expandafter\def\csname res@c3v2_f1/R2/NRW\endcsname{0.427}
\expandafter\def\csname res@c3v2_f1/R2/mean\endcsname{0.537}
\expandafter\def\csname res@c3v2_f1/R3-91k/A\endcsname{0.641}
\expandafter\def\csname res@c3v2_f1/R3-91k/CGY\endcsname{0.840}
\expandafter\def\csname res@c3v2_f1/R3-91k/CH\endcsname{0.623}
\expandafter\def\csname res@c3v2_f1/R3-91k/CPT\endcsname{0.602}
\expandafter\def\csname res@c3v2_f1/R3-91k/MTL\endcsname{0.737}
\expandafter\def\csname res@c3v2_f1/R3-91k/NRW\endcsname{0.596}
\expandafter\def\csname res@c3v2_f1/R3-91k/mean\endcsname{0.641}
\expandafter\def\csname res@c3v2_f1/R3/A\endcsname{0.611}
\expandafter\def\csname res@c3v2_f1/R3/CGY\endcsname{0.818}
\expandafter\def\csname res@c3v2_f1/R3/CH\endcsname{0.598}
\expandafter\def\csname res@c3v2_f1/R3/CPT\endcsname{0.605}
\expandafter\def\csname res@c3v2_f1/R3/MTL\endcsname{0.724}
\expandafter\def\csname res@c3v2_f1/R3/NRW\endcsname{0.570}
\expandafter\def\csname res@c3v2_f1/R3/mean\endcsname{0.618}
\expandafter\def\csname res@c3v2_f1/R4/A\endcsname{0.632}
\expandafter\def\csname res@c3v2_f1/R4/CGY\endcsname{0.829}
\expandafter\def\csname res@c3v2_f1/R4/CH\endcsname{0.500}
\expandafter\def\csname res@c3v2_f1/R4/CPT\endcsname{0.708}
\expandafter\def\csname res@c3v2_f1/R4/MTL\endcsname{0.729}
\expandafter\def\csname res@c3v2_f1/R4/NRW\endcsname{0.551}
\expandafter\def\csname res@c3v2_f1/R4/mean\endcsname{0.607}
\expandafter\def\csname res@c3v2_f1/R5/A\endcsname{0.693}
\expandafter\def\csname res@c3v2_f1/R5/CGY\endcsname{0.901}
\expandafter\def\csname res@c3v2_f1/R5/CH\endcsname{0.635}
\expandafter\def\csname res@c3v2_f1/R5/CPT\endcsname{0.682}
\expandafter\def\csname res@c3v2_f1/R5/MTL\endcsname{0.736}
\expandafter\def\csname res@c3v2_f1/R5/NRW\endcsname{0.635}
\expandafter\def\csname res@c3v2_f1/R5/mean\endcsname{0.679}
\expandafter\def\csname res@c3v2_height/R1-91k/A\endcsname{0.68}
\expandafter\def\csname res@c3v2_height/R1-91k/CGY\endcsname{0.61}
\expandafter\def\csname res@c3v2_height/R1-91k/CH\endcsname{2.91}
\expandafter\def\csname res@c3v2_height/R1-91k/CPT\endcsname{1.13}
\expandafter\def\csname res@c3v2_height/R1-91k/MTL\endcsname{5.08}
\expandafter\def\csname res@c3v2_height/R1-91k/NRW\endcsname{1.55}
\expandafter\def\csname res@c3v2_height/R1-91k/mean\endcsname{1.81}
\expandafter\def\csname res@c3v2_height/R1/A\endcsname{0.71}
\expandafter\def\csname res@c3v2_height/R1/CGY\endcsname{0.64}
\expandafter\def\csname res@c3v2_height/R1/CH\endcsname{3.00}
\expandafter\def\csname res@c3v2_height/R1/CPT\endcsname{1.19}
\expandafter\def\csname res@c3v2_height/R1/MTL\endcsname{5.54}
\expandafter\def\csname res@c3v2_height/R1/NRW\endcsname{1.61}
\expandafter\def\csname res@c3v2_height/R1/mean\endcsname{1.90}
\expandafter\def\csname res@c3v2_height/R2/A\endcsname{0.72}
\expandafter\def\csname res@c3v2_height/R2/CGY\endcsname{0.44}
\expandafter\def\csname res@c3v2_height/R2/CH\endcsname{1.75}
\expandafter\def\csname res@c3v2_height/R2/CPT\endcsname{1.43}
\expandafter\def\csname res@c3v2_height/R2/MTL\endcsname{0.82}
\expandafter\def\csname res@c3v2_height/R2/NRW\endcsname{2.59}
\expandafter\def\csname res@c3v2_height/R2/mean\endcsname{1.72}
\expandafter\def\csname res@c3v2_height/R3-91k/A\endcsname{0.70}
\expandafter\def\csname res@c3v2_height/R3-91k/CGY\endcsname{0.42}
\expandafter\def\csname res@c3v2_height/R3-91k/CH\endcsname{1.04}
\expandafter\def\csname res@c3v2_height/R3-91k/CPT\endcsname{0.96}
\expandafter\def\csname res@c3v2_height/R3-91k/MTL\endcsname{0.79}
\expandafter\def\csname res@c3v2_height/R3-91k/NRW\endcsname{0.87}
\expandafter\def\csname res@c3v2_height/R3-91k/mean\endcsname{0.83}
\expandafter\def\csname res@c3v2_height/R3/A\endcsname{0.74}
\expandafter\def\csname res@c3v2_height/R3/CGY\endcsname{0.47}
\expandafter\def\csname res@c3v2_height/R3/CH\endcsname{1.15}
\expandafter\def\csname res@c3v2_height/R3/CPT\endcsname{1.03}
\expandafter\def\csname res@c3v2_height/R3/MTL\endcsname{0.87}
\expandafter\def\csname res@c3v2_height/R3/NRW\endcsname{0.98}
\expandafter\def\csname res@c3v2_height/R3/mean\endcsname{0.92}
\expandafter\def\csname res@c3v2_height/R4/A\endcsname{0.72}
\expandafter\def\csname res@c3v2_height/R4/CGY\endcsname{0.47}
\expandafter\def\csname res@c3v2_height/R4/CH\endcsname{2.00}
\expandafter\def\csname res@c3v2_height/R4/CPT\endcsname{0.41}
\expandafter\def\csname res@c3v2_height/R4/MTL\endcsname{0.89}
\expandafter\def\csname res@c3v2_height/R4/NRW\endcsname{1.00}
\expandafter\def\csname res@c3v2_height/R4/mean\endcsname{1.01}
\expandafter\def\csname res@c3v2_height/R5/A\endcsname{0.60}
\expandafter\def\csname res@c3v2_height/R5/CGY\endcsname{0.38}
\expandafter\def\csname res@c3v2_height/R5/CH\endcsname{0.88}
\expandafter\def\csname res@c3v2_height/R5/CPT\endcsname{0.73}
\expandafter\def\csname res@c3v2_height/R5/MTL\endcsname{0.73}
\expandafter\def\csname res@c3v2_height/R5/NRW\endcsname{0.70}
\expandafter\def\csname res@c3v2_height/R5/mean\endcsname{0.69}
\expandafter\def\csname res@c3v2_orient/R1-91k/A\endcsname{3.87}
\expandafter\def\csname res@c3v2_orient/R1-91k/CGY\endcsname{5.59}
\expandafter\def\csname res@c3v2_orient/R1-91k/CH\endcsname{6.40}
\expandafter\def\csname res@c3v2_orient/R1-91k/CPT\endcsname{4.83}
\expandafter\def\csname res@c3v2_orient/R1-91k/MTL\endcsname{3.11}
\expandafter\def\csname res@c3v2_orient/R1-91k/NRW\endcsname{8.74}
\expandafter\def\csname res@c3v2_orient/R1-91k/mean\endcsname{6.48}
\expandafter\def\csname res@c3v2_orient/R1/A\endcsname{3.97}
\expandafter\def\csname res@c3v2_orient/R1/CGY\endcsname{5.31}
\expandafter\def\csname res@c3v2_orient/R1/CH\endcsname{6.68}
\expandafter\def\csname res@c3v2_orient/R1/CPT\endcsname{5.01}
\expandafter\def\csname res@c3v2_orient/R1/MTL\endcsname{3.17}
\expandafter\def\csname res@c3v2_orient/R1/NRW\endcsname{9.47}
\expandafter\def\csname res@c3v2_orient/R1/mean\endcsname{6.84}
\expandafter\def\csname res@c3v2_orient/R2/A\endcsname{4.22}
\expandafter\def\csname res@c3v2_orient/R2/CGY\endcsname{2.19}
\expandafter\def\csname res@c3v2_orient/R2/CH\endcsname{5.60}
\expandafter\def\csname res@c3v2_orient/R2/CPT\endcsname{5.02}
\expandafter\def\csname res@c3v2_orient/R2/MTL\endcsname{2.46}
\expandafter\def\csname res@c3v2_orient/R2/NRW\endcsname{6.23}
\expandafter\def\csname res@c3v2_orient/R2/mean\endcsname{5.04}
\expandafter\def\csname res@c3v2_orient/R3-91k/A\endcsname{4.09}
\expandafter\def\csname res@c3v2_orient/R3-91k/CGY\endcsname{2.04}
\expandafter\def\csname res@c3v2_orient/R3-91k/CH\endcsname{3.37}
\expandafter\def\csname res@c3v2_orient/R3-91k/CPT\endcsname{4.52}
\expandafter\def\csname res@c3v2_orient/R3-91k/MTL\endcsname{2.58}
\expandafter\def\csname res@c3v2_orient/R3-91k/NRW\endcsname{3.96}
\expandafter\def\csname res@c3v2_orient/R3-91k/mean\endcsname{3.65}
\expandafter\def\csname res@c3v2_orient/R3/A\endcsname{4.44}
\expandafter\def\csname res@c3v2_orient/R3/CGY\endcsname{2.26}
\expandafter\def\csname res@c3v2_orient/R3/CH\endcsname{3.61}
\expandafter\def\csname res@c3v2_orient/R3/CPT\endcsname{4.52}
\expandafter\def\csname res@c3v2_orient/R3/MTL\endcsname{2.74}
\expandafter\def\csname res@c3v2_orient/R3/NRW\endcsname{4.19}
\expandafter\def\csname res@c3v2_orient/R3/mean\endcsname{3.88}
\expandafter\def\csname res@c3v2_orient/R4/A\endcsname{4.28}
\expandafter\def\csname res@c3v2_orient/R4/CGY\endcsname{2.17}
\expandafter\def\csname res@c3v2_orient/R4/CH\endcsname{4.06}
\expandafter\def\csname res@c3v2_orient/R4/CPT\endcsname{3.51}
\expandafter\def\csname res@c3v2_orient/R4/MTL\endcsname{2.75}
\expandafter\def\csname res@c3v2_orient/R4/NRW\endcsname{4.27}
\expandafter\def\csname res@c3v2_orient/R4/mean\endcsname{3.87}
\expandafter\def\csname res@c3v2_orient/R5/A\endcsname{3.84}
\expandafter\def\csname res@c3v2_orient/R5/CGY\endcsname{1.90}
\expandafter\def\csname res@c3v2_orient/R5/CH\endcsname{3.54}
\expandafter\def\csname res@c3v2_orient/R5/CPT\endcsname{3.70}
\expandafter\def\csname res@c3v2_orient/R5/MTL\endcsname{2.96}
\expandafter\def\csname res@c3v2_orient/R5/NRW\endcsname{3.63}
\expandafter\def\csname res@c3v2_orient/R5/mean\endcsname{3.46}
\expandafter\def\csname res@encoder_dinov3/dinov2-b/f1\endcsname{0.553}
\expandafter\def\csname res@encoder_dinov3/dinov2-b/f1-hi\endcsname{0.562}
\expandafter\def\csname res@encoder_dinov3/dinov2-b/f1-lo\endcsname{0.545}
\expandafter\def\csname res@encoder_dinov3/dinov2-b/height\endcsname{0.78}
\expandafter\def\csname res@encoder_dinov3/dinov2-b/height-hi\endcsname{0.81}
\expandafter\def\csname res@encoder_dinov3/dinov2-b/height-lo\endcsname{0.75}
\expandafter\def\csname res@encoder_dinov3/dinov2-b/krd\endcsname{0.030}
\expandafter\def\csname res@encoder_dinov3/dinov2-b/orient\endcsname{5.7}
\expandafter\def\csname res@encoder_dinov3/dinov2-b/orient-hi\endcsname{5.8}
\expandafter\def\csname res@encoder_dinov3/dinov2-b/orient-lo\endcsname{5.5}
\expandafter\def\csname res@encoder_dinov3/dinov3-b/f1\endcsname{0.543}
\expandafter\def\csname res@encoder_dinov3/dinov3-b/f1-hi\endcsname{0.551}
\expandafter\def\csname res@encoder_dinov3/dinov3-b/f1-lo\endcsname{0.535}
\expandafter\def\csname res@encoder_dinov3/dinov3-b/height\endcsname{0.83}
\expandafter\def\csname res@encoder_dinov3/dinov3-b/height-hi\endcsname{0.86}
\expandafter\def\csname res@encoder_dinov3/dinov3-b/height-lo\endcsname{0.80}
\expandafter\def\csname res@encoder_dinov3/dinov3-b/krd\endcsname{0.034}
\expandafter\def\csname res@encoder_dinov3/dinov3-b/orient\endcsname{6.1}
\expandafter\def\csname res@encoder_dinov3/dinov3-b/orient-hi\endcsname{6.2}
\expandafter\def\csname res@encoder_dinov3/dinov3-b/orient-lo\endcsname{5.9}
\expandafter\def\csname res@encoder_dinov3/dinov3-l-sat/f1\endcsname{0.531}
\expandafter\def\csname res@encoder_dinov3/dinov3-l-sat/f1-hi\endcsname{0.539}
\expandafter\def\csname res@encoder_dinov3/dinov3-l-sat/f1-lo\endcsname{0.523}
\expandafter\def\csname res@encoder_dinov3/dinov3-l-sat/height\endcsname{0.82}
\expandafter\def\csname res@encoder_dinov3/dinov3-l-sat/height-hi\endcsname{0.85}
\expandafter\def\csname res@encoder_dinov3/dinov3-l-sat/height-lo\endcsname{0.80}
\expandafter\def\csname res@encoder_dinov3/dinov3-l-sat/krd\endcsname{0.036}
\expandafter\def\csname res@encoder_dinov3/dinov3-l-sat/orient\endcsname{6.0}
\expandafter\def\csname res@encoder_dinov3/dinov3-l-sat/orient-hi\endcsname{6.1}
\expandafter\def\csname res@encoder_dinov3/dinov3-l-sat/orient-lo\endcsname{5.9}
\expandafter\def\csname res@genpoints/footprint/f1-128\endcsname{0.808}
\expandafter\def\csname res@genpoints/footprint/f1-32\endcsname{0.591}
\expandafter\def\csname res@genpoints/footprint/orient-128\endcsname{4.8}
\expandafter\def\csname res@genpoints/footprint/orient-32\endcsname{7.1}
\expandafter\def\csname res@genpoints/footprint/spread-128\endcsname{0.17}
\expandafter\def\csname res@genpoints/footprint/spread-32\endcsname{0.27}
\expandafter\def\csname res@genpoints/none/f1-128\endcsname{0.532}
\expandafter\def\csname res@genpoints/none/f1-32\endcsname{0.380}
\expandafter\def\csname res@genpoints/none/orient-128\endcsname{6.3}
\expandafter\def\csname res@genpoints/none/orient-32\endcsname{8.6}
\expandafter\def\csname res@genpoints/none/spread-128\endcsname{0.59}
\expandafter\def\csname res@genpoints/none/spread-32\endcsname{0.71}
\expandafter\def\csname res@genpoints/outline/f1-128\endcsname{0.820}
\expandafter\def\csname res@genpoints/outline/f1-32\endcsname{0.581}
\expandafter\def\csname res@genpoints/outline/orient-128\endcsname{4.6}
\expandafter\def\csname res@genpoints/outline/orient-32\endcsname{7.0}
\expandafter\def\csname res@genpoints/outline/spread-128\endcsname{0.17}
\expandafter\def\csname res@genpoints/outline/spread-32\endcsname{0.24}
\expandafter\def\csname res@genpoints/outline/spread-far-32\endcsname{0.51}
\expandafter\def\csname res@genpoints/outline/spread-near-32\endcsname{0.22}
\expandafter\def\csname res@genpoints_full/footprint-128/f1\endcsname{0.808}
\expandafter\def\csname res@genpoints_full/footprint-128/f1-far\endcsname{0.117}
\expandafter\def\csname res@genpoints_full/footprint-128/f1-near\endcsname{0.811}
\expandafter\def\csname res@genpoints_full/footprint-128/flat\endcsname{0.10}
\expandafter\def\csname res@genpoints_full/footprint-128/nfar-f1\endcsname{50}
\expandafter\def\csname res@genpoints_full/footprint-128/nfar-spread\endcsname{78}
\expandafter\def\csname res@genpoints_full/footprint-128/orient\endcsname{4.8}
\expandafter\def\csname res@genpoints_full/footprint-128/planarity\endcsname{0.5}
\expandafter\def\csname res@genpoints_full/footprint-128/relief\endcsname{3.32}
\expandafter\def\csname res@genpoints_full/footprint-128/spread\endcsname{0.17}
\expandafter\def\csname res@genpoints_full/footprint-128/spread-far\endcsname{0.82}
\expandafter\def\csname res@genpoints_full/footprint-128/spread-near\endcsname{0.17}
\expandafter\def\csname res@genpoints_full/footprint-128/zerr\endcsname{0.10}
\expandafter\def\csname res@genpoints_full/footprint-32/f1\endcsname{0.591}
\expandafter\def\csname res@genpoints_full/footprint-32/f1-far\endcsname{0.244}
\expandafter\def\csname res@genpoints_full/footprint-32/f1-near\endcsname{0.621}
\expandafter\def\csname res@genpoints_full/footprint-32/flat\endcsname{0.07}
\expandafter\def\csname res@genpoints_full/footprint-32/nfar-f1\endcsname{318}
\expandafter\def\csname res@genpoints_full/footprint-32/nfar-spread\endcsname{301}
\expandafter\def\csname res@genpoints_full/footprint-32/orient\endcsname{7.1}
\expandafter\def\csname res@genpoints_full/footprint-32/planarity\endcsname{0.6}
\expandafter\def\csname res@genpoints_full/footprint-32/relief\endcsname{3.62}
\expandafter\def\csname res@genpoints_full/footprint-32/spread\endcsname{0.27}
\expandafter\def\csname res@genpoints_full/footprint-32/spread-far\endcsname{0.58}
\expandafter\def\csname res@genpoints_full/footprint-32/spread-near\endcsname{0.23}
\expandafter\def\csname res@genpoints_full/footprint-32/zerr\endcsname{0.23}
\expandafter\def\csname res@genpoints_full/none-128/f1\endcsname{0.532}
\expandafter\def\csname res@genpoints_full/none-128/f1-far\endcsname{0.029}
\expandafter\def\csname res@genpoints_full/none-128/f1-near\endcsname{0.556}
\expandafter\def\csname res@genpoints_full/none-128/flat\endcsname{0.06}
\expandafter\def\csname res@genpoints_full/none-128/nfar-f1\endcsname{50}
\expandafter\def\csname res@genpoints_full/none-128/nfar-spread\endcsname{211}
\expandafter\def\csname res@genpoints_full/none-128/orient\endcsname{6.3}
\expandafter\def\csname res@genpoints_full/none-128/planarity\endcsname{0.5}
\expandafter\def\csname res@genpoints_full/none-128/relief\endcsname{3.37}
\expandafter\def\csname res@genpoints_full/none-128/spread\endcsname{0.59}
\expandafter\def\csname res@genpoints_full/none-128/spread-far\endcsname{2.00}
\expandafter\def\csname res@genpoints_full/none-128/spread-near\endcsname{0.47}
\expandafter\def\csname res@genpoints_full/none-128/zerr\endcsname{0.16}
\expandafter\def\csname res@genpoints_full/none-32/f1\endcsname{0.380}
\expandafter\def\csname res@genpoints_full/none-32/f1-far\endcsname{0.095}
\expandafter\def\csname res@genpoints_full/none-32/f1-near\endcsname{0.428}
\expandafter\def\csname res@genpoints_full/none-32/flat\endcsname{0.05}
\expandafter\def\csname res@genpoints_full/none-32/nfar-f1\endcsname{318}
\expandafter\def\csname res@genpoints_full/none-32/nfar-spread\endcsname{353}
\expandafter\def\csname res@genpoints_full/none-32/orient\endcsname{8.6}
\expandafter\def\csname res@genpoints_full/none-32/planarity\endcsname{0.5}
\expandafter\def\csname res@genpoints_full/none-32/relief\endcsname{3.49}
\expandafter\def\csname res@genpoints_full/none-32/spread\endcsname{0.71}
\expandafter\def\csname res@genpoints_full/none-32/spread-far\endcsname{1.50}
\expandafter\def\csname res@genpoints_full/none-32/spread-near\endcsname{0.52}
\expandafter\def\csname res@genpoints_full/none-32/zerr\endcsname{0.31}
\expandafter\def\csname res@genpoints_full/outline-128/f1\endcsname{0.820}
\expandafter\def\csname res@genpoints_full/outline-128/f1-far\endcsname{0.086}
\expandafter\def\csname res@genpoints_full/outline-128/f1-near\endcsname{0.822}
\expandafter\def\csname res@genpoints_full/outline-128/flat\endcsname{0.10}
\expandafter\def\csname res@genpoints_full/outline-128/nfar-f1\endcsname{50}
\expandafter\def\csname res@genpoints_full/outline-128/nfar-spread\endcsname{52}
\expandafter\def\csname res@genpoints_full/outline-128/orient\endcsname{4.6}
\expandafter\def\csname res@genpoints_full/outline-128/planarity\endcsname{0.5}
\expandafter\def\csname res@genpoints_full/outline-128/relief\endcsname{3.42}
\expandafter\def\csname res@genpoints_full/outline-128/spread\endcsname{0.17}
\expandafter\def\csname res@genpoints_full/outline-128/spread-far\endcsname{0.81}
\expandafter\def\csname res@genpoints_full/outline-128/spread-near\endcsname{0.17}
\expandafter\def\csname res@genpoints_full/outline-128/zerr\endcsname{0.10}
\expandafter\def\csname res@genpoints_full/outline-32/f1\endcsname{0.581}
\expandafter\def\csname res@genpoints_full/outline-32/f1-far\endcsname{0.167}
\expandafter\def\csname res@genpoints_full/outline-32/f1-near\endcsname{0.608}
\expandafter\def\csname res@genpoints_full/outline-32/flat\endcsname{0.08}
\expandafter\def\csname res@genpoints_full/outline-32/nfar-f1\endcsname{318}
\expandafter\def\csname res@genpoints_full/outline-32/nfar-spread\endcsname{263}
\expandafter\def\csname res@genpoints_full/outline-32/orient\endcsname{7.0}
\expandafter\def\csname res@genpoints_full/outline-32/planarity\endcsname{0.5}
\expandafter\def\csname res@genpoints_full/outline-32/relief\endcsname{3.35}
\expandafter\def\csname res@genpoints_full/outline-32/spread\endcsname{0.24}
\expandafter\def\csname res@genpoints_full/outline-32/spread-far\endcsname{0.51}
\expandafter\def\csname res@genpoints_full/outline-32/spread-near\endcsname{0.22}
\expandafter\def\csname res@genpoints_full/outline-32/zerr\endcsname{0.23}
\expandafter\def\csname res@genpoints_full/reference/flat\endcsname{0.22}
\expandafter\def\csname res@genpoints_full/reference/planarity\endcsname{0.1}
\expandafter\def\csname res@genpoints_full/reference/relief\endcsname{2.77}
\expandafter\def\csname res@guidance/accuracy/f1\endcsname{0.711}
\expandafter\def\csname res@guidance/accuracy/f1-hi\endcsname{0.717}
\expandafter\def\csname res@guidance/accuracy/f1-lo\endcsname{0.705}
\expandafter\def\csname res@guidance/accuracy/height\endcsname{0.66}
\expandafter\def\csname res@guidance/accuracy/height-hi\endcsname{0.68}
\expandafter\def\csname res@guidance/accuracy/height-lo\endcsname{0.65}
\expandafter\def\csname res@guidance/accuracy/kid\endcsname{11.7}
\expandafter\def\csname res@guidance/accuracy/orient\endcsname{3.8}
\expandafter\def\csname res@guidance/accuracy/orient-hi\endcsname{3.8}
\expandafter\def\csname res@guidance/accuracy/orient-lo\endcsname{3.7}
\expandafter\def\csname res@guidance/off/f1\endcsname{0.631}
\expandafter\def\csname res@guidance/off/f1-hi\endcsname{0.636}
\expandafter\def\csname res@guidance/off/f1-lo\endcsname{0.625}
\expandafter\def\csname res@guidance/off/height\endcsname{0.70}
\expandafter\def\csname res@guidance/off/height-hi\endcsname{0.72}
\expandafter\def\csname res@guidance/off/height-lo\endcsname{0.69}
\expandafter\def\csname res@guidance/off/kid\endcsname{6.7}
\expandafter\def\csname res@guidance/off/orient\endcsname{3.8}
\expandafter\def\csname res@guidance/off/orient-hi\endcsname{3.8}
\expandafter\def\csname res@guidance/off/orient-lo\endcsname{3.7}
\expandafter\def\csname res@guidance/raster/f1\endcsname{0.709}
\expandafter\def\csname res@guidance/raster/f1-hi\endcsname{0.715}
\expandafter\def\csname res@guidance/raster/f1-lo\endcsname{0.703}
\expandafter\def\csname res@guidance/raster/height\endcsname{0.64}
\expandafter\def\csname res@guidance/raster/height-hi\endcsname{0.65}
\expandafter\def\csname res@guidance/raster/height-lo\endcsname{0.62}
\expandafter\def\csname res@guidance/raster/kid\endcsname{10.6}
\expandafter\def\csname res@guidance/raster/orient\endcsname{3.6}
\expandafter\def\csname res@guidance/raster/orient-hi\endcsname{3.7}
\expandafter\def\csname res@guidance/raster/orient-lo\endcsname{3.6}
\expandafter\def\csname res@guidance/structure/f1\endcsname{0.697}
\expandafter\def\csname res@guidance/structure/f1-hi\endcsname{0.703}
\expandafter\def\csname res@guidance/structure/f1-lo\endcsname{0.691}
\expandafter\def\csname res@guidance/structure/height\endcsname{0.66}
\expandafter\def\csname res@guidance/structure/height-hi\endcsname{0.68}
\expandafter\def\csname res@guidance/structure/height-lo\endcsname{0.64}
\expandafter\def\csname res@guidance/structure/kid\endcsname{1.6}
\expandafter\def\csname res@guidance/structure/orient\endcsname{3.3}
\expandafter\def\csname res@guidance/structure/orient-hi\endcsname{3.4}
\expandafter\def\csname res@guidance/structure/orient-lo\endcsname{3.2}
\expandafter\def\csname res@height_source/full/f1\endcsname{0.705}
\expandafter\def\csname res@height_source/full/f1-hi\endcsname{0.711}
\expandafter\def\csname res@height_source/full/f1-lo\endcsname{0.699}
\expandafter\def\csname res@height_source/full/height\endcsname{0.66}
\expandafter\def\csname res@height_source/full/height-hi\endcsname{0.68}
\expandafter\def\csname res@height_source/full/height-lo\endcsname{0.65}
\expandafter\def\csname res@height_source/full/kid\endcsname{2.6}
\expandafter\def\csname res@height_source/full/orient\endcsname{3.3}
\expandafter\def\csname res@height_source/full/orient-hi\endcsname{3.4}
\expandafter\def\csname res@height_source/full/orient-lo\endcsname{3.2}
\expandafter\def\csname res@height_source/map/f1\endcsname{0.710}
\expandafter\def\csname res@height_source/map/height\endcsname{0.66}
\expandafter\def\csname res@height_source/map/kid\endcsname{80.7}
\expandafter\def\csname res@height_source/map/orient\endcsname{5.3}
\expandafter\def\csname res@height_source/no-hcons/f1\endcsname{0.631}
\expandafter\def\csname res@height_source/no-hcons/f1-hi\endcsname{0.636}
\expandafter\def\csname res@height_source/no-hcons/f1-lo\endcsname{0.625}
\expandafter\def\csname res@height_source/no-hcons/height\endcsname{0.67}
\expandafter\def\csname res@height_source/no-hcons/height-hi\endcsname{0.68}
\expandafter\def\csname res@height_source/no-hcons/height-lo\endcsname{0.65}
\expandafter\def\csname res@height_source/no-hcons/kid\endcsname{6.7}
\expandafter\def\csname res@height_source/no-hcons/orient\endcsname{3.8}
\expandafter\def\csname res@height_source/no-hcons/orient-hi\endcsname{3.8}
\expandafter\def\csname res@height_source/no-hcons/orient-lo\endcsname{3.7}
\expandafter\def\csname res@height_supervision/none/f1\endcsname{0.440}
\expandafter\def\csname res@height_supervision/none/f1-hi\endcsname{0.446}
\expandafter\def\csname res@height_supervision/none/f1-lo\endcsname{0.436}
\expandafter\def\csname res@height_supervision/none/height\endcsname{0.93}
\expandafter\def\csname res@height_supervision/none/height-hi\endcsname{0.95}
\expandafter\def\csname res@height_supervision/none/height-lo\endcsname{0.91}
\expandafter\def\csname res@height_supervision/none/kid\endcsname{29.3}
\expandafter\def\csname res@height_supervision/none/orient\endcsname{7.2}
\expandafter\def\csname res@height_supervision/none/orient-hi\endcsname{7.3}
\expandafter\def\csname res@height_supervision/none/orient-lo\endcsname{7.1}
\expandafter\def\csname res@height_supervision/x0/f1\endcsname{0.414}
\expandafter\def\csname res@height_supervision/x0/f1-hi\endcsname{0.419}
\expandafter\def\csname res@height_supervision/x0/f1-lo\endcsname{0.409}
\expandafter\def\csname res@height_supervision/x0/height\endcsname{0.94}
\expandafter\def\csname res@height_supervision/x0/height-hi\endcsname{0.96}
\expandafter\def\csname res@height_supervision/x0/height-lo\endcsname{0.92}
\expandafter\def\csname res@height_supervision/x0/kid\endcsname{40.9}
\expandafter\def\csname res@height_supervision/x0/orient\endcsname{6.4}
\expandafter\def\csname res@height_supervision/x0/orient-hi\endcsname{6.5}
\expandafter\def\csname res@height_supervision/x0/orient-lo\endcsname{6.4}
\expandafter\def\csname res@kidr/ablation/D/kid\endcsname{178.8}
\expandafter\def\csname res@kidr/ablation/D/kid-uniform\endcsname{84.9}
\expandafter\def\csname res@kidr/ablation/hcons/kid\endcsname{9.7}
\expandafter\def\csname res@kidr/ablation/hcons/kid-uniform\endcsname{13.9}
\expandafter\def\csname res@kidr/ablation/ms/kid\endcsname{51.5}
\expandafter\def\csname res@kidr/ablation/ms/kid-uniform\endcsname{19.4}
\expandafter\def\csname res@kidr/ablation/normal/kid\endcsname{35.1}
\expandafter\def\csname res@kidr/ablation/normal/kid-uniform\endcsname{22.4}
\expandafter\def\csname res@kidr/ablation/relief/kid\endcsname{14.3}
\expandafter\def\csname res@kidr/ablation/relief/kid-uniform\endcsname{11.5}
\expandafter\def\csname res@kidr/ablation/tau\endcsname{0.81}
\expandafter\def\csname res@kidr/ablation/upsampler/kid\endcsname{63.8}
\expandafter\def\csname res@kidr/ablation/upsampler/kid-uniform\endcsname{23.6}
\expandafter\def\csname res@kidr/ablation/vitb/kid\endcsname{64.2}
\expandafter\def\csname res@kidr/ablation/vitb/kid-uniform\endcsname{25.0}
\expandafter\def\csname res@kidr/height-source/full/kid\endcsname{3.1}
\expandafter\def\csname res@kidr/height-source/full/kid-uniform\endcsname{2.6}
\expandafter\def\csname res@kidr/height-source/map/kid\endcsname{11.0}
\expandafter\def\csname res@kidr/height-source/map/kid-uniform\endcsname{8.8}
\expandafter\def\csname res@kidr/height-source/no-hcons/kid\endcsname{7.6}
\expandafter\def\csname res@kidr/height-source/no-hcons/kid-uniform\endcsname{6.7}
\expandafter\def\csname res@kidr/height-source/tau\endcsname{1.00}
\expandafter\def\csname res@kidr/height-supervision/none/kid\endcsname{63.5}
\expandafter\def\csname res@kidr/height-supervision/none/kid-uniform\endcsname{29.3}
\expandafter\def\csname res@kidr/height-supervision/tau\endcsname{1.00}
\expandafter\def\csname res@kidr/height-supervision/x0/kid\endcsname{90.0}
\expandafter\def\csname res@kidr/height-supervision/x0/kid-uniform\endcsname{40.9}
\expandafter\def\csname res@kidr/leaderboard/aim2pc/kid\endcsname{27.6}
\expandafter\def\csname res@kidr/leaderboard/aim2pc/kid-uniform\endcsname{21.4}
\expandafter\def\csname res@kidr/leaderboard/dav2/kid\endcsname{590.8}
\expandafter\def\csname res@kidr/leaderboard/dav2/kid-uniform\endcsname{225.3}
\expandafter\def\csname res@kidr/leaderboard/htcdc/kid\endcsname{150.9}
\expandafter\def\csname res@kidr/leaderboard/htcdc/kid-uniform\endcsname{59.5}
\expandafter\def\csname res@kidr/leaderboard/marigoldv2/kid\endcsname{675.5}
\expandafter\def\csname res@kidr/leaderboard/marigoldv2/kid-uniform\endcsname{356.0}
\expandafter\def\csname res@kidr/leaderboard/ours/kid\endcsname{3.1}
\expandafter\def\csname res@kidr/leaderboard/ours/kid-uniform\endcsname{2.6}
\expandafter\def\csname res@kidr/leaderboard/rs3dada/kid\endcsname{702.6}
\expandafter\def\csname res@kidr/leaderboard/rs3dada/kid-uniform\endcsname{378.3}
\expandafter\def\csname res@kidr/leaderboard/tau\endcsname{1.00}
\expandafter\def\csname res@kidr/p2/aim2pc/kid\endcsname{63.3}
\expandafter\def\csname res@kidr/p2/aim2pc/kid-uniform\endcsname{29.9}
\expandafter\def\csname res@kidr/p2/dav2/kid\endcsname{747.5}
\expandafter\def\csname res@kidr/p2/dav2/kid-uniform\endcsname{241.5}
\expandafter\def\csname res@kidr/p2/htcdc/kid\endcsname{185.4}
\expandafter\def\csname res@kidr/p2/htcdc/kid-uniform\endcsname{90.1}
\expandafter\def\csname res@kidr/p2/marigoldv2/kid\endcsname{793.9}
\expandafter\def\csname res@kidr/p2/marigoldv2/kid-uniform\endcsname{346.6}
\expandafter\def\csname res@kidr/p2/ours/kid\endcsname{4.4}
\expandafter\def\csname res@kidr/p2/ours/kid-uniform\endcsname{3.9}
\expandafter\def\csname res@kidr/p2/tau\endcsname{1.00}
\expandafter\def\csname res@kidr/steps/10/kid\endcsname{36.2}
\expandafter\def\csname res@kidr/steps/10/kid-uniform\endcsname{22.2}
\expandafter\def\csname res@kidr/steps/100/kid\endcsname{3.1}
\expandafter\def\csname res@kidr/steps/100/kid-uniform\endcsname{2.6}
\expandafter\def\csname res@kidr/steps/25/kid\endcsname{3.9}
\expandafter\def\csname res@kidr/steps/25/kid-uniform\endcsname{3.2}
\expandafter\def\csname res@kidr/steps/50/kid\endcsname{2.9}
\expandafter\def\csname res@kidr/steps/50/kid-uniform\endcsname{2.4}
\expandafter\def\csname res@kidr/steps/tau\endcsname{1.00}
\expandafter\def\csname res@leaderboard/aim2pc/f1\endcsname{0.410}
\expandafter\def\csname res@leaderboard/aim2pc/f1-hi\endcsname{0.416}
\expandafter\def\csname res@leaderboard/aim2pc/f1-lo\endcsname{0.405}
\expandafter\def\csname res@leaderboard/aim2pc/kid\endcsname{21.4}
\expandafter\def\csname res@leaderboard/aim2pc/orient\endcsname{7.9}
\expandafter\def\csname res@leaderboard/aim2pc/orient-hi\endcsname{8.1}
\expandafter\def\csname res@leaderboard/aim2pc/orient-lo\endcsname{7.8}
\expandafter\def\csname res@leaderboard/ceiling/f1\endcsname{0.999}
\expandafter\def\csname res@leaderboard/ceiling/f1-hi\endcsname{0.999}
\expandafter\def\csname res@leaderboard/ceiling/f1-lo\endcsname{0.999}
\expandafter\def\csname res@leaderboard/ceiling/height\endcsname{0.01}
\expandafter\def\csname res@leaderboard/ceiling/height-hi\endcsname{0.01}
\expandafter\def\csname res@leaderboard/ceiling/height-lo\endcsname{0.01}
\expandafter\def\csname res@leaderboard/ceiling/kid\endcsname{$-$0.2}
\expandafter\def\csname res@leaderboard/ceiling/orient\endcsname{0.3}
\expandafter\def\csname res@leaderboard/ceiling/orient-hi\endcsname{0.3}
\expandafter\def\csname res@leaderboard/ceiling/orient-lo\endcsname{0.3}
\expandafter\def\csname res@leaderboard/dav2-sam2/f1\endcsname{0.464}
\expandafter\def\csname res@leaderboard/dav2-sam2/f1-hi\endcsname{0.469}
\expandafter\def\csname res@leaderboard/dav2-sam2/f1-lo\endcsname{0.458}
\expandafter\def\csname res@leaderboard/dav2-sam2/height\endcsname{0.81}
\expandafter\def\csname res@leaderboard/dav2-sam2/height-hi\endcsname{0.82}
\expandafter\def\csname res@leaderboard/dav2-sam2/height-lo\endcsname{0.79}
\expandafter\def\csname res@leaderboard/dav2-sam2/kid\endcsname{379.5}
\expandafter\def\csname res@leaderboard/dav2-sam2/orient\endcsname{6.0}
\expandafter\def\csname res@leaderboard/dav2-sam2/orient-hi\endcsname{6.1}
\expandafter\def\csname res@leaderboard/dav2-sam2/orient-lo\endcsname{6.0}
\expandafter\def\csname res@leaderboard/dav2/f1\endcsname{0.682}
\expandafter\def\csname res@leaderboard/dav2/f1-hi\endcsname{0.687}
\expandafter\def\csname res@leaderboard/dav2/f1-lo\endcsname{0.677}
\expandafter\def\csname res@leaderboard/dav2/height\endcsname{0.64}
\expandafter\def\csname res@leaderboard/dav2/height-hi\endcsname{0.66}
\expandafter\def\csname res@leaderboard/dav2/height-lo\endcsname{0.63}
\expandafter\def\csname res@leaderboard/dav2/kid\endcsname{225.3}
\expandafter\def\csname res@leaderboard/dav2/orient\endcsname{5.0}
\expandafter\def\csname res@leaderboard/dav2/orient-hi\endcsname{5.1}
\expandafter\def\csname res@leaderboard/dav2/orient-lo\endcsname{5.0}
\expandafter\def\csname res@leaderboard/flat/f1\endcsname{0.331}
\expandafter\def\csname res@leaderboard/flat/f1-hi\endcsname{0.337}
\expandafter\def\csname res@leaderboard/flat/f1-lo\endcsname{0.324}
\expandafter\def\csname res@leaderboard/flat/height\endcsname{3.21}
\expandafter\def\csname res@leaderboard/flat/height-hi\endcsname{3.26}
\expandafter\def\csname res@leaderboard/flat/height-lo\endcsname{3.16}
\expandafter\def\csname res@leaderboard/flat/kid\endcsname{1305.7}
\expandafter\def\csname res@leaderboard/flat/orient\endcsname{18.6}
\expandafter\def\csname res@leaderboard/flat/orient-hi\endcsname{18.9}
\expandafter\def\csname res@leaderboard/flat/orient-lo\endcsname{18.4}
\expandafter\def\csname res@leaderboard/htcdc/f1\endcsname{0.645}
\expandafter\def\csname res@leaderboard/htcdc/f1-hi\endcsname{0.651}
\expandafter\def\csname res@leaderboard/htcdc/f1-lo\endcsname{0.639}
\expandafter\def\csname res@leaderboard/htcdc/height\endcsname{0.71}
\expandafter\def\csname res@leaderboard/htcdc/height-hi\endcsname{0.72}
\expandafter\def\csname res@leaderboard/htcdc/height-lo\endcsname{0.69}
\expandafter\def\csname res@leaderboard/htcdc/kid\endcsname{59.5}
\expandafter\def\csname res@leaderboard/htcdc/orient\endcsname{5.0}
\expandafter\def\csname res@leaderboard/htcdc/orient-hi\endcsname{5.1}
\expandafter\def\csname res@leaderboard/htcdc/orient-lo\endcsname{5.0}
\expandafter\def\csname res@leaderboard/marigoldv2/f1\endcsname{0.556}
\expandafter\def\csname res@leaderboard/marigoldv2/f1-hi\endcsname{0.561}
\expandafter\def\csname res@leaderboard/marigoldv2/f1-lo\endcsname{0.551}
\expandafter\def\csname res@leaderboard/marigoldv2/height\endcsname{0.95}
\expandafter\def\csname res@leaderboard/marigoldv2/height-hi\endcsname{0.97}
\expandafter\def\csname res@leaderboard/marigoldv2/height-lo\endcsname{0.93}
\expandafter\def\csname res@leaderboard/marigoldv2/kid\endcsname{356.0}
\expandafter\def\csname res@leaderboard/marigoldv2/orient\endcsname{7.1}
\expandafter\def\csname res@leaderboard/marigoldv2/orient-hi\endcsname{7.1}
\expandafter\def\csname res@leaderboard/marigoldv2/orient-lo\endcsname{7.0}
\expandafter\def\csname res@leaderboard/other/f1\endcsname{0.167}
\expandafter\def\csname res@leaderboard/other/f1-hi\endcsname{0.170}
\expandafter\def\csname res@leaderboard/other/f1-lo\endcsname{0.165}
\expandafter\def\csname res@leaderboard/other/height\endcsname{3.02}
\expandafter\def\csname res@leaderboard/other/height-hi\endcsname{3.08}
\expandafter\def\csname res@leaderboard/other/height-lo\endcsname{2.96}
\expandafter\def\csname res@leaderboard/other/kid\endcsname{$-$0.1}
\expandafter\def\csname res@leaderboard/other/orient\endcsname{14.4}
\expandafter\def\csname res@leaderboard/other/orient-hi\endcsname{14.6}
\expandafter\def\csname res@leaderboard/other/orient-lo\endcsname{14.2}
\expandafter\def\csname res@leaderboard/ours/f1\endcsname{0.705}
\expandafter\def\csname res@leaderboard/ours/f1-hi\endcsname{0.711}
\expandafter\def\csname res@leaderboard/ours/f1-lo\endcsname{0.699}
\expandafter\def\csname res@leaderboard/ours/height\endcsname{0.66}
\expandafter\def\csname res@leaderboard/ours/height-hi\endcsname{0.68}
\expandafter\def\csname res@leaderboard/ours/height-lo\endcsname{0.65}
\expandafter\def\csname res@leaderboard/ours/kid\endcsname{2.6}
\expandafter\def\csname res@leaderboard/ours/orient\endcsname{3.3}
\expandafter\def\csname res@leaderboard/ours/orient-hi\endcsname{3.4}
\expandafter\def\csname res@leaderboard/ours/orient-lo\endcsname{3.2}
\expandafter\def\csname res@leaderboard/realroofs/kid\endcsname{7.1}
\expandafter\def\csname res@leaderboard/retrieval/f1\endcsname{0.302}
\expandafter\def\csname res@leaderboard/retrieval/f1-hi\endcsname{0.307}
\expandafter\def\csname res@leaderboard/retrieval/f1-lo\endcsname{0.297}
\expandafter\def\csname res@leaderboard/retrieval/height\endcsname{2.21}
\expandafter\def\csname res@leaderboard/retrieval/height-hi\endcsname{2.25}
\expandafter\def\csname res@leaderboard/retrieval/height-lo\endcsname{2.16}
\expandafter\def\csname res@leaderboard/retrieval/kid\endcsname{1.3}
\expandafter\def\csname res@leaderboard/retrieval/orient\endcsname{9.5}
\expandafter\def\csname res@leaderboard/retrieval/orient-hi\endcsname{9.7}
\expandafter\def\csname res@leaderboard/retrieval/orient-lo\endcsname{9.3}
\expandafter\def\csname res@leaderboard/rs3dada/f1\endcsname{0.577}
\expandafter\def\csname res@leaderboard/rs3dada/f1-hi\endcsname{0.581}
\expandafter\def\csname res@leaderboard/rs3dada/f1-lo\endcsname{0.572}
\expandafter\def\csname res@leaderboard/rs3dada/height\endcsname{0.69}
\expandafter\def\csname res@leaderboard/rs3dada/height-hi\endcsname{0.71}
\expandafter\def\csname res@leaderboard/rs3dada/height-lo\endcsname{0.68}
\expandafter\def\csname res@leaderboard/rs3dada/kid\endcsname{378.3}
\expandafter\def\csname res@leaderboard/rs3dada/orient\endcsname{8.0}
\expandafter\def\csname res@leaderboard/rs3dada/orient-hi\endcsname{8.0}
\expandafter\def\csname res@leaderboard/rs3dada/orient-lo\endcsname{7.9}
\expandafter\def\csname res@lift/fg/f1\endcsname{0.682}
\expandafter\def\csname res@lift/fg/height\endcsname{0.64}
\expandafter\def\csname res@lift/fg/kid\endcsname{225.3}
\expandafter\def\csname res@lift/fg/orient\endcsname{5.0}
\expandafter\def\csname res@lift/gt/f1\endcsname{0.981}
\expandafter\def\csname res@lift/gt/height\endcsname{0.06}
\expandafter\def\csname res@lift/gt/kid\endcsname{1.7}
\expandafter\def\csname res@lift/gt/orient\endcsname{0.5}
\expandafter\def\csname res@lift/mask/f1\endcsname{0.458}
\expandafter\def\csname res@lift/mask/height\endcsname{0.85}
\expandafter\def\csname res@lift/mask/kid\endcsname{380.0}
\expandafter\def\csname res@lift/mask/orient\endcsname{6.0}
\expandafter\def\csname res@maskin/all-iou\endcsname{0.78}
\expandafter\def\csname res@maskin/all-n\endcsname{8{,}340}
\expandafter\def\csname res@maskin/black/all-f1\endcsname{0.327}
\expandafter\def\csname res@maskin/black/all-f1-hi\endcsname{0.333}
\expandafter\def\csname res@maskin/black/all-f1-lo\endcsname{0.322}
\expandafter\def\csname res@maskin/black/all-height\endcsname{1.66}
\expandafter\def\csname res@maskin/black/all-height-hi\endcsname{1.69}
\expandafter\def\csname res@maskin/black/all-height-lo\endcsname{1.63}
\expandafter\def\csname res@maskin/black/all-orient\endcsname{6.6}
\expandafter\def\csname res@maskin/black/all-orient-hi\endcsname{6.7}
\expandafter\def\csname res@maskin/black/all-orient-lo\endcsname{6.5}
\expandafter\def\csname res@maskin/black/detached-f1\endcsname{0.337}
\expandafter\def\csname res@maskin/black/detached-height\endcsname{1.61}
\expandafter\def\csname res@maskin/black/detached-orient\endcsname{6.7}
\expandafter\def\csname res@maskin/black/touch-f1\endcsname{0.301}
\expandafter\def\csname res@maskin/black/touch-height\endcsname{1.79}
\expandafter\def\csname res@maskin/black/touch-orient\endcsname{6.5}
\expandafter\def\csname res@maskin/bon/all-iou\endcsname{0.79}
\expandafter\def\csname res@maskin/bon/delivered/all-f1\endcsname{0.614}
\expandafter\def\csname res@maskin/bon/delivered/all-height\endcsname{0.70}
\expandafter\def\csname res@maskin/bon/delivered/all-orient\endcsname{4.1}
\expandafter\def\csname res@maskin/bon/delivered/detached-f1\endcsname{0.624}
\expandafter\def\csname res@maskin/bon/delivered/detached-height\endcsname{0.71}
\expandafter\def\csname res@maskin/bon/delivered/detached-orient\endcsname{4.2}
\expandafter\def\csname res@maskin/bon/delivered/touch-f1\endcsname{0.596}
\expandafter\def\csname res@maskin/bon/delivered/touch-height\endcsname{0.68}
\expandafter\def\csname res@maskin/bon/delivered/touch-orient\endcsname{3.9}
\expandafter\def\csname res@maskin/bon/detached-iou\endcsname{0.74}
\expandafter\def\csname res@maskin/bon/meshfree/all-f1\endcsname{0.482}
\expandafter\def\csname res@maskin/bon/meshfree/all-height\endcsname{0.91}
\expandafter\def\csname res@maskin/bon/meshfree/all-orient\endcsname{5.5}
\expandafter\def\csname res@maskin/bon/meshfree/detached-f1\endcsname{0.491}
\expandafter\def\csname res@maskin/bon/meshfree/detached-height\endcsname{0.94}
\expandafter\def\csname res@maskin/bon/meshfree/detached-orient\endcsname{5.7}
\expandafter\def\csname res@maskin/bon/meshfree/touch-f1\endcsname{0.467}
\expandafter\def\csname res@maskin/bon/meshfree/touch-height\endcsname{0.84}
\expandafter\def\csname res@maskin/bon/meshfree/touch-orient\endcsname{5.2}
\expandafter\def\csname res@maskin/bon/touch-iou\endcsname{0.56}
\expandafter\def\csname res@maskin/boxscore/all-f1\endcsname{0.704}
\expandafter\def\csname res@maskin/boxscore/all-f1-hi\endcsname{0.710}
\expandafter\def\csname res@maskin/boxscore/all-f1-lo\endcsname{0.698}
\expandafter\def\csname res@maskin/boxscore/all-height\endcsname{0.67}
\expandafter\def\csname res@maskin/boxscore/all-height-hi\endcsname{0.68}
\expandafter\def\csname res@maskin/boxscore/all-height-lo\endcsname{0.65}
\expandafter\def\csname res@maskin/boxscore/all-orient\endcsname{3.3}
\expandafter\def\csname res@maskin/boxscore/all-orient-hi\endcsname{3.4}
\expandafter\def\csname res@maskin/boxscore/all-orient-lo\endcsname{3.3}
\expandafter\def\csname res@maskin/boxscore/detached-f1\endcsname{0.703}
\expandafter\def\csname res@maskin/boxscore/detached-height\endcsname{0.65}
\expandafter\def\csname res@maskin/boxscore/detached-orient\endcsname{3.5}
\expandafter\def\csname res@maskin/boxscore/touch-f1\endcsname{0.685}
\expandafter\def\csname res@maskin/boxscore/touch-height\endcsname{0.71}
\expandafter\def\csname res@maskin/boxscore/touch-orient\endcsname{3.3}
\expandafter\def\csname res@maskin/bs/all-iou\endcsname{0.53}
\expandafter\def\csname res@maskin/bs/delivered/all-f1\endcsname{0.642}
\expandafter\def\csname res@maskin/bs/delivered/all-height\endcsname{0.82}
\expandafter\def\csname res@maskin/bs/delivered/all-orient\endcsname{3.1}
\expandafter\def\csname res@maskin/bs/delivered/detached-f1\endcsname{0.665}
\expandafter\def\csname res@maskin/bs/delivered/detached-height\endcsname{0.74}
\expandafter\def\csname res@maskin/bs/delivered/detached-orient\endcsname{3.1}
\expandafter\def\csname res@maskin/bs/delivered/touch-f1\endcsname{0.613}
\expandafter\def\csname res@maskin/bs/delivered/touch-height\endcsname{0.92}
\expandafter\def\csname res@maskin/bs/delivered/touch-orient\endcsname{3.1}
\expandafter\def\csname res@maskin/bs/detached-iou\endcsname{0.77}
\expandafter\def\csname res@maskin/bs/meshfree/all-f1\endcsname{0.428}
\expandafter\def\csname res@maskin/bs/meshfree/all-height\endcsname{0.95}
\expandafter\def\csname res@maskin/bs/meshfree/all-orient\endcsname{4.8}
\expandafter\def\csname res@maskin/bs/meshfree/detached-f1\endcsname{0.488}
\expandafter\def\csname res@maskin/bs/meshfree/detached-height\endcsname{0.90}
\expandafter\def\csname res@maskin/bs/meshfree/detached-orient\endcsname{4.6}
\expandafter\def\csname res@maskin/bs/meshfree/touch-f1\endcsname{0.353}
\expandafter\def\csname res@maskin/bs/meshfree/touch-height\endcsname{1.02}
\expandafter\def\csname res@maskin/bs/meshfree/touch-orient\endcsname{5.1}
\expandafter\def\csname res@maskin/bs/touch-iou\endcsname{0.45}
\expandafter\def\csname res@maskin/cgn/all-iou\endcsname{0.86}
\expandafter\def\csname res@maskin/cgn/delivered/all-f1\endcsname{0.691}
\expandafter\def\csname res@maskin/cgn/delivered/all-height\endcsname{0.61}
\expandafter\def\csname res@maskin/cgn/delivered/all-orient\endcsname{3.4}
\expandafter\def\csname res@maskin/cgn/delivered/detached-f1\endcsname{0.709}
\expandafter\def\csname res@maskin/cgn/delivered/detached-height\endcsname{0.60}
\expandafter\def\csname res@maskin/cgn/delivered/detached-orient\endcsname{3.5}
\expandafter\def\csname res@maskin/cgn/delivered/touch-f1\endcsname{0.652}
\expandafter\def\csname res@maskin/cgn/delivered/touch-height\endcsname{0.63}
\expandafter\def\csname res@maskin/cgn/delivered/touch-orient\endcsname{3.2}
\expandafter\def\csname res@maskin/cgn/detached-iou\endcsname{0.86}
\expandafter\def\csname res@maskin/cgn/meshfree/all-f1\endcsname{0.542}
\expandafter\def\csname res@maskin/cgn/meshfree/all-height\endcsname{0.79}
\expandafter\def\csname res@maskin/cgn/meshfree/all-orient\endcsname{5.4}
\expandafter\def\csname res@maskin/cgn/meshfree/detached-f1\endcsname{0.569}
\expandafter\def\csname res@maskin/cgn/meshfree/detached-height\endcsname{0.80}
\expandafter\def\csname res@maskin/cgn/meshfree/detached-orient\endcsname{5.1}
\expandafter\def\csname res@maskin/cgn/meshfree/touch-f1\endcsname{0.484}
\expandafter\def\csname res@maskin/cgn/meshfree/touch-height\endcsname{0.76}
\expandafter\def\csname res@maskin/cgn/meshfree/touch-orient\endcsname{6.1}
\expandafter\def\csname res@maskin/cgn/touch-iou\endcsname{0.57}
\expandafter\def\csname res@maskin/cgy/all-iou\endcsname{0.94}
\expandafter\def\csname res@maskin/cgy/delivered/all-f1\endcsname{0.912}
\expandafter\def\csname res@maskin/cgy/delivered/all-height\endcsname{0.38}
\expandafter\def\csname res@maskin/cgy/delivered/all-orient\endcsname{1.9}
\expandafter\def\csname res@maskin/cgy/delivered/detached-f1\endcsname{0.912}
\expandafter\def\csname res@maskin/cgy/delivered/detached-height\endcsname{0.38}
\expandafter\def\csname res@maskin/cgy/delivered/detached-orient\endcsname{1.9}
\expandafter\def\csname res@maskin/cgy/detached-iou\endcsname{0.94}
\expandafter\def\csname res@maskin/cgy/meshfree/all-f1\endcsname{0.818}
\expandafter\def\csname res@maskin/cgy/meshfree/all-height\endcsname{0.46}
\expandafter\def\csname res@maskin/cgy/meshfree/all-orient\endcsname{2.3}
\expandafter\def\csname res@maskin/cgy/meshfree/detached-f1\endcsname{0.818}
\expandafter\def\csname res@maskin/cgy/meshfree/detached-height\endcsname{0.46}
\expandafter\def\csname res@maskin/cgy/meshfree/detached-orient\endcsname{2.3}
\expandafter\def\csname res@maskin/cpt/all-iou\endcsname{0.80}
\expandafter\def\csname res@maskin/cpt/delivered/all-f1\endcsname{0.800}
\expandafter\def\csname res@maskin/cpt/delivered/all-height\endcsname{0.36}
\expandafter\def\csname res@maskin/cpt/delivered/all-orient\endcsname{2.9}
\expandafter\def\csname res@maskin/cpt/delivered/detached-f1\endcsname{0.804}
\expandafter\def\csname res@maskin/cpt/delivered/detached-height\endcsname{0.35}
\expandafter\def\csname res@maskin/cpt/delivered/detached-orient\endcsname{2.9}
\expandafter\def\csname res@maskin/cpt/delivered/touch-f1\endcsname{0.764}
\expandafter\def\csname res@maskin/cpt/delivered/touch-height\endcsname{0.38}
\expandafter\def\csname res@maskin/cpt/delivered/touch-orient\endcsname{2.8}
\expandafter\def\csname res@maskin/cpt/detached-iou\endcsname{0.77}
\expandafter\def\csname res@maskin/cpt/meshfree/all-f1\endcsname{0.678}
\expandafter\def\csname res@maskin/cpt/meshfree/all-height\endcsname{0.41}
\expandafter\def\csname res@maskin/cpt/meshfree/all-orient\endcsname{3.4}
\expandafter\def\csname res@maskin/cpt/meshfree/detached-f1\endcsname{0.691}
\expandafter\def\csname res@maskin/cpt/meshfree/detached-height\endcsname{0.41}
\expandafter\def\csname res@maskin/cpt/meshfree/detached-orient\endcsname{3.4}
\expandafter\def\csname res@maskin/cpt/meshfree/touch-f1\endcsname{0.577}
\expandafter\def\csname res@maskin/cpt/meshfree/touch-height\endcsname{0.41}
\expandafter\def\csname res@maskin/cpt/meshfree/touch-orient\endcsname{3.6}
\expandafter\def\csname res@maskin/cpt/touch-iou\endcsname{0.51}
\expandafter\def\csname res@maskin/delivered/all-f1\endcsname{0.705}
\expandafter\def\csname res@maskin/delivered/all-f1-hi\endcsname{0.711}
\expandafter\def\csname res@maskin/delivered/all-f1-lo\endcsname{0.699}
\expandafter\def\csname res@maskin/delivered/all-height\endcsname{0.66}
\expandafter\def\csname res@maskin/delivered/all-height-hi\endcsname{0.68}
\expandafter\def\csname res@maskin/delivered/all-height-lo\endcsname{0.65}
\expandafter\def\csname res@maskin/delivered/all-orient\endcsname{3.3}
\expandafter\def\csname res@maskin/delivered/all-orient-hi\endcsname{3.4}
\expandafter\def\csname res@maskin/delivered/all-orient-lo\endcsname{3.2}
\expandafter\def\csname res@maskin/delivered/detached-f1\endcsname{0.703}
\expandafter\def\csname res@maskin/delivered/detached-height\endcsname{0.65}
\expandafter\def\csname res@maskin/delivered/detached-orient\endcsname{3.5}
\expandafter\def\csname res@maskin/delivered/touch-f1\endcsname{0.687}
\expandafter\def\csname res@maskin/delivered/touch-height\endcsname{0.71}
\expandafter\def\csname res@maskin/delivered/touch-orient\endcsname{3.3}
\expandafter\def\csname res@maskin/detached-f1drop-median\endcsname{0.007}
\expandafter\def\csname res@maskin/detached-iou\endcsname{0.78}
\expandafter\def\csname res@maskin/detached-n\endcsname{6{,}120}
\expandafter\def\csname res@maskin/dilate/all-f1\endcsname{0.667}
\expandafter\def\csname res@maskin/dilate/all-f1-hi\endcsname{0.672}
\expandafter\def\csname res@maskin/dilate/all-f1-lo\endcsname{0.661}
\expandafter\def\csname res@maskin/dilate/all-height\endcsname{0.64}
\expandafter\def\csname res@maskin/dilate/all-height-hi\endcsname{0.66}
\expandafter\def\csname res@maskin/dilate/all-height-lo\endcsname{0.62}
\expandafter\def\csname res@maskin/dilate/all-orient\endcsname{3.5}
\expandafter\def\csname res@maskin/dilate/all-orient-hi\endcsname{3.5}
\expandafter\def\csname res@maskin/dilate/all-orient-lo\endcsname{3.4}
\expandafter\def\csname res@maskin/dilate/detached-f1\endcsname{0.665}
\expandafter\def\csname res@maskin/dilate/detached-height\endcsname{0.62}
\expandafter\def\csname res@maskin/dilate/detached-orient\endcsname{3.6}
\expandafter\def\csname res@maskin/dilate/touch-f1\endcsname{0.650}
\expandafter\def\csname res@maskin/dilate/touch-height\endcsname{0.69}
\expandafter\def\csname res@maskin/dilate/touch-orient\endcsname{3.4}
\expandafter\def\csname res@maskin/dtm/all-iou\endcsname{0.72}
\expandafter\def\csname res@maskin/dtm/delivered/all-f1\endcsname{0.679}
\expandafter\def\csname res@maskin/dtm/delivered/all-height\endcsname{0.57}
\expandafter\def\csname res@maskin/dtm/delivered/all-orient\endcsname{3.1}
\expandafter\def\csname res@maskin/dtm/delivered/detached-f1\endcsname{0.685}
\expandafter\def\csname res@maskin/dtm/delivered/detached-height\endcsname{0.57}
\expandafter\def\csname res@maskin/dtm/delivered/detached-orient\endcsname{3.2}
\expandafter\def\csname res@maskin/dtm/delivered/touch-f1\endcsname{0.663}
\expandafter\def\csname res@maskin/dtm/delivered/touch-height\endcsname{0.58}
\expandafter\def\csname res@maskin/dtm/delivered/touch-orient\endcsname{3.0}
\expandafter\def\csname res@maskin/dtm/detached-iou\endcsname{0.63}
\expandafter\def\csname res@maskin/dtm/meshfree/all-f1\endcsname{0.457}
\expandafter\def\csname res@maskin/dtm/meshfree/all-height\endcsname{0.80}
\expandafter\def\csname res@maskin/dtm/meshfree/all-orient\endcsname{7.0}
\expandafter\def\csname res@maskin/dtm/meshfree/detached-f1\endcsname{0.461}
\expandafter\def\csname res@maskin/dtm/meshfree/detached-height\endcsname{0.83}
\expandafter\def\csname res@maskin/dtm/meshfree/detached-orient\endcsname{6.9}
\expandafter\def\csname res@maskin/dtm/meshfree/touch-f1\endcsname{0.446}
\expandafter\def\csname res@maskin/dtm/meshfree/touch-height\endcsname{0.71}
\expandafter\def\csname res@maskin/dtm/meshfree/touch-orient\endcsname{7.3}
\expandafter\def\csname res@maskin/dtm/touch-iou\endcsname{0.60}
\expandafter\def\csname res@maskin/dus/all-iou\endcsname{0.83}
\expandafter\def\csname res@maskin/dus/delivered/all-f1\endcsname{0.650}
\expandafter\def\csname res@maskin/dus/delivered/all-height\endcsname{0.82}
\expandafter\def\csname res@maskin/dus/delivered/all-orient\endcsname{4.1}
\expandafter\def\csname res@maskin/dus/delivered/detached-f1\endcsname{0.643}
\expandafter\def\csname res@maskin/dus/delivered/detached-height\endcsname{0.84}
\expandafter\def\csname res@maskin/dus/delivered/detached-orient\endcsname{4.0}
\expandafter\def\csname res@maskin/dus/delivered/touch-f1\endcsname{0.660}
\expandafter\def\csname res@maskin/dus/delivered/touch-height\endcsname{0.79}
\expandafter\def\csname res@maskin/dus/delivered/touch-orient\endcsname{4.3}
\expandafter\def\csname res@maskin/dus/detached-iou\endcsname{0.82}
\expandafter\def\csname res@maskin/dus/meshfree/all-f1\endcsname{0.501}
\expandafter\def\csname res@maskin/dus/meshfree/all-height\endcsname{0.96}
\expandafter\def\csname res@maskin/dus/meshfree/all-orient\endcsname{5.7}
\expandafter\def\csname res@maskin/dus/meshfree/detached-f1\endcsname{0.504}
\expandafter\def\csname res@maskin/dus/meshfree/detached-height\endcsname{0.96}
\expandafter\def\csname res@maskin/dus/meshfree/detached-orient\endcsname{5.5}
\expandafter\def\csname res@maskin/dus/meshfree/touch-f1\endcsname{0.497}
\expandafter\def\csname res@maskin/dus/meshfree/touch-height\endcsname{0.96}
\expandafter\def\csname res@maskin/dus/meshfree/touch-orient\endcsname{6.2}
\expandafter\def\csname res@maskin/dus/touch-iou\endcsname{0.66}
\expandafter\def\csname res@maskin/edm/all-iou\endcsname{0.93}
\expandafter\def\csname res@maskin/edm/delivered/all-f1\endcsname{0.882}
\expandafter\def\csname res@maskin/edm/delivered/all-height\endcsname{0.29}
\expandafter\def\csname res@maskin/edm/delivered/all-orient\endcsname{3.0}
\expandafter\def\csname res@maskin/edm/delivered/detached-f1\endcsname{0.882}
\expandafter\def\csname res@maskin/edm/delivered/detached-height\endcsname{0.29}
\expandafter\def\csname res@maskin/edm/delivered/detached-orient\endcsname{3.0}
\expandafter\def\csname res@maskin/edm/delivered/touch-f1\endcsname{0.940}
\expandafter\def\csname res@maskin/edm/delivered/touch-height\endcsname{0.57}
\expandafter\def\csname res@maskin/edm/delivered/touch-orient\endcsname{3.3}
\expandafter\def\csname res@maskin/edm/detached-iou\endcsname{0.93}
\expandafter\def\csname res@maskin/edm/meshfree/all-f1\endcsname{0.826}
\expandafter\def\csname res@maskin/edm/meshfree/all-height\endcsname{0.32}
\expandafter\def\csname res@maskin/edm/meshfree/all-orient\endcsname{3.3}
\expandafter\def\csname res@maskin/edm/meshfree/detached-f1\endcsname{0.825}
\expandafter\def\csname res@maskin/edm/meshfree/detached-height\endcsname{0.32}
\expandafter\def\csname res@maskin/edm/meshfree/detached-orient\endcsname{3.3}
\expandafter\def\csname res@maskin/edm/meshfree/touch-f1\endcsname{0.925}
\expandafter\def\csname res@maskin/edm/meshfree/touch-height\endcsname{0.55}
\expandafter\def\csname res@maskin/edm/meshfree/touch-orient\endcsname{3.3}
\expandafter\def\csname res@maskin/edm/touch-iou\endcsname{0.92}
\expandafter\def\csname res@maskin/erode/all-f1\endcsname{0.667}
\expandafter\def\csname res@maskin/erode/all-f1-hi\endcsname{0.673}
\expandafter\def\csname res@maskin/erode/all-f1-lo\endcsname{0.661}
\expandafter\def\csname res@maskin/erode/all-height\endcsname{0.70}
\expandafter\def\csname res@maskin/erode/all-height-hi\endcsname{0.72}
\expandafter\def\csname res@maskin/erode/all-height-lo\endcsname{0.68}
\expandafter\def\csname res@maskin/erode/all-orient\endcsname{3.4}
\expandafter\def\csname res@maskin/erode/all-orient-hi\endcsname{3.5}
\expandafter\def\csname res@maskin/erode/all-orient-lo\endcsname{3.3}
\expandafter\def\csname res@maskin/erode/detached-f1\endcsname{0.664}
\expandafter\def\csname res@maskin/erode/detached-height\endcsname{0.69}
\expandafter\def\csname res@maskin/erode/detached-orient\endcsname{3.6}
\expandafter\def\csname res@maskin/erode/touch-f1\endcsname{0.651}
\expandafter\def\csname res@maskin/erode/touch-height\endcsname{0.75}
\expandafter\def\csname res@maskin/erode/touch-orient\endcsname{3.4}
\expandafter\def\csname res@maskin/footprint/all-f1\endcsname{0.713}
\expandafter\def\csname res@maskin/footprint/all-f1-hi\endcsname{0.719}
\expandafter\def\csname res@maskin/footprint/all-f1-lo\endcsname{0.707}
\expandafter\def\csname res@maskin/footprint/all-height\endcsname{0.67}
\expandafter\def\csname res@maskin/footprint/all-height-hi\endcsname{0.69}
\expandafter\def\csname res@maskin/footprint/all-height-lo\endcsname{0.66}
\expandafter\def\csname res@maskin/footprint/all-orient\endcsname{3.3}
\expandafter\def\csname res@maskin/footprint/all-orient-hi\endcsname{3.4}
\expandafter\def\csname res@maskin/footprint/all-orient-lo\endcsname{3.3}
\expandafter\def\csname res@maskin/footprint/detached-f1\endcsname{0.711}
\expandafter\def\csname res@maskin/footprint/detached-height\endcsname{0.66}
\expandafter\def\csname res@maskin/footprint/detached-orient\endcsname{3.5}
\expandafter\def\csname res@maskin/footprint/touch-f1\endcsname{0.694}
\expandafter\def\csname res@maskin/footprint/touch-height\endcsname{0.72}
\expandafter\def\csname res@maskin/footprint/touch-orient\endcsname{3.3}
\expandafter\def\csname res@maskin/meshfree/all-f1\endcsname{0.568}
\expandafter\def\csname res@maskin/meshfree/all-f1-hi\endcsname{0.575}
\expandafter\def\csname res@maskin/meshfree/all-f1-lo\endcsname{0.561}
\expandafter\def\csname res@maskin/meshfree/all-height\endcsname{0.80}
\expandafter\def\csname res@maskin/meshfree/all-height-hi\endcsname{0.82}
\expandafter\def\csname res@maskin/meshfree/all-height-lo\endcsname{0.78}
\expandafter\def\csname res@maskin/meshfree/all-orient\endcsname{4.7}
\expandafter\def\csname res@maskin/meshfree/all-orient-hi\endcsname{4.8}
\expandafter\def\csname res@maskin/meshfree/all-orient-lo\endcsname{4.6}
\expandafter\def\csname res@maskin/meshfree/detached-f1\endcsname{0.571}
\expandafter\def\csname res@maskin/meshfree/detached-height\endcsname{0.78}
\expandafter\def\csname res@maskin/meshfree/detached-orient\endcsname{4.8}
\expandafter\def\csname res@maskin/meshfree/touch-f1\endcsname{0.533}
\expandafter\def\csname res@maskin/meshfree/touch-height\endcsname{0.84}
\expandafter\def\csname res@maskin/meshfree/touch-orient\endcsname{4.9}
\expandafter\def\csname res@maskin/mst/all-iou\endcsname{0.83}
\expandafter\def\csname res@maskin/mst/delivered/all-f1\endcsname{0.623}
\expandafter\def\csname res@maskin/mst/delivered/all-height\endcsname{0.70}
\expandafter\def\csname res@maskin/mst/delivered/all-orient\endcsname{3.9}
\expandafter\def\csname res@maskin/mst/delivered/detached-f1\endcsname{0.634}
\expandafter\def\csname res@maskin/mst/delivered/detached-height\endcsname{0.68}
\expandafter\def\csname res@maskin/mst/delivered/detached-orient\endcsname{4.0}
\expandafter\def\csname res@maskin/mst/delivered/touch-f1\endcsname{0.597}
\expandafter\def\csname res@maskin/mst/delivered/touch-height\endcsname{0.75}
\expandafter\def\csname res@maskin/mst/delivered/touch-orient\endcsname{3.7}
\expandafter\def\csname res@maskin/mst/detached-iou\endcsname{0.79}
\expandafter\def\csname res@maskin/mst/meshfree/all-f1\endcsname{0.467}
\expandafter\def\csname res@maskin/mst/meshfree/all-height\endcsname{0.83}
\expandafter\def\csname res@maskin/mst/meshfree/all-orient\endcsname{6.6}
\expandafter\def\csname res@maskin/mst/meshfree/detached-f1\endcsname{0.484}
\expandafter\def\csname res@maskin/mst/meshfree/detached-height\endcsname{0.81}
\expandafter\def\csname res@maskin/mst/meshfree/detached-orient\endcsname{6.5}
\expandafter\def\csname res@maskin/mst/meshfree/touch-f1\endcsname{0.428}
\expandafter\def\csname res@maskin/mst/meshfree/touch-height\endcsname{0.90}
\expandafter\def\csname res@maskin/mst/meshfree/touch-orient\endcsname{6.6}
\expandafter\def\csname res@maskin/mst/touch-iou\endcsname{0.60}
\expandafter\def\csname res@maskin/mtl/all-iou\endcsname{0.83}
\expandafter\def\csname res@maskin/mtl/delivered/all-f1\endcsname{0.767}
\expandafter\def\csname res@maskin/mtl/delivered/all-height\endcsname{0.77}
\expandafter\def\csname res@maskin/mtl/delivered/all-orient\endcsname{2.4}
\expandafter\def\csname res@maskin/mtl/delivered/touch-f1\endcsname{0.767}
\expandafter\def\csname res@maskin/mtl/delivered/touch-height\endcsname{0.77}
\expandafter\def\csname res@maskin/mtl/delivered/touch-orient\endcsname{2.4}
\expandafter\def\csname res@maskin/mtl/meshfree/all-f1\endcsname{0.653}
\expandafter\def\csname res@maskin/mtl/meshfree/all-height\endcsname{0.97}
\expandafter\def\csname res@maskin/mtl/meshfree/all-orient\endcsname{2.7}
\expandafter\def\csname res@maskin/mtl/meshfree/touch-f1\endcsname{0.653}
\expandafter\def\csname res@maskin/mtl/meshfree/touch-height\endcsname{0.97}
\expandafter\def\csname res@maskin/mtl/meshfree/touch-orient\endcsname{2.7}
\expandafter\def\csname res@maskin/mtl/touch-iou\endcsname{0.81}
\expandafter\def\csname res@maskin/shift/all-f1\endcsname{0.592}
\expandafter\def\csname res@maskin/shift/all-f1-hi\endcsname{0.597}
\expandafter\def\csname res@maskin/shift/all-f1-lo\endcsname{0.587}
\expandafter\def\csname res@maskin/shift/all-height\endcsname{0.66}
\expandafter\def\csname res@maskin/shift/all-height-hi\endcsname{0.67}
\expandafter\def\csname res@maskin/shift/all-height-lo\endcsname{0.64}
\expandafter\def\csname res@maskin/shift/all-orient\endcsname{3.7}
\expandafter\def\csname res@maskin/shift/all-orient-hi\endcsname{3.8}
\expandafter\def\csname res@maskin/shift/all-orient-lo\endcsname{3.7}
\expandafter\def\csname res@maskin/shift/detached-f1\endcsname{0.587}
\expandafter\def\csname res@maskin/shift/detached-height\endcsname{0.64}
\expandafter\def\csname res@maskin/shift/detached-orient\endcsname{3.9}
\expandafter\def\csname res@maskin/shift/touch-f1\endcsname{0.583}
\expandafter\def\csname res@maskin/shift/touch-height\endcsname{0.71}
\expandafter\def\csname res@maskin/shift/touch-orient\endcsname{3.7}
\expandafter\def\csname res@maskin/touch-f1drop-median\endcsname{0.050}
\expandafter\def\csname res@maskin/touch-iou\endcsname{0.63}
\expandafter\def\csname res@maskin/touch-n\endcsname{2{,}220}
\expandafter\def\csname res@maskin/white/all-f1\endcsname{0.137}
\expandafter\def\csname res@maskin/white/all-f1-hi\endcsname{0.141}
\expandafter\def\csname res@maskin/white/all-f1-lo\endcsname{0.135}
\expandafter\def\csname res@maskin/white/all-height\endcsname{0.99}
\expandafter\def\csname res@maskin/white/all-height-hi\endcsname{1.01}
\expandafter\def\csname res@maskin/white/all-height-lo\endcsname{0.97}
\expandafter\def\csname res@maskin/white/all-orient\endcsname{6.8}
\expandafter\def\csname res@maskin/white/all-orient-hi\endcsname{6.8}
\expandafter\def\csname res@maskin/white/all-orient-lo\endcsname{6.7}
\expandafter\def\csname res@maskin/white/detached-f1\endcsname{0.140}
\expandafter\def\csname res@maskin/white/detached-height\endcsname{0.97}
\expandafter\def\csname res@maskin/white/detached-orient\endcsname{6.9}
\expandafter\def\csname res@maskin/white/touch-f1\endcsname{0.127}
\expandafter\def\csname res@maskin/white/touch-height\endcsname{1.03}
\expandafter\def\csname res@maskin/white/touch-orient\endcsname{6.7}
\expandafter\def\csname res@maskin/wlg/all-iou\endcsname{0.83}
\expandafter\def\csname res@maskin/wlg/delivered/all-f1\endcsname{0.537}
\expandafter\def\csname res@maskin/wlg/delivered/all-height\endcsname{0.95}
\expandafter\def\csname res@maskin/wlg/delivered/all-orient\endcsname{4.5}
\expandafter\def\csname res@maskin/wlg/delivered/detached-f1\endcsname{0.533}
\expandafter\def\csname res@maskin/wlg/delivered/detached-height\endcsname{0.96}
\expandafter\def\csname res@maskin/wlg/delivered/detached-orient\endcsname{4.5}
\expandafter\def\csname res@maskin/wlg/delivered/touch-f1\endcsname{0.606}
\expandafter\def\csname res@maskin/wlg/delivered/touch-height\endcsname{0.76}
\expandafter\def\csname res@maskin/wlg/delivered/touch-orient\endcsname{3.6}
\expandafter\def\csname res@maskin/wlg/detached-iou\endcsname{0.82}
\expandafter\def\csname res@maskin/wlg/meshfree/all-f1\endcsname{0.461}
\expandafter\def\csname res@maskin/wlg/meshfree/all-height\endcsname{1.09}
\expandafter\def\csname res@maskin/wlg/meshfree/all-orient\endcsname{4.6}
\expandafter\def\csname res@maskin/wlg/meshfree/detached-f1\endcsname{0.458}
\expandafter\def\csname res@maskin/wlg/meshfree/detached-height\endcsname{1.10}
\expandafter\def\csname res@maskin/wlg/meshfree/detached-orient\endcsname{4.7}
\expandafter\def\csname res@maskin/wlg/meshfree/touch-f1\endcsname{0.522}
\expandafter\def\csname res@maskin/wlg/meshfree/touch-height\endcsname{1.08}
\expandafter\def\csname res@maskin/wlg/meshfree/touch-orient\endcsname{4.0}
\expandafter\def\csname res@maskin/wlg/touch-iou\endcsname{0.72}
\expandafter\def\csname res@maskin/zrh/all-iou\endcsname{0.53}
\expandafter\def\csname res@maskin/zrh/delivered/all-f1\endcsname{0.665}
\expandafter\def\csname res@maskin/zrh/delivered/all-height\endcsname{0.99}
\expandafter\def\csname res@maskin/zrh/delivered/all-orient\endcsname{3.4}
\expandafter\def\csname res@maskin/zrh/delivered/detached-f1\endcsname{0.645}
\expandafter\def\csname res@maskin/zrh/delivered/detached-height\endcsname{1.00}
\expandafter\def\csname res@maskin/zrh/delivered/detached-orient\endcsname{3.7}
\expandafter\def\csname res@maskin/zrh/delivered/touch-f1\endcsname{0.701}
\expandafter\def\csname res@maskin/zrh/delivered/touch-height\endcsname{0.99}
\expandafter\def\csname res@maskin/zrh/delivered/touch-orient\endcsname{2.8}
\expandafter\def\csname res@maskin/zrh/detached-iou\endcsname{0.55}
\expandafter\def\csname res@maskin/zrh/meshfree/all-f1\endcsname{0.499}
\expandafter\def\csname res@maskin/zrh/meshfree/all-height\endcsname{1.08}
\expandafter\def\csname res@maskin/zrh/meshfree/all-orient\endcsname{4.5}
\expandafter\def\csname res@maskin/zrh/meshfree/detached-f1\endcsname{0.495}
\expandafter\def\csname res@maskin/zrh/meshfree/detached-height\endcsname{1.08}
\expandafter\def\csname res@maskin/zrh/meshfree/detached-orient\endcsname{4.8}
\expandafter\def\csname res@maskin/zrh/meshfree/touch-f1\endcsname{0.506}
\expandafter\def\csname res@maskin/zrh/meshfree/touch-height\endcsname{1.08}
\expandafter\def\csname res@maskin/zrh/meshfree/touch-orient\endcsname{4.1}
\expandafter\def\csname res@maskin/zrh/touch-iou\endcsname{0.49}
\expandafter\def\csname res@masks/bon/box-fpiou\endcsname{0.79}
\expandafter\def\csname res@masks/bon/box-score\endcsname{0.77}
\expandafter\def\csname res@masks/bon/box-smallest\endcsname{0.77}
\expandafter\def\csname res@masks/bon/point-fpiou\endcsname{0.71}
\expandafter\def\csname res@masks/bon/point-score\endcsname{0.55}
\expandafter\def\csname res@masks/bon/point-smallest\endcsname{0.45}
\expandafter\def\csname res@masks/bs/box-fpiou\endcsname{0.83}
\expandafter\def\csname res@masks/bs/box-score\endcsname{0.80}
\expandafter\def\csname res@masks/bs/box-smallest\endcsname{0.79}
\expandafter\def\csname res@masks/bs/point-fpiou\endcsname{0.56}
\expandafter\def\csname res@masks/bs/point-score\endcsname{0.41}
\expandafter\def\csname res@masks/bs/point-smallest\endcsname{0.33}
\expandafter\def\csname res@masks/cgn/box-fpiou\endcsname{0.81}
\expandafter\def\csname res@masks/cgn/box-score\endcsname{0.79}
\expandafter\def\csname res@masks/cgn/box-smallest\endcsname{0.78}
\expandafter\def\csname res@masks/cgn/point-fpiou\endcsname{0.70}
\expandafter\def\csname res@masks/cgn/point-score\endcsname{0.52}
\expandafter\def\csname res@masks/cgn/point-smallest\endcsname{0.42}
\expandafter\def\csname res@masks/cgy/box-fpiou\endcsname{0.93}
\expandafter\def\csname res@masks/cgy/box-score\endcsname{0.92}
\expandafter\def\csname res@masks/cgy/box-smallest\endcsname{0.92}
\expandafter\def\csname res@masks/cgy/point-fpiou\endcsname{0.91}
\expandafter\def\csname res@masks/cgy/point-score\endcsname{0.87}
\expandafter\def\csname res@masks/cgy/point-smallest\endcsname{0.38}
\expandafter\def\csname res@masks/cpt/box-fpiou\endcsname{0.83}
\expandafter\def\csname res@masks/cpt/box-score\endcsname{0.81}
\expandafter\def\csname res@masks/cpt/box-smallest\endcsname{0.81}
\expandafter\def\csname res@masks/cpt/point-fpiou\endcsname{0.77}
\expandafter\def\csname res@masks/cpt/point-score\endcsname{0.65}
\expandafter\def\csname res@masks/cpt/point-smallest\endcsname{0.43}
\expandafter\def\csname res@masks/dtm/box-fpiou\endcsname{0.82}
\expandafter\def\csname res@masks/dtm/box-score\endcsname{0.81}
\expandafter\def\csname res@masks/dtm/box-smallest\endcsname{0.79}
\expandafter\def\csname res@masks/dtm/point-fpiou\endcsname{0.74}
\expandafter\def\csname res@masks/dtm/point-score\endcsname{0.51}
\expandafter\def\csname res@masks/dtm/point-smallest\endcsname{0.44}
\expandafter\def\csname res@masks/dus/box-fpiou\endcsname{0.82}
\expandafter\def\csname res@masks/dus/box-score\endcsname{0.80}
\expandafter\def\csname res@masks/dus/box-smallest\endcsname{0.79}
\expandafter\def\csname res@masks/dus/point-fpiou\endcsname{0.70}
\expandafter\def\csname res@masks/dus/point-score\endcsname{0.52}
\expandafter\def\csname res@masks/dus/point-smallest\endcsname{0.44}
\expandafter\def\csname res@masks/edm/box-fpiou\endcsname{0.94}
\expandafter\def\csname res@masks/edm/box-score\endcsname{0.93}
\expandafter\def\csname res@masks/edm/box-smallest\endcsname{0.93}
\expandafter\def\csname res@masks/edm/point-fpiou\endcsname{0.93}
\expandafter\def\csname res@masks/edm/point-score\endcsname{0.91}
\expandafter\def\csname res@masks/edm/point-smallest\endcsname{0.45}
\expandafter\def\csname res@masks/mst/box-fpiou\endcsname{0.82}
\expandafter\def\csname res@masks/mst/box-score\endcsname{0.81}
\expandafter\def\csname res@masks/mst/box-smallest\endcsname{0.79}
\expandafter\def\csname res@masks/mst/point-fpiou\endcsname{0.74}
\expandafter\def\csname res@masks/mst/point-score\endcsname{0.55}
\expandafter\def\csname res@masks/mst/point-smallest\endcsname{0.43}
\expandafter\def\csname res@masks/mtl/box-fpiou\endcsname{0.89}
\expandafter\def\csname res@masks/mtl/box-score\endcsname{0.88}
\expandafter\def\csname res@masks/mtl/box-smallest\endcsname{0.87}
\expandafter\def\csname res@masks/mtl/point-fpiou\endcsname{0.84}
\expandafter\def\csname res@masks/mtl/point-score\endcsname{0.74}
\expandafter\def\csname res@masks/mtl/point-smallest\endcsname{0.65}
\expandafter\def\csname res@masks/n\endcsname{2{,}000}
\expandafter\def\csname res@masks/wlg/box-fpiou\endcsname{0.93}
\expandafter\def\csname res@masks/wlg/box-score\endcsname{0.91}
\expandafter\def\csname res@masks/wlg/box-smallest\endcsname{0.91}
\expandafter\def\csname res@masks/wlg/point-fpiou\endcsname{0.91}
\expandafter\def\csname res@masks/wlg/point-score\endcsname{0.85}
\expandafter\def\csname res@masks/wlg/point-smallest\endcsname{0.44}
\expandafter\def\csname res@masks/zrh/box-fpiou\endcsname{0.84}
\expandafter\def\csname res@masks/zrh/box-score\endcsname{0.81}
\expandafter\def\csname res@masks/zrh/box-smallest\endcsname{0.78}
\expandafter\def\csname res@masks/zrh/point-fpiou\endcsname{0.57}
\expandafter\def\csname res@masks/zrh/point-score\endcsname{0.42}
\expandafter\def\csname res@masks/zrh/point-smallest\endcsname{0.30}
\expandafter\def\csname res@p2/aim2pc/f1\endcsname{0.503}
\expandafter\def\csname res@p2/aim2pc/f1-gap\endcsname{$-$0.030}
\expandafter\def\csname res@p2/aim2pc/f1-hi\endcsname{0.515}
\expandafter\def\csname res@p2/aim2pc/f1-lo\endcsname{0.493}
\expandafter\def\csname res@p2/aim2pc/kid\endcsname{29.9}
\expandafter\def\csname res@p2/aim2pc/orient\endcsname{8.25}
\expandafter\def\csname res@p2/aim2pc/orient-gap\endcsname{+0.89}
\expandafter\def\csname res@p2/aim2pc/orient-hi\endcsname{8.50}
\expandafter\def\csname res@p2/aim2pc/orient-lo\endcsname{7.99}
\expandafter\def\csname res@p2/dav2/f1\endcsname{0.696}
\expandafter\def\csname res@p2/dav2/f1-gap\endcsname{$-$0.133}
\expandafter\def\csname res@p2/dav2/f1-hi\endcsname{0.705}
\expandafter\def\csname res@p2/dav2/f1-lo\endcsname{0.687}
\expandafter\def\csname res@p2/dav2/height\endcsname{1.09}
\expandafter\def\csname res@p2/dav2/height-gap\endcsname{+0.92}
\expandafter\def\csname res@p2/dav2/height-hi\endcsname{1.13}
\expandafter\def\csname res@p2/dav2/height-lo\endcsname{1.05}
\expandafter\def\csname res@p2/dav2/kid\endcsname{241.5}
\expandafter\def\csname res@p2/dav2/orient\endcsname{5.96}
\expandafter\def\csname res@p2/dav2/orient-gap\endcsname{+1.21}
\expandafter\def\csname res@p2/dav2/orient-hi\endcsname{6.06}
\expandafter\def\csname res@p2/dav2/orient-lo\endcsname{5.88}
\expandafter\def\csname res@p2/flat/f1\endcsname{0.470}
\expandafter\def\csname res@p2/flat/height\endcsname{1.77}
\expandafter\def\csname res@p2/flat/orient\endcsname{12.13}
\expandafter\def\csname res@p2/htcdc/f1\endcsname{0.590}
\expandafter\def\csname res@p2/htcdc/f1-gap\endcsname{$-$0.139}
\expandafter\def\csname res@p2/htcdc/f1-hi\endcsname{0.600}
\expandafter\def\csname res@p2/htcdc/f1-lo\endcsname{0.580}
\expandafter\def\csname res@p2/htcdc/height\endcsname{1.07}
\expandafter\def\csname res@p2/htcdc/height-gap\endcsname{+0.32}
\expandafter\def\csname res@p2/htcdc/height-hi\endcsname{1.11}
\expandafter\def\csname res@p2/htcdc/height-lo\endcsname{1.03}
\expandafter\def\csname res@p2/htcdc/kid\endcsname{90.1}
\expandafter\def\csname res@p2/htcdc/orient\endcsname{6.70}
\expandafter\def\csname res@p2/htcdc/orient-gap\endcsname{+0.84}
\expandafter\def\csname res@p2/htcdc/orient-hi\endcsname{6.81}
\expandafter\def\csname res@p2/htcdc/orient-lo\endcsname{6.59}
\expandafter\def\csname res@p2/marigoldv2/f1\endcsname{0.685}
\expandafter\def\csname res@p2/marigoldv2/f1-gap\endcsname{$-$0.043}
\expandafter\def\csname res@p2/marigoldv2/f1-hi\endcsname{0.695}
\expandafter\def\csname res@p2/marigoldv2/f1-lo\endcsname{0.675}
\expandafter\def\csname res@p2/marigoldv2/height\endcsname{1.06}
\expandafter\def\csname res@p2/marigoldv2/height-gap\endcsname{+0.12}
\expandafter\def\csname res@p2/marigoldv2/height-hi\endcsname{1.09}
\expandafter\def\csname res@p2/marigoldv2/height-lo\endcsname{1.02}
\expandafter\def\csname res@p2/marigoldv2/kid\endcsname{346.6}
\expandafter\def\csname res@p2/marigoldv2/orient\endcsname{6.55}
\expandafter\def\csname res@p2/marigoldv2/orient-gap\endcsname{$-$0.92}
\expandafter\def\csname res@p2/marigoldv2/orient-hi\endcsname{6.64}
\expandafter\def\csname res@p2/marigoldv2/orient-lo\endcsname{6.47}
\expandafter\def\csname res@p2/n\endcsname{2{,}627}
\expandafter\def\csname res@p2/ours/f1\endcsname{0.703}
\expandafter\def\csname res@p2/ours/f1-gap\endcsname{$-$0.141}
\expandafter\def\csname res@p2/ours/f1-hi\endcsname{0.713}
\expandafter\def\csname res@p2/ours/f1-lo\endcsname{0.693}
\expandafter\def\csname res@p2/ours/height\endcsname{0.90}
\expandafter\def\csname res@p2/ours/height-gap\endcsname{+0.51}
\expandafter\def\csname res@p2/ours/height-hi\endcsname{0.93}
\expandafter\def\csname res@p2/ours/height-lo\endcsname{0.86}
\expandafter\def\csname res@p2/ours/kid\endcsname{3.9}
\expandafter\def\csname res@p2/ours/orient\endcsname{4.35}
\expandafter\def\csname res@p2/ours/orient-gap\endcsname{+1.13}
\expandafter\def\csname res@p2/ours/orient-hi\endcsname{4.48}
\expandafter\def\csname res@p2/ours/orient-lo\endcsname{4.23}
\expandafter\def\csname res@p2/rs3dada/f1\endcsname{0.619}
\expandafter\def\csname res@p2/rs3dada/f1-gap\endcsname{$-$0.151}
\expandafter\def\csname res@p2/rs3dada/f1-hi\endcsname{0.628}
\expandafter\def\csname res@p2/rs3dada/f1-lo\endcsname{0.611}
\expandafter\def\csname res@p2/rs3dada/height\endcsname{0.98}
\expandafter\def\csname res@p2/rs3dada/height-gap\endcsname{+0.64}
\expandafter\def\csname res@p2/rs3dada/height-hi\endcsname{1.02}
\expandafter\def\csname res@p2/rs3dada/height-lo\endcsname{0.94}
\expandafter\def\csname res@p2/rs3dada/kid\endcsname{460.4}
\expandafter\def\csname res@p2/rs3dada/orient\endcsname{9.56}
\expandafter\def\csname res@p2/rs3dada/orient-gap\endcsname{+1.36}
\expandafter\def\csname res@p2/rs3dada/orient-hi\endcsname{9.67}
\expandafter\def\csname res@p2/rs3dada/orient-lo\endcsname{9.45}
\expandafter\def\csname res@p2_gap/aim2pc/f1/gap\endcsname{$-$0.030}
\expandafter\def\csname res@p2_gap/aim2pc/f1/hi\endcsname{$-$0.021}
\expandafter\def\csname res@p2_gap/aim2pc/f1/lo\endcsname{$-$0.039}
\expandafter\def\csname res@p2_gap/aim2pc/f1/p1\endcsname{0.486}
\expandafter\def\csname res@p2_gap/aim2pc/f1/p2\endcsname{0.456}
\expandafter\def\csname res@p2_gap/aim2pc/f1/seen\endcsname{+0.022}
\expandafter\def\csname res@p2_gap/aim2pc/f1/seen-hi\endcsname{+0.024}
\expandafter\def\csname res@p2_gap/aim2pc/f1/seen-lo\endcsname{+0.020}
\expandafter\def\csname res@p2_gap/aim2pc/orient/gap\endcsname{+0.89}
\expandafter\def\csname res@p2_gap/aim2pc/orient/hi\endcsname{+1.09}
\expandafter\def\csname res@p2_gap/aim2pc/orient/lo\endcsname{+0.69}
\expandafter\def\csname res@p2_gap/aim2pc/orient/p1\endcsname{6.12}
\expandafter\def\csname res@p2_gap/aim2pc/orient/p2\endcsname{7.00}
\expandafter\def\csname res@p2_gap/aim2pc/orient/seen\endcsname{$-$0.44}
\expandafter\def\csname res@p2_gap/aim2pc/orient/seen-hi\endcsname{$-$0.38}
\expandafter\def\csname res@p2_gap/aim2pc/orient/seen-lo\endcsname{$-$0.50}
\expandafter\def\csname res@p2_gap/dav2/f1/gap\endcsname{$-$0.133}
\expandafter\def\csname res@p2_gap/dav2/f1/hi\endcsname{$-$0.117}
\expandafter\def\csname res@p2_gap/dav2/f1/lo\endcsname{$-$0.149}
\expandafter\def\csname res@p2_gap/dav2/f1/p1\endcsname{0.797}
\expandafter\def\csname res@p2_gap/dav2/f1/p2\endcsname{0.664}
\expandafter\def\csname res@p2_gap/dav2/f1/seen\endcsname{$-$0.006}
\expandafter\def\csname res@p2_gap/dav2/f1/seen-hi\endcsname{$-$0.003}
\expandafter\def\csname res@p2_gap/dav2/f1/seen-lo\endcsname{$-$0.008}
\expandafter\def\csname res@p2_gap/dav2/height/gap\endcsname{+0.92}
\expandafter\def\csname res@p2_gap/dav2/height/hi\endcsname{+1.00}
\expandafter\def\csname res@p2_gap/dav2/height/lo\endcsname{+0.84}
\expandafter\def\csname res@p2_gap/dav2/height/p1\endcsname{0.37}
\expandafter\def\csname res@p2_gap/dav2/height/p2\endcsname{1.29}
\expandafter\def\csname res@p2_gap/dav2/height/seen\endcsname{+0.01}
\expandafter\def\csname res@p2_gap/dav2/height/seen-hi\endcsname{+0.02}
\expandafter\def\csname res@p2_gap/dav2/height/seen-lo\endcsname{0.00}
\expandafter\def\csname res@p2_gap/dav2/orient/gap\endcsname{+1.21}
\expandafter\def\csname res@p2_gap/dav2/orient/hi\endcsname{+1.32}
\expandafter\def\csname res@p2_gap/dav2/orient/lo\endcsname{+1.12}
\expandafter\def\csname res@p2_gap/dav2/orient/p1\endcsname{4.19}
\expandafter\def\csname res@p2_gap/dav2/orient/p2\endcsname{5.41}
\expandafter\def\csname res@p2_gap/dav2/orient/seen\endcsname{+0.09}
\expandafter\def\csname res@p2_gap/dav2/orient/seen-hi\endcsname{+0.10}
\expandafter\def\csname res@p2_gap/dav2/orient/seen-lo\endcsname{+0.07}
\expandafter\def\csname res@p2_gap/htcdc/f1/gap\endcsname{$-$0.139}
\expandafter\def\csname res@p2_gap/htcdc/f1/hi\endcsname{$-$0.123}
\expandafter\def\csname res@p2_gap/htcdc/f1/lo\endcsname{$-$0.155}
\expandafter\def\csname res@p2_gap/htcdc/f1/p1\endcsname{0.733}
\expandafter\def\csname res@p2_gap/htcdc/f1/p2\endcsname{0.594}
\expandafter\def\csname res@p2_gap/htcdc/f1/seen\endcsname{$-$0.006}
\expandafter\def\csname res@p2_gap/htcdc/f1/seen-hi\endcsname{$-$0.002}
\expandafter\def\csname res@p2_gap/htcdc/f1/seen-lo\endcsname{$-$0.009}
\expandafter\def\csname res@p2_gap/htcdc/height/gap\endcsname{+0.32}
\expandafter\def\csname res@p2_gap/htcdc/height/hi\endcsname{+0.37}
\expandafter\def\csname res@p2_gap/htcdc/height/lo\endcsname{+0.28}
\expandafter\def\csname res@p2_gap/htcdc/height/p1\endcsname{0.45}
\expandafter\def\csname res@p2_gap/htcdc/height/p2\endcsname{0.78}
\expandafter\def\csname res@p2_gap/htcdc/height/seen\endcsname{$-$0.02}
\expandafter\def\csname res@p2_gap/htcdc/height/seen-hi\endcsname{$-$0.01}
\expandafter\def\csname res@p2_gap/htcdc/height/seen-lo\endcsname{$-$0.04}
\expandafter\def\csname res@p2_gap/htcdc/orient/gap\endcsname{+0.84}
\expandafter\def\csname res@p2_gap/htcdc/orient/hi\endcsname{+0.99}
\expandafter\def\csname res@p2_gap/htcdc/orient/lo\endcsname{+0.70}
\expandafter\def\csname res@p2_gap/htcdc/orient/p1\endcsname{5.23}
\expandafter\def\csname res@p2_gap/htcdc/orient/p2\endcsname{6.07}
\expandafter\def\csname res@p2_gap/htcdc/orient/seen\endcsname{+0.13}
\expandafter\def\csname res@p2_gap/htcdc/orient/seen-hi\endcsname{+0.15}
\expandafter\def\csname res@p2_gap/htcdc/orient/seen-lo\endcsname{+0.10}
\expandafter\def\csname res@p2_gap/marigoldv2/f1/gap\endcsname{$-$0.043}
\expandafter\def\csname res@p2_gap/marigoldv2/f1/hi\endcsname{$-$0.026}
\expandafter\def\csname res@p2_gap/marigoldv2/f1/lo\endcsname{$-$0.059}
\expandafter\def\csname res@p2_gap/marigoldv2/f1/p1\endcsname{0.691}
\expandafter\def\csname res@p2_gap/marigoldv2/f1/p2\endcsname{0.648}
\expandafter\def\csname res@p2_gap/marigoldv2/f1/seen\endcsname{+0.037}
\expandafter\def\csname res@p2_gap/marigoldv2/f1/seen-hi\endcsname{+0.041}
\expandafter\def\csname res@p2_gap/marigoldv2/f1/seen-lo\endcsname{+0.034}
\expandafter\def\csname res@p2_gap/marigoldv2/height/gap\endcsname{+0.12}
\expandafter\def\csname res@p2_gap/marigoldv2/height/hi\endcsname{+0.19}
\expandafter\def\csname res@p2_gap/marigoldv2/height/lo\endcsname{+0.06}
\expandafter\def\csname res@p2_gap/marigoldv2/height/p1\endcsname{0.54}
\expandafter\def\csname res@p2_gap/marigoldv2/height/p2\endcsname{0.66}
\expandafter\def\csname res@p2_gap/marigoldv2/height/seen\endcsname{$-$0.01}
\expandafter\def\csname res@p2_gap/marigoldv2/height/seen-hi\endcsname{+0.01}
\expandafter\def\csname res@p2_gap/marigoldv2/height/seen-lo\endcsname{$-$0.02}
\expandafter\def\csname res@p2_gap/marigoldv2/orient/gap\endcsname{$-$0.92}
\expandafter\def\csname res@p2_gap/marigoldv2/orient/hi\endcsname{$-$0.80}
\expandafter\def\csname res@p2_gap/marigoldv2/orient/lo\endcsname{$-$1.06}
\expandafter\def\csname res@p2_gap/marigoldv2/orient/p1\endcsname{6.83}
\expandafter\def\csname res@p2_gap/marigoldv2/orient/p2\endcsname{5.91}
\expandafter\def\csname res@p2_gap/marigoldv2/orient/seen\endcsname{$-$1.05}
\expandafter\def\csname res@p2_gap/marigoldv2/orient/seen-hi\endcsname{$-$1.02}
\expandafter\def\csname res@p2_gap/marigoldv2/orient/seen-lo\endcsname{$-$1.08}
\expandafter\def\csname res@p2_gap/ours/f1/gap\endcsname{$-$0.141}
\expandafter\def\csname res@p2_gap/ours/f1/hi\endcsname{$-$0.123}
\expandafter\def\csname res@p2_gap/ours/f1/lo\endcsname{$-$0.160}
\expandafter\def\csname res@p2_gap/ours/f1/p1\endcsname{0.800}
\expandafter\def\csname res@p2_gap/ours/f1/p2\endcsname{0.658}
\expandafter\def\csname res@p2_gap/ours/f1/seen\endcsname{+0.005}
\expandafter\def\csname res@p2_gap/ours/f1/seen-hi\endcsname{+0.008}
\expandafter\def\csname res@p2_gap/ours/f1/seen-lo\endcsname{+0.002}
\expandafter\def\csname res@p2_gap/ours/height/gap\endcsname{+0.51}
\expandafter\def\csname res@p2_gap/ours/height/hi\endcsname{+0.58}
\expandafter\def\csname res@p2_gap/ours/height/lo\endcsname{+0.45}
\expandafter\def\csname res@p2_gap/ours/height/p1\endcsname{0.36}
\expandafter\def\csname res@p2_gap/ours/height/p2\endcsname{0.87}
\expandafter\def\csname res@p2_gap/ours/height/seen\endcsname{0.00}
\expandafter\def\csname res@p2_gap/ours/height/seen-hi\endcsname{+0.01}
\expandafter\def\csname res@p2_gap/ours/height/seen-lo\endcsname{$-$0.01}
\expandafter\def\csname res@p2_gap/ours/orient/gap\endcsname{+1.13}
\expandafter\def\csname res@p2_gap/ours/orient/hi\endcsname{+1.34}
\expandafter\def\csname res@p2_gap/ours/orient/lo\endcsname{+0.96}
\expandafter\def\csname res@p2_gap/ours/orient/p1\endcsname{2.93}
\expandafter\def\csname res@p2_gap/ours/orient/p2\endcsname{4.06}
\expandafter\def\csname res@p2_gap/ours/orient/seen\endcsname{$-$0.01}
\expandafter\def\csname res@p2_gap/ours/orient/seen-hi\endcsname{+0.02}
\expandafter\def\csname res@p2_gap/ours/orient/seen-lo\endcsname{$-$0.05}
\expandafter\def\csname res@p2_gap/rs3dada/f1/gap\endcsname{$-$0.151}
\expandafter\def\csname res@p2_gap/rs3dada/f1/hi\endcsname{$-$0.136}
\expandafter\def\csname res@p2_gap/rs3dada/f1/lo\endcsname{$-$0.165}
\expandafter\def\csname res@p2_gap/rs3dada/f1/p1\endcsname{0.733}
\expandafter\def\csname res@p2_gap/rs3dada/f1/p2\endcsname{0.582}
\expandafter\def\csname res@p2_gap/rs3dada/f1/seen\endcsname{+0.009}
\expandafter\def\csname res@p2_gap/rs3dada/f1/seen-hi\endcsname{+0.011}
\expandafter\def\csname res@p2_gap/rs3dada/f1/seen-lo\endcsname{+0.007}
\expandafter\def\csname res@p2_gap/rs3dada/height/gap\endcsname{+0.64}
\expandafter\def\csname res@p2_gap/rs3dada/height/hi\endcsname{+0.71}
\expandafter\def\csname res@p2_gap/rs3dada/height/lo\endcsname{+0.55}
\expandafter\def\csname res@p2_gap/rs3dada/height/p1\endcsname{0.36}
\expandafter\def\csname res@p2_gap/rs3dada/height/p2\endcsname{1.00}
\expandafter\def\csname res@p2_gap/rs3dada/height/seen\endcsname{$-$0.04}
\expandafter\def\csname res@p2_gap/rs3dada/height/seen-hi\endcsname{$-$0.03}
\expandafter\def\csname res@p2_gap/rs3dada/height/seen-lo\endcsname{$-$0.04}
\expandafter\def\csname res@p2_gap/rs3dada/orient/gap\endcsname{+1.36}
\expandafter\def\csname res@p2_gap/rs3dada/orient/hi\endcsname{+1.48}
\expandafter\def\csname res@p2_gap/rs3dada/orient/lo\endcsname{+1.25}
\expandafter\def\csname res@p2_gap/rs3dada/orient/p1\endcsname{7.92}
\expandafter\def\csname res@p2_gap/rs3dada/orient/p2\endcsname{9.28}
\expandafter\def\csname res@p2_gap/rs3dada/orient/seen\endcsname{$-$0.07}
\expandafter\def\csname res@p2_gap/rs3dada/orient/seen-hi\endcsname{$-$0.06}
\expandafter\def\csname res@p2_gap/rs3dada/orient/seen-lo\endcsname{$-$0.09}
\expandafter\def\csname res@percity/bon/f1-dav2\endcsname{0.576}
\expandafter\def\csname res@percity/bon/f1-htcdc\endcsname{0.529}
\expandafter\def\csname res@percity/bon/f1-ours\endcsname{0.614}
\expandafter\def\csname res@percity/bon/height-dav2\endcsname{0.62}
\expandafter\def\csname res@percity/bon/height-htcdc\endcsname{0.72}
\expandafter\def\csname res@percity/bon/height-ours\endcsname{0.70}
\expandafter\def\csname res@percity/bon/n\endcsname{472}
\expandafter\def\csname res@percity/bon/orient-dav2\endcsname{5.84}
\expandafter\def\csname res@percity/bon/orient-htcdc\endcsname{5.75}
\expandafter\def\csname res@percity/bon/orient-ours\endcsname{4.09}
\expandafter\def\csname res@percity/bs/f1-dav2\endcsname{0.607}
\expandafter\def\csname res@percity/bs/f1-htcdc\endcsname{0.561}
\expandafter\def\csname res@percity/bs/f1-ours\endcsname{0.642}
\expandafter\def\csname res@percity/bs/height-dav2\endcsname{0.78}
\expandafter\def\csname res@percity/bs/height-htcdc\endcsname{0.85}
\expandafter\def\csname res@percity/bs/height-ours\endcsname{0.82}
\expandafter\def\csname res@percity/bs/n\endcsname{768}
\expandafter\def\csname res@percity/bs/orient-dav2\endcsname{5.17}
\expandafter\def\csname res@percity/bs/orient-htcdc\endcsname{5.35}
\expandafter\def\csname res@percity/bs/orient-ours\endcsname{3.09}
\expandafter\def\csname res@percity/cgn/f1-dav2\endcsname{0.676}
\expandafter\def\csname res@percity/cgn/f1-htcdc\endcsname{0.627}
\expandafter\def\csname res@percity/cgn/f1-ours\endcsname{0.691}
\expandafter\def\csname res@percity/cgn/height-dav2\endcsname{0.57}
\expandafter\def\csname res@percity/cgn/height-htcdc\endcsname{0.59}
\expandafter\def\csname res@percity/cgn/height-ours\endcsname{0.61}
\expandafter\def\csname res@percity/cgn/n\endcsname{457}
\expandafter\def\csname res@percity/cgn/orient-dav2\endcsname{5.14}
\expandafter\def\csname res@percity/cgn/orient-htcdc\endcsname{5.03}
\expandafter\def\csname res@percity/cgn/orient-ours\endcsname{3.38}
\expandafter\def\csname res@percity/cgy/f1-dav2\endcsname{0.895}
\expandafter\def\csname res@percity/cgy/f1-htcdc\endcsname{0.875}
\expandafter\def\csname res@percity/cgy/f1-ours\endcsname{0.912}
\expandafter\def\csname res@percity/cgy/height-dav2\endcsname{0.35}
\expandafter\def\csname res@percity/cgy/height-htcdc\endcsname{0.41}
\expandafter\def\csname res@percity/cgy/height-ours\endcsname{0.38}
\expandafter\def\csname res@percity/cgy/n\endcsname{1{,}380}
\expandafter\def\csname res@percity/cgy/orient-dav2\endcsname{3.55}
\expandafter\def\csname res@percity/cgy/orient-htcdc\endcsname{3.86}
\expandafter\def\csname res@percity/cgy/orient-ours\endcsname{1.88}
\expandafter\def\csname res@percity/cpt/f1-dav2\endcsname{0.796}
\expandafter\def\csname res@percity/cpt/f1-htcdc\endcsname{0.757}
\expandafter\def\csname res@percity/cpt/f1-ours\endcsname{0.800}
\expandafter\def\csname res@percity/cpt/height-dav2\endcsname{0.36}
\expandafter\def\csname res@percity/cpt/height-htcdc\endcsname{0.38}
\expandafter\def\csname res@percity/cpt/height-ours\endcsname{0.36}
\expandafter\def\csname res@percity/cpt/n\endcsname{591}
\expandafter\def\csname res@percity/cpt/orient-dav2\endcsname{4.16}
\expandafter\def\csname res@percity/cpt/orient-htcdc\endcsname{4.98}
\expandafter\def\csname res@percity/cpt/orient-ours\endcsname{2.93}
\expandafter\def\csname res@percity/dtm/f1-dav2\endcsname{0.658}
\expandafter\def\csname res@percity/dtm/f1-htcdc\endcsname{0.609}
\expandafter\def\csname res@percity/dtm/f1-ours\endcsname{0.679}
\expandafter\def\csname res@percity/dtm/height-dav2\endcsname{0.57}
\expandafter\def\csname res@percity/dtm/height-htcdc\endcsname{0.59}
\expandafter\def\csname res@percity/dtm/height-ours\endcsname{0.57}
\expandafter\def\csname res@percity/dtm/n\endcsname{618}
\expandafter\def\csname res@percity/dtm/orient-dav2\endcsname{4.88}
\expandafter\def\csname res@percity/dtm/orient-htcdc\endcsname{4.90}
\expandafter\def\csname res@percity/dtm/orient-ours\endcsname{3.15}
\expandafter\def\csname res@percity/dus/f1-dav2\endcsname{0.608}
\expandafter\def\csname res@percity/dus/f1-htcdc\endcsname{0.574}
\expandafter\def\csname res@percity/dus/f1-ours\endcsname{0.650}
\expandafter\def\csname res@percity/dus/height-dav2\endcsname{0.84}
\expandafter\def\csname res@percity/dus/height-htcdc\endcsname{0.88}
\expandafter\def\csname res@percity/dus/height-ours\endcsname{0.82}
\expandafter\def\csname res@percity/dus/n\endcsname{531}
\expandafter\def\csname res@percity/dus/orient-dav2\endcsname{5.41}
\expandafter\def\csname res@percity/dus/orient-htcdc\endcsname{5.26}
\expandafter\def\csname res@percity/dus/orient-ours\endcsname{4.13}
\expandafter\def\csname res@percity/edm/f1-dav2\endcsname{0.865}
\expandafter\def\csname res@percity/edm/f1-htcdc\endcsname{0.850}
\expandafter\def\csname res@percity/edm/f1-ours\endcsname{0.882}
\expandafter\def\csname res@percity/edm/height-dav2\endcsname{0.33}
\expandafter\def\csname res@percity/edm/height-htcdc\endcsname{0.32}
\expandafter\def\csname res@percity/edm/height-ours\endcsname{0.29}
\expandafter\def\csname res@percity/edm/n\endcsname{672}
\expandafter\def\csname res@percity/edm/orient-dav2\endcsname{4.48}
\expandafter\def\csname res@percity/edm/orient-htcdc\endcsname{4.67}
\expandafter\def\csname res@percity/edm/orient-ours\endcsname{3.01}
\expandafter\def\csname res@percity/mst/f1-dav2\endcsname{0.592}
\expandafter\def\csname res@percity/mst/f1-htcdc\endcsname{0.548}
\expandafter\def\csname res@percity/mst/f1-ours\endcsname{0.623}
\expandafter\def\csname res@percity/mst/height-dav2\endcsname{0.64}
\expandafter\def\csname res@percity/mst/height-htcdc\endcsname{0.70}
\expandafter\def\csname res@percity/mst/height-ours\endcsname{0.70}
\expandafter\def\csname res@percity/mst/n\endcsname{629}
\expandafter\def\csname res@percity/mst/orient-dav2\endcsname{5.33}
\expandafter\def\csname res@percity/mst/orient-htcdc\endcsname{5.38}
\expandafter\def\csname res@percity/mst/orient-ours\endcsname{3.91}
\expandafter\def\csname res@percity/mtl/f1-dav2\endcsname{0.727}
\expandafter\def\csname res@percity/mtl/f1-htcdc\endcsname{0.718}
\expandafter\def\csname res@percity/mtl/f1-ours\endcsname{0.767}
\expandafter\def\csname res@percity/mtl/height-dav2\endcsname{0.83}
\expandafter\def\csname res@percity/mtl/height-htcdc\endcsname{0.90}
\expandafter\def\csname res@percity/mtl/height-ours\endcsname{0.77}
\expandafter\def\csname res@percity/mtl/n\endcsname{585}
\expandafter\def\csname res@percity/mtl/orient-dav2\endcsname{4.84}
\expandafter\def\csname res@percity/mtl/orient-htcdc\endcsname{3.82}
\expandafter\def\csname res@percity/mtl/orient-ours\endcsname{2.36}
\expandafter\def\csname res@percity/wlg/f1-dav2\endcsname{0.551}
\expandafter\def\csname res@percity/wlg/f1-htcdc\endcsname{0.495}
\expandafter\def\csname res@percity/wlg/f1-ours\endcsname{0.537}
\expandafter\def\csname res@percity/wlg/height-dav2\endcsname{0.89}
\expandafter\def\csname res@percity/wlg/height-htcdc\endcsname{1.10}
\expandafter\def\csname res@percity/wlg/height-ours\endcsname{0.95}
\expandafter\def\csname res@percity/wlg/n\endcsname{804}
\expandafter\def\csname res@percity/wlg/orient-dav2\endcsname{5.93}
\expandafter\def\csname res@percity/wlg/orient-htcdc\endcsname{6.30}
\expandafter\def\csname res@percity/wlg/orient-ours\endcsname{4.48}
\expandafter\def\csname res@percity/zrh/f1-dav2\endcsname{0.634}
\expandafter\def\csname res@percity/zrh/f1-htcdc\endcsname{0.599}
\expandafter\def\csname res@percity/zrh/f1-ours\endcsname{0.665}
\expandafter\def\csname res@percity/zrh/height-dav2\endcsname{0.93}
\expandafter\def\csname res@percity/zrh/height-htcdc\endcsname{1.05}
\expandafter\def\csname res@percity/zrh/height-ours\endcsname{0.99}
\expandafter\def\csname res@percity/zrh/n\endcsname{833}
\expandafter\def\csname res@percity/zrh/orient-dav2\endcsname{5.83}
\expandafter\def\csname res@percity/zrh/orient-htcdc\endcsname{5.27}
\expandafter\def\csname res@percity/zrh/orient-ours\endcsname{3.37}
\expandafter\def\csname res@registration/bon/iou-p10\endcsname{0.863}
\expandafter\def\csname res@registration/bon/iou-p50\endcsname{0.901}
\expandafter\def\csname res@registration/bon/rejected\endcsname{1.7}
\expandafter\def\csname res@registration/bon/shift-p50\endcsname{0.28}
\expandafter\def\csname res@registration/bon/shift-p95\endcsname{0.79}
\expandafter\def\csname res@registration/bon/test-p50\endcsname{0.907}
\expandafter\def\csname res@registration/bs/iou-p10\endcsname{0.826}
\expandafter\def\csname res@registration/bs/iou-p50\endcsname{0.903}
\expandafter\def\csname res@registration/bs/rejected\endcsname{3.1}
\expandafter\def\csname res@registration/bs/shift-p50\endcsname{0.76}
\expandafter\def\csname res@registration/bs/shift-p95\endcsname{2.16}
\expandafter\def\csname res@registration/bs/test-p50\endcsname{0.903}
\expandafter\def\csname res@registration/cap-max\endcsname{3.8}
\expandafter\def\csname res@registration/cap-min\endcsname{1.5}
\expandafter\def\csname res@registration/cgn/iou-p10\endcsname{0.867}
\expandafter\def\csname res@registration/cgn/iou-p50\endcsname{0.911}
\expandafter\def\csname res@registration/cgn/rejected\endcsname{1.8}
\expandafter\def\csname res@registration/cgn/shift-p50\endcsname{0.28}
\expandafter\def\csname res@registration/cgn/shift-p95\endcsname{0.80}
\expandafter\def\csname res@registration/cgn/test-p50\endcsname{0.914}
\expandafter\def\csname res@registration/cgy/iou-p10\endcsname{0.936}
\expandafter\def\csname res@registration/cgy/iou-p50\endcsname{0.963}
\expandafter\def\csname res@registration/cgy/rejected\endcsname{0.7}
\expandafter\def\csname res@registration/cgy/shift-p50\endcsname{1.15}
\expandafter\def\csname res@registration/cgy/shift-p95\endcsname{1.74}
\expandafter\def\csname res@registration/cgy/test-p50\endcsname{0.961}
\expandafter\def\csname res@registration/corpus/iou-p10\endcsname{0.838}
\expandafter\def\csname res@registration/corpus/iou-p50\endcsname{0.936}
\expandafter\def\csname res@registration/corpus/rejected\endcsname{2.2}
\expandafter\def\csname res@registration/corpus/shift-p50\endcsname{0.62}
\expandafter\def\csname res@registration/corpus/shift-p95\endcsname{1.67}
\expandafter\def\csname res@registration/corpus/test-p50\endcsname{0.924}
\expandafter\def\csname res@registration/cpt/iou-p10\endcsname{0.741}
\expandafter\def\csname res@registration/cpt/iou-p50\endcsname{0.901}
\expandafter\def\csname res@registration/cpt/rejected\endcsname{3.5}
\expandafter\def\csname res@registration/cpt/shift-p50\endcsname{0.35}
\expandafter\def\csname res@registration/cpt/shift-p95\endcsname{1.12}
\expandafter\def\csname res@registration/cpt/test-p50\endcsname{0.919}
\expandafter\def\csname res@registration/dtm/iou-p10\endcsname{0.867}
\expandafter\def\csname res@registration/dtm/iou-p50\endcsname{0.909}
\expandafter\def\csname res@registration/dtm/rejected\endcsname{1.6}
\expandafter\def\csname res@registration/dtm/shift-p50\endcsname{0.28}
\expandafter\def\csname res@registration/dtm/shift-p95\endcsname{0.76}
\expandafter\def\csname res@registration/dtm/test-p50\endcsname{0.905}
\expandafter\def\csname res@registration/dus/iou-p10\endcsname{0.867}
\expandafter\def\csname res@registration/dus/iou-p50\endcsname{0.911}
\expandafter\def\csname res@registration/dus/rejected\endcsname{2.1}
\expandafter\def\csname res@registration/dus/shift-p50\endcsname{0.28}
\expandafter\def\csname res@registration/dus/shift-p95\endcsname{0.73}
\expandafter\def\csname res@registration/dus/test-p50\endcsname{0.914}
\expandafter\def\csname res@registration/edm/iou-p10\endcsname{0.860}
\expandafter\def\csname res@registration/edm/iou-p50\endcsname{0.943}
\expandafter\def\csname res@registration/edm/rejected\endcsname{0.7}
\expandafter\def\csname res@registration/edm/shift-p50\endcsname{0.52}
\expandafter\def\csname res@registration/edm/shift-p95\endcsname{1.15}
\expandafter\def\csname res@registration/edm/test-p50\endcsname{0.946}
\expandafter\def\csname res@registration/mst/iou-p10\endcsname{0.866}
\expandafter\def\csname res@registration/mst/iou-p50\endcsname{0.912}
\expandafter\def\csname res@registration/mst/rejected\endcsname{1.5}
\expandafter\def\csname res@registration/mst/shift-p50\endcsname{0.18}
\expandafter\def\csname res@registration/mst/shift-p95\endcsname{0.64}
\expandafter\def\csname res@registration/mst/test-p50\endcsname{0.913}
\expandafter\def\csname res@registration/mtl/iou-p10\endcsname{0.760}
\expandafter\def\csname res@registration/mtl/iou-p50\endcsname{0.896}
\expandafter\def\csname res@registration/mtl/rejected\endcsname{16.8}
\expandafter\def\csname res@registration/mtl/shift-p50\endcsname{1.23}
\expandafter\def\csname res@registration/mtl/shift-p95\endcsname{2.30}
\expandafter\def\csname res@registration/mtl/test-p50\endcsname{0.908}
\expandafter\def\csname res@registration/wlg/iou-p10\endcsname{0.830}
\expandafter\def\csname res@registration/wlg/iou-p50\endcsname{0.933}
\expandafter\def\csname res@registration/wlg/rejected\endcsname{1.2}
\expandafter\def\csname res@registration/wlg/shift-p50\endcsname{0.35}
\expandafter\def\csname res@registration/wlg/shift-p95\endcsname{0.84}
\expandafter\def\csname res@registration/wlg/test-p50\endcsname{0.929}
\expandafter\def\csname res@registration/zrh/iou-p10\endcsname{0.858}
\expandafter\def\csname res@registration/zrh/iou-p50\endcsname{0.916}
\expandafter\def\csname res@registration/zrh/rejected\endcsname{6.3}
\expandafter\def\csname res@registration/zrh/shift-p50\endcsname{0.71}
\expandafter\def\csname res@registration/zrh/shift-p95\endcsname{2.13}
\expandafter\def\csname res@registration/zrh/test-p50\endcsname{0.920}
\expandafter\def\csname res@ren/calib/E\endcsname{68.25}
\expandafter\def\csname res@ren/calib/R\endcsname{67.95}
\expandafter\def\csname res@ren/calib/n\endcsname{200}
\expandafter\def\csname res@ren/const/body\endcsname{75}
\expandafter\def\csname res@ren/const/relief\endcsname{70}
\expandafter\def\csname res@ren/full/ceiling/dcd\endcsname{0.447}
\expandafter\def\csname res@ren/full/ceiling/dcd-hi\endcsname{0.448}
\expandafter\def\csname res@ren/full/ceiling/dcd-lo\endcsname{0.446}
\expandafter\def\csname res@ren/full/ceiling/emd\endcsname{0.67}
\expandafter\def\csname res@ren/full/ceiling/emd-hi\endcsname{0.69}
\expandafter\def\csname res@ren/full/ceiling/emd-lo\endcsname{0.66}
\expandafter\def\csname res@ren/full/ceiling/f1\endcsname{0.997}
\expandafter\def\csname res@ren/full/ceiling/f1-hi\endcsname{0.998}
\expandafter\def\csname res@ren/full/ceiling/f1-lo\endcsname{0.997}
\expandafter\def\csname res@ren/full/d/floor_prism_minus_geopriorpc/dcd\endcsname{$-$0.015}
\expandafter\def\csname res@ren/full/d/floor_prism_minus_geopriorpc/dcd-hi\endcsname{$-$0.002}
\expandafter\def\csname res@ren/full/d/floor_prism_minus_geopriorpc/dcd-lo\endcsname{$-$0.030}
\expandafter\def\csname res@ren/full/d/floor_prism_minus_geopriorpc/emd\endcsname{+22.25}
\expandafter\def\csname res@ren/full/d/floor_prism_minus_geopriorpc/emd-hi\endcsname{+23.29}
\expandafter\def\csname res@ren/full/d/floor_prism_minus_geopriorpc/emd-lo\endcsname{+21.27}
\expandafter\def\csname res@ren/full/d/floor_prism_minus_geopriorpc/f1\endcsname{+0.004}
\expandafter\def\csname res@ren/full/d/floor_prism_minus_geopriorpc/f1-hi\endcsname{+0.035}
\expandafter\def\csname res@ren/full/d/floor_prism_minus_geopriorpc/f1-lo\endcsname{$-$0.024}
\expandafter\def\csname res@ren/full/d/geopriorpc_aligned_minus_geopriorpc/dcd\endcsname{$-$0.023}
\expandafter\def\csname res@ren/full/d/geopriorpc_aligned_minus_geopriorpc/dcd-hi\endcsname{$-$0.013}
\expandafter\def\csname res@ren/full/d/geopriorpc_aligned_minus_geopriorpc/dcd-lo\endcsname{$-$0.033}
\expandafter\def\csname res@ren/full/d/geopriorpc_aligned_minus_geopriorpc/emd\endcsname{$-$0.01}
\expandafter\def\csname res@ren/full/d/geopriorpc_aligned_minus_geopriorpc/emd-hi\endcsname{0.00}
\expandafter\def\csname res@ren/full/d/geopriorpc_aligned_minus_geopriorpc/emd-lo\endcsname{$-$0.02}
\expandafter\def\csname res@ren/full/d/geopriorpc_aligned_minus_geopriorpc/f1\endcsname{+0.054}
\expandafter\def\csname res@ren/full/d/geopriorpc_aligned_minus_geopriorpc/f1-hi\endcsname{+0.078}
\expandafter\def\csname res@ren/full/d/geopriorpc_aligned_minus_geopriorpc/f1-lo\endcsname{+0.032}
\expandafter\def\csname res@ren/full/d/orthodit_hr_aligned_minus_geopriorpc_aligned/dcd\endcsname{$-$0.066}
\expandafter\def\csname res@ren/full/d/orthodit_hr_aligned_minus_geopriorpc_aligned/dcd-hi\endcsname{$-$0.051}
\expandafter\def\csname res@ren/full/d/orthodit_hr_aligned_minus_geopriorpc_aligned/dcd-lo\endcsname{$-$0.079}
\expandafter\def\csname res@ren/full/d/orthodit_hr_aligned_minus_geopriorpc_aligned/emd\endcsname{+0.93}
\expandafter\def\csname res@ren/full/d/orthodit_hr_aligned_minus_geopriorpc_aligned/emd-hi\endcsname{+1.29}
\expandafter\def\csname res@ren/full/d/orthodit_hr_aligned_minus_geopriorpc_aligned/emd-lo\endcsname{+0.58}
\expandafter\def\csname res@ren/full/d/orthodit_hr_aligned_minus_geopriorpc_aligned/f1\endcsname{+0.111}
\expandafter\def\csname res@ren/full/d/orthodit_hr_aligned_minus_geopriorpc_aligned/f1-hi\endcsname{+0.142}
\expandafter\def\csname res@ren/full/d/orthodit_hr_aligned_minus_geopriorpc_aligned/f1-lo\endcsname{+0.079}
\expandafter\def\csname res@ren/full/floor_prism/dcd\endcsname{0.596}
\expandafter\def\csname res@ren/full/floor_prism/dcd-hi\endcsname{0.600}
\expandafter\def\csname res@ren/full/floor_prism/dcd-lo\endcsname{0.593}
\expandafter\def\csname res@ren/full/floor_prism/emd\endcsname{23.64}
\expandafter\def\csname res@ren/full/floor_prism/emd-hi\endcsname{24.68}
\expandafter\def\csname res@ren/full/floor_prism/emd-lo\endcsname{22.64}
\expandafter\def\csname res@ren/full/floor_prism/f1\endcsname{0.720}
\expandafter\def\csname res@ren/full/floor_prism/f1-hi\endcsname{0.725}
\expandafter\def\csname res@ren/full/floor_prism/f1-lo\endcsname{0.714}
\expandafter\def\csname res@ren/full/geopriorpc/dcd\endcsname{0.612}
\expandafter\def\csname res@ren/full/geopriorpc/dcd-hi\endcsname{0.625}
\expandafter\def\csname res@ren/full/geopriorpc/dcd-lo\endcsname{0.599}
\expandafter\def\csname res@ren/full/geopriorpc/emd\endcsname{1.38}
\expandafter\def\csname res@ren/full/geopriorpc/emd-hi\endcsname{1.52}
\expandafter\def\csname res@ren/full/geopriorpc/emd-lo\endcsname{1.26}
\expandafter\def\csname res@ren/full/geopriorpc/f1\endcsname{0.715}
\expandafter\def\csname res@ren/full/geopriorpc/f1-hi\endcsname{0.744}
\expandafter\def\csname res@ren/full/geopriorpc/f1-lo\endcsname{0.685}
\expandafter\def\csname res@ren/full/geopriorpc_aligned/dcd\endcsname{0.589}
\expandafter\def\csname res@ren/full/geopriorpc_aligned/dcd-hi\endcsname{0.600}
\expandafter\def\csname res@ren/full/geopriorpc_aligned/dcd-lo\endcsname{0.578}
\expandafter\def\csname res@ren/full/geopriorpc_aligned/emd\endcsname{1.37}
\expandafter\def\csname res@ren/full/geopriorpc_aligned/emd-hi\endcsname{1.51}
\expandafter\def\csname res@ren/full/geopriorpc_aligned/emd-lo\endcsname{1.25}
\expandafter\def\csname res@ren/full/geopriorpc_aligned/f1\endcsname{0.769}
\expandafter\def\csname res@ren/full/geopriorpc_aligned/f1-hi\endcsname{0.796}
\expandafter\def\csname res@ren/full/geopriorpc_aligned/f1-lo\endcsname{0.744}
\expandafter\def\csname res@ren/full/orthodit_hr/dcd\endcsname{0.636}
\expandafter\def\csname res@ren/full/orthodit_hr/dcd-hi\endcsname{0.649}
\expandafter\def\csname res@ren/full/orthodit_hr/dcd-lo\endcsname{0.622}
\expandafter\def\csname res@ren/full/orthodit_hr/emd\endcsname{5.09}
\expandafter\def\csname res@ren/full/orthodit_hr/emd-hi\endcsname{5.85}
\expandafter\def\csname res@ren/full/orthodit_hr/emd-lo\endcsname{4.38}
\expandafter\def\csname res@ren/full/orthodit_hr/f1\endcsname{0.650}
\expandafter\def\csname res@ren/full/orthodit_hr/f1-hi\endcsname{0.671}
\expandafter\def\csname res@ren/full/orthodit_hr/f1-lo\endcsname{0.629}
\expandafter\def\csname res@ren/full/orthodit_hr_aligned/dcd\endcsname{0.523}
\expandafter\def\csname res@ren/full/orthodit_hr_aligned/dcd-hi\endcsname{0.536}
\expandafter\def\csname res@ren/full/orthodit_hr_aligned/dcd-lo\endcsname{0.512}
\expandafter\def\csname res@ren/full/orthodit_hr_aligned/emd\endcsname{2.30}
\expandafter\def\csname res@ren/full/orthodit_hr_aligned/emd-hi\endcsname{2.69}
\expandafter\def\csname res@ren/full/orthodit_hr_aligned/emd-lo\endcsname{1.95}
\expandafter\def\csname res@ren/full/orthodit_hr_aligned/f1\endcsname{0.880}
\expandafter\def\csname res@ren/full/orthodit_hr_aligned/f1-hi\endcsname{0.905}
\expandafter\def\csname res@ren/full/orthodit_hr_aligned/f1-lo\endcsname{0.853}
\expandafter\def\csname res@ren/gsd\endcsname{0.05}
\expandafter\def\csname res@ren/h/geopriorpc/eave\endcsname{67.5}
\expandafter\def\csname res@ren/h/geopriorpc/relief\endcsname{66.1}
\expandafter\def\csname res@ren/h/gt/eave\endcsname{68.3}
\expandafter\def\csname res@ren/h/gt/relief\endcsname{67.8}
\expandafter\def\csname res@ren/h/orthodit/eave\endcsname{70.7}
\expandafter\def\csname res@ren/h/orthodit/relief\endcsname{35.6}
\expandafter\def\csname res@ren/hr/gt-eave\endcsname{76.6}
\expandafter\def\csname res@ren/hr/gt-relief\endcsname{66.3}
\expandafter\def\csname res@ren/hr/n\endcsname{200}
\expandafter\def\csname res@ren/hr/pred-eave\endcsname{89.6}
\expandafter\def\csname res@ren/hr/pred-relief\endcsname{30.2}
\expandafter\def\csname res@ren/n\endcsname{101}
\expandafter\def\csname res@ren/pub/aim2pc/dcd\endcsname{0.696}
\expandafter\def\csname res@ren/pub/aim2pc/emd\endcsname{2.55}
\expandafter\def\csname res@ren/pub/aim2pc/f1\endcsname{0.524}
\expandafter\def\csname res@ren/pub/ccd3dr/dcd\endcsname{0.711}
\expandafter\def\csname res@ren/pub/ccd3dr/emd\endcsname{2.80}
\expandafter\def\csname res@ren/pub/ccd3dr/f1\endcsname{0.512}
\expandafter\def\csname res@ren/pub/geopriorpc/dcd\endcsname{0.598}
\expandafter\def\csname res@ren/pub/geopriorpc/emd\endcsname{1.31}
\expandafter\def\csname res@ren/pub/geopriorpc/f1\endcsname{0.754}
\expandafter\def\csname res@ren/pub/pc2/dcd\endcsname{0.730}
\expandafter\def\csname res@ren/pub/pc2/emd\endcsname{3.10}
\expandafter\def\csname res@ren/pub/pc2/f1\endcsname{0.484}
\expandafter\def\csname res@ren/top/ceiling/dcd\endcsname{0.473}
\expandafter\def\csname res@ren/top/ceiling/dcd-hi\endcsname{0.475}
\expandafter\def\csname res@ren/top/ceiling/dcd-lo\endcsname{0.470}
\expandafter\def\csname res@ren/top/ceiling/emd\endcsname{0.54}
\expandafter\def\csname res@ren/top/ceiling/emd-hi\endcsname{0.55}
\expandafter\def\csname res@ren/top/ceiling/emd-lo\endcsname{0.53}
\expandafter\def\csname res@ren/top/ceiling/f1\endcsname{0.955}
\expandafter\def\csname res@ren/top/ceiling/f1-hi\endcsname{0.958}
\expandafter\def\csname res@ren/top/ceiling/f1-lo\endcsname{0.952}
\expandafter\def\csname res@ren/top/d/floor_prism_minus_geopriorpc/dcd\endcsname{+0.148}
\expandafter\def\csname res@ren/top/d/floor_prism_minus_geopriorpc/dcd-hi\endcsname{+0.173}
\expandafter\def\csname res@ren/top/d/floor_prism_minus_geopriorpc/dcd-lo\endcsname{+0.123}
\expandafter\def\csname res@ren/top/d/floor_prism_minus_geopriorpc/emd\endcsname{+41.01}
\expandafter\def\csname res@ren/top/d/floor_prism_minus_geopriorpc/emd-hi\endcsname{+42.94}
\expandafter\def\csname res@ren/top/d/floor_prism_minus_geopriorpc/emd-lo\endcsname{+39.21}
\expandafter\def\csname res@ren/top/d/floor_prism_minus_geopriorpc/f1\endcsname{$-$0.266}
\expandafter\def\csname res@ren/top/d/floor_prism_minus_geopriorpc/f1-hi\endcsname{$-$0.210}
\expandafter\def\csname res@ren/top/d/floor_prism_minus_geopriorpc/f1-lo\endcsname{$-$0.320}
\expandafter\def\csname res@ren/top/d/geopriorpc_aligned_minus_geopriorpc/dcd\endcsname{$-$0.057}
\expandafter\def\csname res@ren/top/d/geopriorpc_aligned_minus_geopriorpc/dcd-hi\endcsname{$-$0.034}
\expandafter\def\csname res@ren/top/d/geopriorpc_aligned_minus_geopriorpc/dcd-lo\endcsname{$-$0.079}
\expandafter\def\csname res@ren/top/d/geopriorpc_aligned_minus_geopriorpc/emd\endcsname{$-$0.03}
\expandafter\def\csname res@ren/top/d/geopriorpc_aligned_minus_geopriorpc/emd-hi\endcsname{0.00}
\expandafter\def\csname res@ren/top/d/geopriorpc_aligned_minus_geopriorpc/emd-lo\endcsname{$-$0.05}
\expandafter\def\csname res@ren/top/d/geopriorpc_aligned_minus_geopriorpc/f1\endcsname{+0.127}
\expandafter\def\csname res@ren/top/d/geopriorpc_aligned_minus_geopriorpc/f1-hi\endcsname{+0.182}
\expandafter\def\csname res@ren/top/d/geopriorpc_aligned_minus_geopriorpc/f1-lo\endcsname{+0.075}
\expandafter\def\csname res@ren/top/d/orthodit_hr_aligned_minus_geopriorpc_aligned/dcd\endcsname{+0.009}
\expandafter\def\csname res@ren/top/d/orthodit_hr_aligned_minus_geopriorpc_aligned/dcd-hi\endcsname{+0.029}
\expandafter\def\csname res@ren/top/d/orthodit_hr_aligned_minus_geopriorpc_aligned/dcd-lo\endcsname{$-$0.011}
\expandafter\def\csname res@ren/top/d/orthodit_hr_aligned_minus_geopriorpc_aligned/emd\endcsname{+0.33}
\expandafter\def\csname res@ren/top/d/orthodit_hr_aligned_minus_geopriorpc_aligned/emd-hi\endcsname{+0.92}
\expandafter\def\csname res@ren/top/d/orthodit_hr_aligned_minus_geopriorpc_aligned/emd-lo\endcsname{$-$0.09}
\expandafter\def\csname res@ren/top/d/orthodit_hr_aligned_minus_geopriorpc_aligned/f1\endcsname{+0.014}
\expandafter\def\csname res@ren/top/d/orthodit_hr_aligned_minus_geopriorpc_aligned/f1-hi\endcsname{+0.064}
\expandafter\def\csname res@ren/top/d/orthodit_hr_aligned_minus_geopriorpc_aligned/f1-lo\endcsname{$-$0.037}
\expandafter\def\csname res@ren/top/floor_prism/dcd\endcsname{0.831}
\expandafter\def\csname res@ren/top/floor_prism/dcd-hi\endcsname{0.838}
\expandafter\def\csname res@ren/top/floor_prism/dcd-lo\endcsname{0.824}
\expandafter\def\csname res@ren/top/floor_prism/emd\endcsname{42.63}
\expandafter\def\csname res@ren/top/floor_prism/emd-hi\endcsname{44.47}
\expandafter\def\csname res@ren/top/floor_prism/emd-lo\endcsname{40.81}
\expandafter\def\csname res@ren/top/floor_prism/f1\endcsname{0.269}
\expandafter\def\csname res@ren/top/floor_prism/f1-hi\endcsname{0.282}
\expandafter\def\csname res@ren/top/floor_prism/f1-lo\endcsname{0.256}
\expandafter\def\csname res@ren/top/geopriorpc/dcd\endcsname{0.683}
\expandafter\def\csname res@ren/top/geopriorpc/dcd-hi\endcsname{0.707}
\expandafter\def\csname res@ren/top/geopriorpc/dcd-lo\endcsname{0.660}
\expandafter\def\csname res@ren/top/geopriorpc/emd\endcsname{1.62}
\expandafter\def\csname res@ren/top/geopriorpc/emd-hi\endcsname{1.93}
\expandafter\def\csname res@ren/top/geopriorpc/emd-lo\endcsname{1.37}
\expandafter\def\csname res@ren/top/geopriorpc/f1\endcsname{0.535}
\expandafter\def\csname res@ren/top/geopriorpc/f1-hi\endcsname{0.586}
\expandafter\def\csname res@ren/top/geopriorpc/f1-lo\endcsname{0.483}
\expandafter\def\csname res@ren/top/geopriorpc_aligned/dcd\endcsname{0.627}
\expandafter\def\csname res@ren/top/geopriorpc_aligned/dcd-hi\endcsname{0.642}
\expandafter\def\csname res@ren/top/geopriorpc_aligned/dcd-lo\endcsname{0.612}
\expandafter\def\csname res@ren/top/geopriorpc_aligned/emd\endcsname{1.59}
\expandafter\def\csname res@ren/top/geopriorpc_aligned/emd-hi\endcsname{1.89}
\expandafter\def\csname res@ren/top/geopriorpc_aligned/emd-lo\endcsname{1.34}
\expandafter\def\csname res@ren/top/geopriorpc_aligned/f1\endcsname{0.661}
\expandafter\def\csname res@ren/top/geopriorpc_aligned/f1-hi\endcsname{0.699}
\expandafter\def\csname res@ren/top/geopriorpc_aligned/f1-lo\endcsname{0.626}
\expandafter\def\csname res@ren/top/orthodit_hr/dcd\endcsname{0.885}
\expandafter\def\csname res@ren/top/orthodit_hr/dcd-hi\endcsname{0.905}
\expandafter\def\csname res@ren/top/orthodit_hr/dcd-lo\endcsname{0.864}
\expandafter\def\csname res@ren/top/orthodit_hr/emd\endcsname{9.03}
\expandafter\def\csname res@ren/top/orthodit_hr/emd-hi\endcsname{10.59}
\expandafter\def\csname res@ren/top/orthodit_hr/emd-lo\endcsname{7.61}
\expandafter\def\csname res@ren/top/orthodit_hr/f1\endcsname{0.171}
\expandafter\def\csname res@ren/top/orthodit_hr/f1-hi\endcsname{0.202}
\expandafter\def\csname res@ren/top/orthodit_hr/f1-lo\endcsname{0.140}
\expandafter\def\csname res@ren/top/orthodit_hr_aligned/dcd\endcsname{0.635}
\expandafter\def\csname res@ren/top/orthodit_hr_aligned/dcd-hi\endcsname{0.652}
\expandafter\def\csname res@ren/top/orthodit_hr_aligned/dcd-lo\endcsname{0.619}
\expandafter\def\csname res@ren/top/orthodit_hr_aligned/emd\endcsname{1.93}
\expandafter\def\csname res@ren/top/orthodit_hr_aligned/emd-hi\endcsname{2.56}
\expandafter\def\csname res@ren/top/orthodit_hr_aligned/emd-lo\endcsname{1.48}
\expandafter\def\csname res@ren/top/orthodit_hr_aligned/f1\endcsname{0.675}
\expandafter\def\csname res@ren/top/orthodit_hr_aligned/f1-hi\endcsname{0.718}
\expandafter\def\csname res@ren/top/orthodit_hr_aligned/f1-lo\endcsname{0.631}
\expandafter\def\csname res@seeds/0/f1\endcsname{0.709}
\expandafter\def\csname res@seeds/0/height\endcsname{0.66}
\expandafter\def\csname res@seeds/0/orient\endcsname{3.35}
\expandafter\def\csname res@seeds/1000/f1\endcsname{0.709}
\expandafter\def\csname res@seeds/1000/height\endcsname{0.66}
\expandafter\def\csname res@seeds/1000/orient\endcsname{3.36}
\expandafter\def\csname res@seeds/2000/f1\endcsname{0.708}
\expandafter\def\csname res@seeds/2000/height\endcsname{0.66}
\expandafter\def\csname res@seeds/2000/orient\endcsname{3.36}
\expandafter\def\csname res@seeds/3000/f1\endcsname{0.710}
\expandafter\def\csname res@seeds/3000/height\endcsname{0.66}
\expandafter\def\csname res@seeds/3000/orient\endcsname{3.34}
\expandafter\def\csname res@seeds/4000/f1\endcsname{0.709}
\expandafter\def\csname res@seeds/4000/height\endcsname{0.66}
\expandafter\def\csname res@seeds/4000/orient\endcsname{3.36}
\expandafter\def\csname res@seeds/mean/f1\endcsname{0.709}
\expandafter\def\csname res@seeds/mean/height\endcsname{0.66}
\expandafter\def\csname res@seeds/mean/orient\endcsname{3.35}
\expandafter\def\csname res@seeds/n\endcsname{2{,}330}
\expandafter\def\csname res@seeds/oracle/f1\endcsname{0.735}
\expandafter\def\csname res@seeds/oracle/height\endcsname{0.62}
\expandafter\def\csname res@seeds/oracle/orient\endcsname{2.92}
\expandafter\def\csname res@seeds/per-city\endcsname{200}
\expandafter\def\csname res@seeds/std/f1\endcsname{0.0006}
\expandafter\def\csname res@seeds/std/height\endcsname{0.001}
\expandafter\def\csname res@seeds/std/orient\endcsname{0.009}
\expandafter\def\csname res@sens/flat/f1\endcsname{0.328}
\expandafter\def\csname res@sens/flat/height\endcsname{0.01}
\expandafter\def\csname res@sens/flat/kid\endcsname{1355}
\expandafter\def\csname res@sens/flat/kid-uniform\endcsname{1258}
\expandafter\def\csname res@sens/flat/orient\endcsname{18.2}
\expandafter\def\csname res@sens/flip/f1\endcsname{0.202}
\expandafter\def\csname res@sens/flip/height\endcsname{0.01}
\expandafter\def\csname res@sens/flip/kid\endcsname{591}
\expandafter\def\csname res@sens/flip/kid-uniform\endcsname{544}
\expandafter\def\csname res@sens/flip/orient\endcsname{2.6}
\expandafter\def\csname res@sens/floaters05/f1\endcsname{0.997}
\expandafter\def\csname res@sens/floaters05/height\endcsname{0.01}
\expandafter\def\csname res@sens/floaters05/kid\endcsname{707}
\expandafter\def\csname res@sens/floaters05/kid-uniform\endcsname{23}
\expandafter\def\csname res@sens/floaters05/orient\endcsname{0.4}
\expandafter\def\csname res@sens/floaters10/f1\endcsname{0.947}
\expandafter\def\csname res@sens/floaters10/height\endcsname{0.14}
\expandafter\def\csname res@sens/floaters10/kid\endcsname{1645}
\expandafter\def\csname res@sens/floaters10/kid-uniform\endcsname{538}
\expandafter\def\csname res@sens/floaters10/orient\endcsname{2.3}
\expandafter\def\csname res@sens/floaters2/f1\endcsname{0.989}
\expandafter\def\csname res@sens/floaters2/height\endcsname{0.03}
\expandafter\def\csname res@sens/floaters2/kid\endcsname{1845}
\expandafter\def\csname res@sens/floaters2/kid-uniform\endcsname{123}
\expandafter\def\csname res@sens/floaters2/orient\endcsname{0.7}
\expandafter\def\csname res@sens/missing25/f1\endcsname{0.849}
\expandafter\def\csname res@sens/missing25/height\endcsname{0.13}
\expandafter\def\csname res@sens/missing25/kid\endcsname{1}
\expandafter\def\csname res@sens/missing25/kid-uniform\endcsname{12}
\expandafter\def\csname res@sens/missing25/orient\endcsname{0.4}
\expandafter\def\csname res@sens/missing50/f1\endcsname{0.579}
\expandafter\def\csname res@sens/missing50/height\endcsname{0.18}
\expandafter\def\csname res@sens/missing50/kid\endcsname{25}
\expandafter\def\csname res@sens/missing50/kid-uniform\endcsname{65}
\expandafter\def\csname res@sens/missing50/orient\endcsname{1.2}
\expandafter\def\csname res@sens/n\endcsname{768}
\expandafter\def\csname res@sens/n-per-city\endcsname{64}
\expandafter\def\csname res@sens/noise15/f1\endcsname{0.935}
\expandafter\def\csname res@sens/noise15/height\endcsname{0.01}
\expandafter\def\csname res@sens/noise15/kid\endcsname{264}
\expandafter\def\csname res@sens/noise15/kid-uniform\endcsname{128}
\expandafter\def\csname res@sens/noise15/orient\endcsname{13.1}
\expandafter\def\csname res@sens/noise5/f1\endcsname{0.999}
\expandafter\def\csname res@sens/noise5/height\endcsname{0.01}
\expandafter\def\csname res@sens/noise5/kid\endcsname{30}
\expandafter\def\csname res@sens/noise5/kid-uniform\endcsname{21}
\expandafter\def\csname res@sens/noise5/orient\endcsname{4.5}
\expandafter\def\csname res@sens/other/f1\endcsname{0.171}
\expandafter\def\csname res@sens/other/height\endcsname{3.08}
\expandafter\def\csname res@sens/other/kid\endcsname{$-$2}
\expandafter\def\csname res@sens/other/kid-uniform\endcsname{$-$2}
\expandafter\def\csname res@sens/other/orient\endcsname{13.9}
\expandafter\def\csname res@sens/perfect/f1\endcsname{0.999}
\expandafter\def\csname res@sens/perfect/height\endcsname{0.01}
\expandafter\def\csname res@sens/perfect/kid\endcsname{$-$2}
\expandafter\def\csname res@sens/perfect/kid-uniform\endcsname{$-$2}
\expandafter\def\csname res@sens/perfect/orient\endcsname{0.3}
\expandafter\def\csname res@sens/relief05/f1\endcsname{0.518}
\expandafter\def\csname res@sens/relief05/height\endcsname{0.01}
\expandafter\def\csname res@sens/relief05/kid\endcsname{178}
\expandafter\def\csname res@sens/relief05/kid-uniform\endcsname{178}
\expandafter\def\csname res@sens/relief05/orient\endcsname{8.5}
\expandafter\def\csname res@sens/relief075/f1\endcsname{0.767}
\expandafter\def\csname res@sens/relief075/height\endcsname{0.01}
\expandafter\def\csname res@sens/relief075/kid\endcsname{30}
\expandafter\def\csname res@sens/relief075/kid-uniform\endcsname{31}
\expandafter\def\csname res@sens/relief075/orient\endcsname{4.0}
\expandafter\def\csname res@sens/rot15/f1\endcsname{0.555}
\expandafter\def\csname res@sens/rot15/height\endcsname{0.01}
\expandafter\def\csname res@sens/rot15/kid\endcsname{$-$1}
\expandafter\def\csname res@sens/rot15/kid-uniform\endcsname{$-$1}
\expandafter\def\csname res@sens/rot15/orient\endcsname{4.3}
\expandafter\def\csname res@sens/rot90/f1\endcsname{0.258}
\expandafter\def\csname res@sens/rot90/height\endcsname{0.01}
\expandafter\def\csname res@sens/rot90/kid\endcsname{$-$1}
\expandafter\def\csname res@sens/rot90/kid-uniform\endcsname{$-$1}
\expandafter\def\csname res@sens/rot90/orient\endcsname{14.7}
\expandafter\def\csname res@sens/smooth/f1\endcsname{0.962}
\expandafter\def\csname res@sens/smooth/height\endcsname{0.01}
\expandafter\def\csname res@sens/smooth/kid\endcsname{7}
\expandafter\def\csname res@sens/smooth/kid-uniform\endcsname{5}
\expandafter\def\csname res@sens/smooth/orient\endcsname{2.7}
\expandafter\def\csname res@sens/smooth256/f1\endcsname{0.906}
\expandafter\def\csname res@sens/smooth256/height\endcsname{0.02}
\expandafter\def\csname res@sens/smooth256/kid\endcsname{41}
\expandafter\def\csname res@sens/smooth256/kid-uniform\endcsname{33}
\expandafter\def\csname res@sens/smooth256/orient\endcsname{3.4}
\expandafter\def\csname res@sens/xyshift/f1\endcsname{0.818}
\expandafter\def\csname res@sens/xyshift/height\endcsname{0.01}
\expandafter\def\csname res@sens/xyshift/kid\endcsname{$-$2}
\expandafter\def\csname res@sens/xyshift/kid-uniform\endcsname{$-$2}
\expandafter\def\csname res@sens/xyshift/orient\endcsname{0.3}
\expandafter\def\csname res@sens/xyshift25/f1\endcsname{0.992}
\expandafter\def\csname res@sens/xyshift25/height\endcsname{0.01}
\expandafter\def\csname res@sens/xyshift25/kid\endcsname{$-$2}
\expandafter\def\csname res@sens/xyshift25/kid-uniform\endcsname{$-$2}
\expandafter\def\csname res@sens/xyshift25/orient\endcsname{0.3}
\expandafter\def\csname res@sens/zshift/f1\endcsname{0.999}
\expandafter\def\csname res@sens/zshift/height\endcsname{1.00}
\expandafter\def\csname res@sens/zshift/kid\endcsname{$-$2}
\expandafter\def\csname res@sens/zshift/kid-uniform\endcsname{$-$2}
\expandafter\def\csname res@sens/zshift/orient\endcsname{0.3}
\expandafter\def\csname res@sim/combined/bs-zrh\endcsname{0.44}
\expandafter\def\csname res@sim/combined/cgy-edm\endcsname{0.57}
\expandafter\def\csname res@sim/combined/cgy-mean\endcsname{0.67}
\expandafter\def\csname res@sim/combined/edm-wlg\endcsname{0.46}
\expandafter\def\csname res@sim/combined/nrw-max\endcsname{0.36}
\expandafter\def\csname res@sim/combined/nrw-min\endcsname{0.15}
\expandafter\def\csname res@sim/geometry/bs-zrh\endcsname{0.23}
\expandafter\def\csname res@sim/geometry/cgy-edm\endcsname{0.21}
\expandafter\def\csname res@sim/geometry/cgy-mean\endcsname{0.31}
\expandafter\def\csname res@sim/geometry/edm-wlg\endcsname{0.23}
\expandafter\def\csname res@sim/geometry/nrw-max\endcsname{0.08}
\expandafter\def\csname res@sim/geometry/nrw-min\endcsname{0.04}
\expandafter\def\csname res@sim/image/bs-zrh\endcsname{0.87}
\expandafter\def\csname res@sim/image/cgy-edm\endcsname{0.86}
\expandafter\def\csname res@sim/image/cgy-mean\endcsname{0.98}
\expandafter\def\csname res@sim/image/edm-wlg\endcsname{0.99}
\expandafter\def\csname res@sim/image/n\endcsname{2{,}000}
\expandafter\def\csname res@sim/image/nrw-max\endcsname{0.83}
\expandafter\def\csname res@sim/image/nrw-min\endcsname{0.30}
\expandafter\def\csname res@sim/image/other-max\endcsname{1.00}
\expandafter\def\csname res@sim/image/other-min\endcsname{0.86}
\expandafter\def\csname res@sim/label/bs-zrh\endcsname{0.23}
\expandafter\def\csname res@sim/label/cgy-edm\endcsname{0.66}
\expandafter\def\csname res@sim/label/cgy-mean\endcsname{0.71}
\expandafter\def\csname res@sim/label/edm-wlg\endcsname{0.17}
\expandafter\def\csname res@sim/label/nrw-max\endcsname{0.17}
\expandafter\def\csname res@sim/label/nrw-min\endcsname{0.05}
\expandafter\def\csname res@steps/10/f1\endcsname{0.654}
\expandafter\def\csname res@steps/10/height\endcsname{0.77}
\expandafter\def\csname res@steps/10/kid\endcsname{22.2}
\expandafter\def\csname res@steps/10/mem\endcsname{1.26}
\expandafter\def\csname res@steps/10/orient\endcsname{4.0}
\expandafter\def\csname res@steps/10/params\endcsname{161}
\expandafter\def\csname res@steps/10/time\endcsname{0.50}
\expandafter\def\csname res@steps/100/f1\endcsname{0.705}
\expandafter\def\csname res@steps/100/height\endcsname{0.66}
\expandafter\def\csname res@steps/100/kid\endcsname{2.6}
\expandafter\def\csname res@steps/100/mem\endcsname{1.26}
\expandafter\def\csname res@steps/100/orient\endcsname{3.3}
\expandafter\def\csname res@steps/100/params\endcsname{161}
\expandafter\def\csname res@steps/100/time\endcsname{5.02}
\expandafter\def\csname res@steps/25/f1\endcsname{0.702}
\expandafter\def\csname res@steps/25/height\endcsname{0.69}
\expandafter\def\csname res@steps/25/kid\endcsname{3.2}
\expandafter\def\csname res@steps/25/mem\endcsname{1.26}
\expandafter\def\csname res@steps/25/orient\endcsname{3.4}
\expandafter\def\csname res@steps/25/params\endcsname{161}
\expandafter\def\csname res@steps/25/time\endcsname{1.25}
\expandafter\def\csname res@steps/50/f1\endcsname{0.706}
\expandafter\def\csname res@steps/50/height\endcsname{0.67}
\expandafter\def\csname res@steps/50/kid\endcsname{2.4}
\expandafter\def\csname res@steps/50/mem\endcsname{1.26}
\expandafter\def\csname res@steps/50/orient\endcsname{3.3}
\expandafter\def\csname res@steps/50/params\endcsname{161}
\expandafter\def\csname res@steps/50/time\endcsname{2.50}
\expandafter\def\csname res@steps/dav2/f1\endcsname{0.682}
\expandafter\def\csname res@steps/dav2/height\endcsname{0.64}
\expandafter\def\csname res@steps/dav2/kid\endcsname{225.3}
\expandafter\def\csname res@steps/dav2/mem\endcsname{0.81}
\expandafter\def\csname res@steps/dav2/orient\endcsname{5.0}
\expandafter\def\csname res@steps/dav2/params\endcsname{98}
\expandafter\def\csname res@steps/dav2/time\endcsname{0.008}
\expandafter\def\csname res@steps/gpu\endcsname{NVIDIA L40S}
\expandafter\def\csname res@steps/htcdc/f1\endcsname{0.645}
\expandafter\def\csname res@steps/htcdc/height\endcsname{0.71}
\expandafter\def\csname res@steps/htcdc/kid\endcsname{59.5}
\expandafter\def\csname res@steps/htcdc/mem\endcsname{0.63}
\expandafter\def\csname res@steps/htcdc/orient\endcsname{5.0}
\expandafter\def\csname res@steps/htcdc/params\endcsname{121}
\expandafter\def\csname res@steps/htcdc/time\endcsname{0.018}
\expandafter\def\csname res@synth/eave/band-hi\endcsname{40}
\expandafter\def\csname res@synth/eave/band-lo\endcsname{12}
\expandafter\def\csname res@synth/eave/eave-drop-05\endcsname{24}
\expandafter\def\csname res@synth/eave/f1-nrw\endcsname{0.651}
\expandafter\def\csname res@synth/eave/f1-other\endcsname{0.744}
\expandafter\def\csname res@synth/eave/n\endcsname{580}
\expandafter\def\csname res@synth/eave/nrw-flat/n\endcsname{92}
\expandafter\def\csname res@synth/eave/nrw-flat/share\endcsname{6}
\expandafter\def\csname res@synth/eave/nrw-pitched/n\endcsname{208}
\expandafter\def\csname res@synth/eave/nrw-pitched/share\endcsname{23}
\expandafter\def\csname res@synth/eave/other-pitched/n\endcsname{259}
\expandafter\def\csname res@synth/eave/other-pitched/share\endcsname{6}
\expandafter\def\csname res@synth/eave/p\endcsname{$p<10^{-11}$}
\expandafter\def\csname res@synth/eavesynth/0.25/f1\endcsname{0.987}
\expandafter\def\csname res@synth/eavesynth/0.5/f1\endcsname{0.943}
\expandafter\def\csname res@synth/eavesynth/1.0/f1\endcsname{0.859}
\expandafter\def\csname res@synth/eavesynth/none/f1\endcsname{0.999}
\expandafter\def\csname res@synth/n\endcsname{254}
\expandafter\def\csname res@synth/n-annex\endcsname{100}
\expandafter\def\csname res@synth/n-main\endcsname{154}
\expandafter\def\csname res@synth/reg/20-over1m\endcsname{21}
\expandafter\def\csname res@synth/reg/corr-after\endcsname{0.24}
\expandafter\def\csname res@synth/reg/corr-before\endcsname{0.61}
\expandafter\def\csname res@synth/reg/n-ortho\endcsname{2{,}032}
\expandafter\def\csname res@synth/reg/n-tilt\endcsname{2{,}794}
\expandafter\def\csname res@synth/reg/ortho-1px\endcsname{90}
\expandafter\def\csname res@synth/reg/ortho-25cm\endcsname{2.5}
\expandafter\def\csname res@synth/reg/ortho-med\endcsname{0}
\expandafter\def\csname res@synth/regsynth/10/est\endcsname{0.75}
\expandafter\def\csname res@synth/regsynth/10/med\endcsname{0}
\expandafter\def\csname res@synth/regsynth/10/p90\endcsname{0.177}
\expandafter\def\csname res@synth/regsynth/10/true\endcsname{0.76}
\expandafter\def\csname res@synth/regsynth/15/est\endcsname{1.00}
\expandafter\def\csname res@synth/regsynth/15/med\endcsname{0.125}
\expandafter\def\csname res@synth/regsynth/15/p90\endcsname{0.707}
\expandafter\def\csname res@synth/regsynth/15/true\endcsname{1.00}
\expandafter\def\csname res@synth/regsynth/20/est\endcsname{1.13}
\expandafter\def\csname res@synth/regsynth/20/med\endcsname{0.25}
\expandafter\def\csname res@synth/regsynth/20/p90\endcsname{1.5}
\expandafter\def\csname res@synth/regsynth/20/true\endcsname{1.38}
\expandafter\def\csname res@synth/regsynth/3/est\endcsname{0.25}
\expandafter\def\csname res@synth/regsynth/3/med\endcsname{0}
\expandafter\def\csname res@synth/regsynth/3/p90\endcsname{0.125}
\expandafter\def\csname res@synth/regsynth/3/true\endcsname{0.25}
\expandafter\def\csname res@synth/regsynth/6/est\endcsname{0.45}
\expandafter\def\csname res@synth/regsynth/6/med\endcsname{0}
\expandafter\def\csname res@synth/regsynth/6/p90\endcsname{0.125}
\expandafter\def\csname res@synth/regsynth/6/true\endcsname{0.45}
\expandafter\def\csname res@synth/regsynth/ortho/est\endcsname{0}
\expandafter\def\csname res@synth/regsynth/ortho/med\endcsname{0}
\expandafter\def\csname res@synth/regsynth/ortho/p90\endcsname{0.125}
\expandafter\def\csname res@synth/regsynth/ortho/true\endcsname{0}
\expandafter\def\csname res@synth/tilt/10/annex-axis\endcsname{$-$0.02}
\expandafter\def\csname res@synth/tilt/10/annex-diag\endcsname{+0.01}
\expandafter\def\csname res@synth/tilt/10/main-axis\endcsname{+0.05}
\expandafter\def\csname res@synth/tilt/10/main-diag\endcsname{+0.10}
\expandafter\def\csname res@synth/tilt/15/annex-axis\endcsname{+0.18}
\expandafter\def\csname res@synth/tilt/15/annex-diag\endcsname{+0.23}
\expandafter\def\csname res@synth/tilt/15/main-axis\endcsname{+0.04}
\expandafter\def\csname res@synth/tilt/15/main-diag\endcsname{+0.07}
\expandafter\def\csname res@synth/tilt/20/annex-axis\endcsname{+0.42}
\expandafter\def\csname res@synth/tilt/20/annex-diag\endcsname{+0.52}
\expandafter\def\csname res@synth/tilt/20/main-axis\endcsname{+0.09}
\expandafter\def\csname res@synth/tilt/20/main-diag\endcsname{+0.17}
\expandafter\def\csname res@synth/tilt/3/annex-axis\endcsname{$-$0.05}
\expandafter\def\csname res@synth/tilt/3/annex-diag\endcsname{$-$0.00}
\expandafter\def\csname res@synth/tilt/3/main-axis\endcsname{+0.03}
\expandafter\def\csname res@synth/tilt/3/main-diag\endcsname{+0.03}
\expandafter\def\csname res@synth/tilt/6/annex-axis\endcsname{$-$0.11}
\expandafter\def\csname res@synth/tilt/6/annex-diag\endcsname{$-$0.00}
\expandafter\def\csname res@synth/tilt/6/main-axis\endcsname{+0.06}
\expandafter\def\csname res@synth/tilt/6/main-diag\endcsname{+0.05}
\expandafter\def\csname res@synth/tilt/annex-20\endcsname{0.52}
\expandafter\def\csname res@synth/tilt/f1-footprint\endcsname{0.31}
\expandafter\def\csname res@synth/tilt/f1-roof\endcsname{+0.02}
\expandafter\def\csname res@synth/tilt/main-20\endcsname{0.17}
\expandafter\def\csname res@synth/tilt/main-max10\endcsname{0.10}
\expandafter\def\csname res@synth/tilt/n-images\endcsname{4{,}455}
\expandafter\def\csname res@tau/ceiling/f1-10\endcsname{0.847}
\expandafter\def\csname res@tau/ceiling/f1-15\endcsname{0.971}
\expandafter\def\csname res@tau/ceiling/f1-20\endcsname{0.996}
\expandafter\def\csname res@tau/ceiling/f1-25\endcsname{0.999}
\expandafter\def\csname res@tau/ceiling/f1-5\endcsname{0.433}
\expandafter\def\csname res@tau/kendall-auc\endcsname{1.00}
\expandafter\def\csname res@tau/kendall-min\endcsname{1.00}
\expandafter\def\csname res@tau/kid-vs-outliers\endcsname{+0.37}
\expandafter\def\csname res@tau/lead-100\endcsname{0.005}
\expandafter\def\csname res@tau/lead-25\endcsname{0.023}
\expandafter\def\csname res@tau/lead-5\endcsname{0.031}
\expandafter\def\csname res@tau/max\endcsname{100}
\expandafter\def\csname res@tau/min\endcsname{5}
\expandafter\def\csname res@tau/rho-max\endcsname{0.29}
\expandafter\def\csname res@tau/rho-min\endcsname{0.19}
\expandafter\def\csname res@xyshift/0/f1\endcsname{0.999}
\expandafter\def\csname res@xyshift/0/orient\endcsname{0.33}
\expandafter\def\csname res@xyshift/12.5/f1\endcsname{0.999}
\expandafter\def\csname res@xyshift/12.5/orient\endcsname{0.33}
\expandafter\def\csname res@xyshift/25/f1\endcsname{0.992}
\expandafter\def\csname res@xyshift/25/orient\endcsname{0.33}
\expandafter\def\csname res@xyshift/50/f1\endcsname{0.818}
\expandafter\def\csname res@xyshift/50/orient\endcsname{0.33}

\title{OrthoCities: A Cross-City Aerial Benchmark and\texorpdfstring{\\}{ } Height-Consistent Point Diffusion for Metric Roof Reconstruction}

\author{%
  Youssef Korny$^{1}$ \qquad Han-Gyeol Kim$^{2}$ \qquad Changhyun Lee$^{2}$ \qquad Gunho Sohn$^{1}$\\
  $^{1}$York University\qquad $^{2}$TelePIX\\
  {\tt\small \{ykorny, gsohn\}@yorku.ca \qquad \{khanai, lch0226\}@telepix.net}
}

\begin{document}
\ifdefined\suppbuild
\clearpage
\ifdefined\fullbuild\else\setcounter{page}{1}\fi %
\maketitlesupplementary
\setcounter{section}{0}\renewcommand{\thesection}{\Alph{section}}\renewcommand{\theHsection}{supp.\Alph{section}}
\setcounter{table}{0}\renewcommand{\thetable}{S\arabic{table}}\renewcommand{\theHtable}{supp.\arabic{table}}
\setcounter{figure}{0}\renewcommand{\thefigure}{S\arabic{figure}}\renewcommand{\theHfigure}{supp.\arabic{figure}}
\setcounter{equation}{0}\renewcommand{\theequation}{S\arabic{equation}}\renewcommand{\theHequation}{supp.\arabic{equation}}
\renewcommand{\dblfloatpagefraction}{0.8}

\section{\dataset Construction and Curation Details}
\label{sec:supp:dataset}

This supplementary document provides comprehensive specifications for \dataset, detailing primary geospatial sources, legal licensing terms, multi-stage filtering protocols, geometric canonicalization, and distributional properties across each metropolitan domain.

\subsection{Data Sources, Sensor Profiles, and Licensing}
\label{sec:supp:sources}

\Cref{tab:supp:sources} outlines the municipal geometry providers, aerial survey specifications, spatial resolutions, and licenses across all 12 evaluated urban centers. Models and orthophotos are matched in time where the sources allow: image and model years agree within one year everywhere except Calgary (three years). In Cape Town, where aerial surveys span multi-year temporal intervals, each building instance is paired with imagery from the flight campaign matching its cadastre survey vintage. A minority of Cape Town and North Rhine-Westphalia buildings has larger acquisition gaps.

\paragraph{Licenses.}
The sources carry different terms (\cref{tab:supp:sources}). The North Rhine-Westphalia LoD2 models and DOP10 orthophotos are published under Datenlizenz Deutschland -- Zero 2.0, which permits any use without conditions. swisstopo's swissBUILDINGS3D and SWISSIMAGE and the Basel-Stadt cadastre are open government data that require attribution only, the Stadt Z\"urich roof model is published for open use, and Land Information New Zealand releases the Wellington orthophotos under CC BY 4.0. The geometry of Calgary, Edmonton, Montr\'eal, Cape Town, and Wellington comes from BuildingWorld~\cite{huang2026buildingworld}, which is licensed under CC BY-NC-SA 4.0 (non-commercial, share-alike). The City of Cape Town permits redistribution of its orthophotos with attribution; only the Calgary, Edmonton, and Montr\'eal orthophotos require their providers' permission to be redistributed.

\paragraph{Release.}
For out-of-the-box reproducibility, the pre-processed \dataset will be hosted on Hugging Face Datasets with a permanent DOI: orthophoto crops, SAM2.1 masks, registered LoD2 meshes, 10,000-point clouds and the P1/P2 splits, each file with a checksum, in one download without external fetching or regeneration. The benchmark scripts, which compute every metric and protocol of \cref{sec:benchmark:metrics,sec:benchmark:protocols}, will be released in the same repository. The source imagery of all twelve cities is already publicly accessible: every orthophoto we use is served by its provider's public map service, so anyone can obtain the same images today. The nine cities whose imagery may be redistributed (the five North Rhine-Westphalia cities, Basel, Zurich, Wellington and Cape Town, the P2 city) will be available by unauthenticated download. For Calgary, Edmonton and Montr\'eal, the repository will hold the meshes, point clouds and splits with a script that fetches the identical crops from the providers' public services and verifies them against the published checksums, so the full benchmark can be reproduced from the first release. Our curated crops of these three cities will be added to it, behind a click-through research agreement (CC BY-NC-SA 4.0 and municipal attribution), upon license approval, which we requested in November 2026. Each released file will keep the license of its source (Tab.~\ref{tab:supp:sources}); because the geometry of five cities derives from BuildingWorld, OrthoCities as a whole will be released under CC BY-NC-SA 4.0.

\begin{table*}[t]
  \centering
  \resizebox{\textwidth}{!}{%
  \begin{tabular}{@{}llllcccl@{}}
    \toprule
    City & Geometry source & Geometry license & Imagery source & GSD (cm) & Ortho &
      Image\,/\,model year & Image license \\
    \midrule
    Calgary     & BuildingWorld (City of Calgary)    & CC BY-NC-SA 4.0 & City of Calgary orthophoto  & 7.5 & true & 2025\,/\,2022 & \copyright{} City of Calgary; redistribution requested$^\S$ \\
    Edmonton    & BuildingWorld (City of Edmonton)   & CC BY-NC-SA 4.0 & City of Edmonton 2019 (Pictometry) & 7.5 & conv. & 2019\,/\,2019 & no open license; redistribution requested$^\S$ \\
    Montr\'eal  & BuildingWorld (Ville de Montr\'eal) & CC BY-NC-SA 4.0 & CMM orthophoto 2016 & 6 & true & 2016\,/\,2016 & \copyright{} CMM; no open license; redistribution requested$^\S$ \\
    Cape Town   & BuildingWorld (Cape Town LoD2)     & CC BY-NC-SA 4.0 & City of Cape Town, epoch matched per building & 8$^\ast$ & conv. & 2013--2023, matched & \copyright{} City of Cape Town; redistribution with attribution \\
    Wellington  & BuildingWorld                      & CC BY-NC-SA 4.0 & LINZ Wellington urban aerial & 7.5 & conv. & 2021\,/\,2021 & CC BY 4.0 \\
    \midrule
    Dortmund, Cologne, & OpenGeodata.NRW LoD2 (CityGML) & dl-de/zero-2-0 & NRW DOP10 & 10 & true & 2025\,/\,2025$^\dagger$ & dl-de/zero-2-0 \\
    D\"usseldorf, Bonn &                          &                &           &    &      &                  & \\
    M\"unster   & OpenGeodata.NRW LoD2 (CityGML)     & dl-de/zero-2-0  & NRW DOP10                   & 10  & true  & 2026\,/\,2025 & dl-de/zero-2-0 \\
    Basel       & swissBUILDINGS3D 3.0, Basel-Stadt cadastre & swisstopo OGD; Basel-Stadt OGD & swisstopo SWISSIMAGE & 10 & conv. & 2024\,/\,2024 & swisstopo OGD \\
    Zurich      & Stadt Z\"urich roof model          & open use        & swisstopo SWISSIMAGE        & 10  & conv. & 2025\,/\,2024 & swisstopo OGD \\
    \bottomrule
  \end{tabular}}
  \caption{Overview of geometric models and visual data sources in \dataset, with licenses as checked in November 2026. $^\S$Redistribution requested from the provider in November 2026: its crops will be hosted directly once permission is granted, and a checksum-verified script that fetches them from the provider's public service will be provided (\cref{sec:supp:sources}). $^\ast$Cape Town includes 1{,}451 instances sampled at 5\,cm GSD. $^\dagger$A subset of the North Rhine-Westphalia models originates from 2016--2017 cadastre surveys.}
  \label{tab:supp:sources}
\end{table*}

\subsection{Instance Filtering and Pipeline Ingestion}
\label{sec:supp:selection}

Candidate architectural structures undergo strict geometric admission checks:
\begin{enumerate}
  \item \textbf{Scale and Extent:} The ground-plane footprint area must be at least 20\,m$^2$, pruning temporary auxiliary sheds and digitization noise.
  \item \textbf{Centroid Bounding Radius:} Every footprint boundary vertex must lie within 14\,m of the footprint centroid. Because training patches span 32\,m $\times$ 32\,m, this constraint guarantees an isotropic safety margin of at least 2\,m under arbitrary in-plane rotations.
\end{enumerate}
In Calgary and Montr\'eal, buildings taller than 60\,m are omitted at ingestion. In every city, buildings taller than 30\,m are then excluded from training and evaluation. In all cities except Calgary, Montr\'eal and Wellington, the number of buildings per region is capped, so that dense commercial districts do not dominate a city's distribution.

Each crop covers 48\,m $\times$ 48\,m at 12.5\,cm per pixel ($384 \times 384$), in a local east-north-up frame centered on the footprint centroid. A 32\,m training window rotated freely spans at most $\sqrt{2} \cdot 32 \approx 45.3$\,m, so it stays inside real image pixels.
\subsection{Instance Masks}
\label{sec:supp:masks}

We segment every building with a single frozen SAM2.1~\cite{ravi2024sam2} (Hiera-B+) checkpoint across all cities, passing each mask alongside RGB as an unthresholded 8-bit probability map. Predicting masks from the image rather than rasterizing cadastre polygons captures the visible roof extent, including off-nadir relief displacement (lean), and supports inference without a 3D model or cadastre.

\paragraph{Prompting experiment.}
We evaluate six SAM2.1 strategies on \res{masks/n} buildings per city by median IoU (binarized at 0.5) against the unregistered cadastre footprint (\cref{tab:supp:sam}). We pair two prompts, the footprint centroid (\emph{Point}) and the footprint bounding box plus centroid (\emph{Box}), with three selection rules over center-covering candidates: highest SAM2 confidence (\emph{Score}), smallest area (\emph{Smallest}), and highest footprint IoU (\emph{Fp.\ IoU}, an oracle upper bound).

\emph{Box} prompts outperform \emph{Point} prompts in every city under every rule, and once constrained by a box, the selection rule barely matters (\cref{tab:supp:sam}). \emph{Point} prompts succeed on detached housing (e.g., Edmonton, Calgary, Wellington) but fail where buildings touch (e.g., Basel, Zurich), even under the oracle \emph{Fp.\ IoU} rule (\res{masks/bs/point-fpiou} and \res{masks/zrh/point-fpiou}): a single click on a contiguous roof is ambiguous between a roof facet, the building, and the city block, causing \emph{Smallest} to latch onto individual facets everywhere. We therefore use \emph{Box} + \emph{Fp.\ IoU} as the benchmark's \emph{delivered} mask.

\paragraph{Robustness to mask errors.}
Perturbing only the test-time mask channel with fixed model weights and sampling (\cref{tab:supp:masks}, second group) shows that \method relies on the mask primarily for instance localization rather than exact contours. Replacing the soft SAM2.1 mask with a hard binary LoD2 footprint improves the results slightly (F1@25\,cm of \res{maskin/footprint/all-f1} vs.\ \res{maskin/delivered/all-f1}). Eroding or dilating by 1\,m moderately lowers F1 (\res{maskin/erode/all-f1} and \res{maskin/dilate/all-f1}) with negligible impact on height or orientation. Shifting the mask by 2\,m drops F1 to \res{maskin/shift/all-f1} while height MAE stays constant (\res{maskin/shift/all-height}\,m), as the roof is reconstructed intact at the shifted location. Conversely, an empty or full-white mask removes the instance cue and collapses all metrics (F1 of \res{maskin/black/all-f1} and \res{maskin/white/all-f1}). Severe segmentation failures, such as a mask that merges an adjacent building or truncates a roof wing, propagate directly into the generated point cloud.

\paragraph{Footprint-free inference.}
Because the cadastre only supplies a coarse prompt box for the delivered mask, deployment without footprints can simply prompt SAM2.1 with a box from any 2D detector, OpenStreetMap, or user input using the reference-free \emph{Score} rule, which matches the delivered mask's IoU (\cref{tab:supp:sam}).

To test the stricter zero-box setting, we evaluate \method with a point-only \emph{mesh-free} mask (\emph{Point} + \emph{Score}), centering the crop and reference frame on the active mask's centroid (\cref{tab:supp:masks}, Mesh-free). Across all cities, switching to a center click reduces mean F1@25\,cm from \res{maskin/delivered/all-f1} to \res{maskin/meshfree/all-f1} and increases orientation and height errors (\res{maskin/delivered/all-orient}$^\circ$ to \res{maskin/meshfree/all-orient}$^\circ$; \res{maskin/delivered/all-height}\,m to \res{maskin/meshfree/all-height}\,m). Splitting test roofs by cadastre adjacency shows that this drop is concentrated on touching buildings, where point-mask IoU falls to \res{maskin/touch-iou} (vs.\ \res{maskin/detached-iou} on detached) and median per-roof F1 drops by \res{maskin/touch-f1drop-median} (vs.\ \res{maskin/detached-f1drop-median} on detached). On detached roofs, point prompts fail only when SAM2.1 isolates a single roof tier or collapses to a speck around the click (\cref{fig:supp:maskswap}, middle). Thus, a single click suffices for most detached buildings, whereas contiguous roofs require a coarse bounding box.

\begin{figure}[t]
  \centering
  \includegraphics[width=0.9\columnwidth]{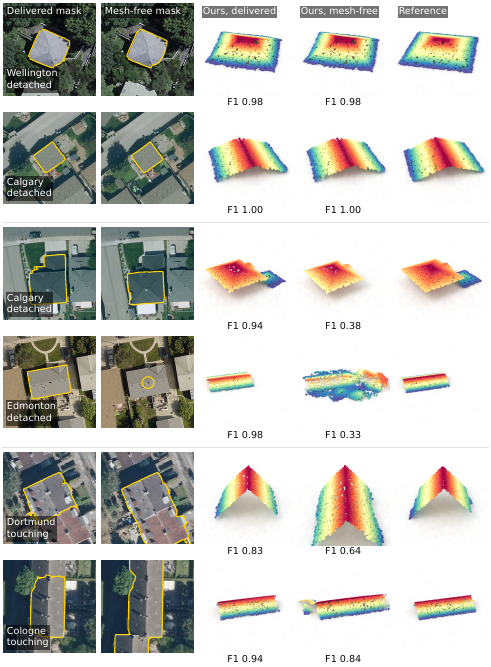}
  \caption{Delivered vs.\ mesh-free masks on detached roofs where both succeed (top), detached failure cases of the mesh-free mask (middle), and touching roofs (bottom), with \method F1@25\,cm. Examples have delivered F1 $\ge 0.8$ and are selected by rule (touching pair chosen among typical roofs). Rings mark collapsed speck masks.}
  \label{fig:supp:maskswap}
\end{figure}

\begin{table}[t]
  \centering
  \footnotesize
  \setlength{\tabcolsep}{4pt}
  \begin{tabular}{@{}lcccccc@{}}
\toprule
 & \multicolumn{3}{c}{Center point} & \multicolumn{3}{c}{Footprint box} \\
\cmidrule(lr){2-4} \cmidrule(l){5-7}
City & Score & Smallest & Fp.\ IoU & Score & Smallest & Fp.\ IoU \\
\midrule
Edmonton & 0.91 & 0.45 & 0.93 & 0.93 & 0.93 & 0.94 \\
Calgary & 0.87 & 0.38 & 0.91 & 0.92 & 0.92 & 0.93 \\
Wellington & 0.85 & 0.44 & 0.91 & 0.91 & 0.91 & 0.93 \\
Montr\'eal & 0.74 & 0.65 & 0.84 & 0.88 & 0.87 & 0.89 \\
Cape Town & 0.65 & 0.43 & 0.77 & 0.81 & 0.81 & 0.83 \\
Bonn & 0.55 & 0.45 & 0.71 & 0.77 & 0.77 & 0.79 \\
M\"unster & 0.55 & 0.43 & 0.74 & 0.81 & 0.79 & 0.82 \\
Cologne & 0.52 & 0.42 & 0.70 & 0.79 & 0.78 & 0.81 \\
D\"usseldorf & 0.52 & 0.44 & 0.70 & 0.80 & 0.79 & 0.82 \\
Dortmund & 0.51 & 0.44 & 0.74 & 0.81 & 0.79 & 0.82 \\
Zurich & 0.42 & 0.30 & 0.57 & 0.81 & 0.78 & 0.84 \\
Basel & 0.41 & 0.33 & 0.56 & 0.80 & 0.79 & 0.83 \\
\bottomrule
\end{tabular}

  \caption{SAM2.1 prompting experiment: median IoU with the unregistered cadastre footprint on \res{masks/n} buildings per city. \emph{Point} + \emph{Score} is the mesh-free mask, \emph{Box} + \emph{Score} the reference-free gate mask, and \emph{Box} + \emph{Fp.\ IoU} the delivered mask.}
  \label{tab:supp:sam}
\end{table}

\begin{table*}[t]
  \centering
  \footnotesize
  \setlength{\tabcolsep}{4pt}
  \begin{tabular}{@{}lccccccccc@{}}
\toprule
 & \multicolumn{3}{c}{All test roofs} & \multicolumn{3}{c}{Touching} & \multicolumn{3}{c}{Detached} \\
\cmidrule(lr){2-4} \cmidrule(lr){5-7} \cmidrule(lr){8-10}
Mask & Height (m) $\downarrow$ & F1 $\uparrow$ & Orient.\ ($^\circ$) $\downarrow$ & Height (m) $\downarrow$ & F1 $\uparrow$ & Orient.\ ($^\circ$) $\downarrow$ & Height (m) $\downarrow$ & F1 $\uparrow$ & Orient.\ ($^\circ$) $\downarrow$ \\
\midrule
Delivered (footprint box) & 0.66 & 0.705 & 3.3 & 0.71 & 0.687 & 3.3 & 0.65 & 0.703 & 3.5 \\
Footprint box, SAM2 score & 0.67 & 0.704 & 3.3 & 0.71 & 0.685 & 3.3 & 0.65 & 0.703 & 3.5 \\
\midrule
LoD2 footprint & 0.67 & 0.713 & 3.3 & 0.72 & 0.694 & 3.3 & 0.66 & 0.711 & 3.5 \\
Eroded by 1\,m & 0.70 & 0.667 & 3.4 & 0.75 & 0.651 & 3.4 & 0.69 & 0.664 & 3.6 \\
Dilated by 1\,m & 0.64 & 0.667 & 3.5 & 0.69 & 0.650 & 3.4 & 0.62 & 0.665 & 3.6 \\
Shifted by 2\,m & 0.66 & 0.592 & 3.7 & 0.71 & 0.583 & 3.7 & 0.64 & 0.587 & 3.9 \\
\midrule
Mesh-free (center point) & 0.80 & 0.568 & 4.7 & 0.84 & 0.533 & 4.9 & 0.78 & 0.571 & 4.8 \\
\midrule
Empty (all 0) & 1.66 & 0.327 & 6.6 & 1.79 & 0.301 & 6.5 & 1.61 & 0.337 & 6.7 \\
Full view (all 1) & 0.99 & 0.137 & 6.8 & 1.03 & 0.127 & 6.7 & 0.97 & 0.140 & 6.9 \\
\bottomrule
\end{tabular}

  \caption{\method across test-time masks using a fixed checkpoint, sampler, and seed (first row matches the main paper). \emph{Touching/Detached}$^\ddagger$: grouped by cadastre adjacency ($^\ddagger$source GIS schemas lack valid neighbor splits in two cities, so predominantly detached Calgary is assigned to detached and rowhouse-dense Montr\'eal to touching). Metrics: height MAE (m), F1@25\,cm, and orientation error ($^\circ$).}
  \label{tab:supp:masks}
\end{table*}

\subsection{Registration}
\label{sec:supp:registration}

To align each cadastre footprint with the image, we cross-correlate (via FFT) the footprint against the binarized SAM2.1 candidates (thresholded at 0.5) from both prompts on the crop grid; because translation preserves area, the correlation peak directly maximizes IoU. A building is rejected if no valid shift is found, if its post-shift IoU remains below 0.5, or if the shift exceeds a per-city cap (\res{registration/cap-min}--\res{registration/cap-max}\,m). This quality filter discards \res{registration/corpus/rejected}\,\% of eligible buildings overall and \res{registration/mtl/rejected}\,\% in Montr\'eal, where large offsets frequently exceed the cap (\cref{tab:supp:registration}).

Post-registration agreement, measured as the IoU between the shifted footprint and its matched candidate, improves in every city, showing the largest gains in Calgary and Montr\'eal and the smallest in the five NRW cities, whose orthophotos and 3D models originate from the same state survey (\cref{fig:supp:registration}). Across the corpus, median IoU reaches \res{registration/corpus/iou-p50} (10th percentile: \res{registration/corpus/iou-p10}) and \res{registration/corpus/test-p50} on the test split (\cref{tab:supp:registration}). This IoU serves as a consistency check rather than a metric alignment error: it is unitless and scale-dependent, since an identical boundary offset penalizes a small footprint more heavily than a large one. Moreover, it remains below 1 even under a perfect shift because the image captures roof overhangs and perspective lean where the cadastre traces ground-level walls, alongside inherent SAM2.1 boundary noise.

Any residual misalignment has little impact on benchmark scoring. Orientation error is translation-invariant (\cref{sec:supp:bench:metrics}), and horizontally displacing a perfect prediction by one crop pixel (12.5\,cm) leaves its F1@25\,cm at \res{xyshift/12.5/f1}, while a two-pixel shift (25\,cm) lowers it only from \res{xyshift/0/f1} to \res{xyshift/25/f1} (mean over 64 relief roofs per city).

\begin{figure}[t]
  \centering
  \includegraphics[width=\columnwidth]{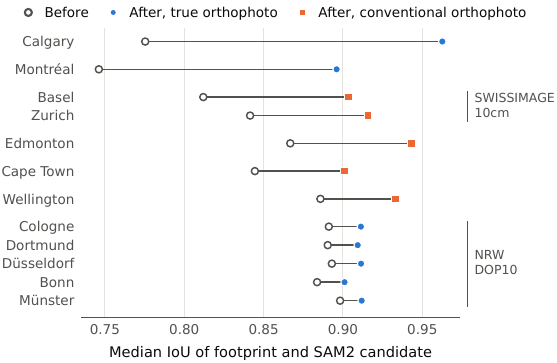}
  \caption{Median IoU between the cadastre footprint and its SAM2.1 candidate before and after registration per city, grouped by imagery program.}
  \label{fig:supp:registration}
\end{figure}

\begin{table}[t]
  \centering
  \footnotesize
  \setlength{\tabcolsep}{4pt}
  \begin{tabular}{@{}lcccc@{}}
\toprule
 & Shift (m) & Rejected & IoU after & Test IoU \\
City & p50 / p95 & (\%) & p50 / p10 & p50 \\
\midrule
Calgary & 1.15 / 1.74 & 0.7 & 0.963 / 0.936 & 0.961 \\
Edmonton & 0.52 / 1.15 & 0.7 & 0.943 / 0.860 & 0.946 \\
Wellington & 0.35 / 0.84 & 1.2 & 0.933 / 0.830 & 0.929 \\
Zurich & 0.71 / 2.13 & 6.3 & 0.916 / 0.858 & 0.920 \\
M\"unster & 0.18 / 0.64 & 1.5 & 0.912 / 0.866 & 0.913 \\
D\"usseldorf & 0.28 / 0.73 & 2.1 & 0.911 / 0.867 & 0.914 \\
Cologne & 0.28 / 0.80 & 1.8 & 0.911 / 0.867 & 0.914 \\
Dortmund & 0.28 / 0.76 & 1.6 & 0.909 / 0.867 & 0.905 \\
Basel & 0.76 / 2.16 & 3.1 & 0.903 / 0.826 & 0.903 \\
Bonn & 0.28 / 0.79 & 1.7 & 0.901 / 0.863 & 0.907 \\
Cape Town & 0.35 / 1.12 & 3.5 & 0.901 / 0.741 & 0.919 \\
Montr\'eal & 1.23 / 2.30 & 16.8 & 0.896 / 0.760 & 0.908 \\
\midrule
Corpus & 0.62 / 1.67 & 2.2 & 0.936 / 0.838 & 0.924 \\
\bottomrule
\end{tabular}

  \caption{Per-city registration summary: applied shift magnitude, share of eligible buildings rejected, and post-shift footprint-to-candidate IoU across all buildings and on the test split, ranked by median IoU.}
  \label{tab:supp:registration}
\end{table}

\paragraph{Validation on synthetic renders.}
The post-shift IoU of \cref{tab:supp:registration} shows that the footprint and the mask agree, not that the shift is correct, and real imagery provides no ground-truth position to check it against. We therefore apply the same registration to synthetic scenes from an Unreal Engine-based renderer, where the true position is known. The test set comprises \res{synth/n} buildings that meet the benchmark filters, each rendered as a true orthophoto under eight sun azimuths (\res{synth/reg/n-ortho} images) and as views tilted by 3--20$^\circ$ along two directions (\res{synth/reg/n-tilt} images), with masks from SAM2.1 under the \emph{Box} prompt of \cref{sec:supp:masks}.

On true orthophotos, where the correct shift is zero, the median estimated shift is \res{synth/reg/ortho-med}\,m and \res{synth/reg/ortho-1px}\,\% of shifts stay within one pixel (12.5\,cm); only \res{synth/reg/ortho-25cm}\,\% exceed 25\,cm, mostly where trees hide part of the roof.

On tilted views, the roof is displaced by $z\tan\theta$, and we compare the estimated shift with the shift that registers the footprint to the rendered roof and wall silhouette (\cref{tab:supp:regsynth}). The median error is \res{synth/regsynth/10/med}\,m up to 10$^\circ$, \res{synth/regsynth/15/med}\,m at 15$^\circ$ and \res{synth/regsynth/20/med}\,m at 20$^\circ$, and after registration the correlation between building height and shift falls from \res{synth/reg/corr-before} to \res{synth/reg/corr-after}. At 20$^\circ$, however, \res{synth/reg/20-over1m}\,\% of the views are off by more than 1\,m, where SAM2.1 either misses an occluded part of the roof or includes the exposed wall. Up to about 15$^\circ$, the registration thus places the reference on the visible roof, as intended.

\begin{table}[t]
  \centering
  \footnotesize
  \setlength{\tabcolsep}{4pt}
  \begin{tabular}{@{}lcccc@{}}
\toprule
View & True & Est. & Med.\ err. & p90 err. \\
\midrule
True ortho  & 0 & 0 & 0 & 0.125 \\
3$^\circ$   & 0.25 & 0.25 & 0 & 0.125 \\
6$^\circ$   & 0.45 & 0.45 & 0 & 0.125 \\
10$^\circ$  & 0.76 & 0.75 & 0 & 0.177 \\
15$^\circ$  & 1.00 & 1.00 & 0.125 & 0.707 \\
20$^\circ$  & 1.38 & 1.13 & 0.25 & 1.5 \\
\bottomrule
\end{tabular}

  \caption{Registration on synthetic renders with known positions (meters,
    medians; one pixel is 0.125\,m). True: shift that registers the footprint
    to the rendered roof and wall silhouette. Est.: shift estimated from the
    SAM2.1 mask. Error: estimated against true shift.}
  \label{tab:supp:regsynth}
\end{table}

\subsection{Roof Points and Confidence}
\label{sec:supp:points}

The 10{,}000 roof points are sampled with a seed tied to the building id and take the normal of their mesh face. The frame of \cref{eq:frame} points to true north, correcting the meridian convergence ($0.23^\circ$--$0.56^\circ$ across Edmonton), and $s$ and $z_g$ are stored per building so world coordinates can be recovered. Each pair has a confidence
\begin{equation}
  w = \mathrm{IoU}_{\text{gate}} \cdot 0.5^{\,\Delta t / 15},
  \label{eq:supp:confidence}
\end{equation}
with $\Delta t$ the image--model gap in years; both factors are stored, and the benchmark uses $w \geq 0.8$.
The 15-year half-life is a fixed prior shared by all cities, not a fitted value: under the gate $w \geq 0.8$ it admits an image--model gap of at most $15\log_2 1.25 \approx 4.8$ years even at perfect IoU, so older pairs enter neither training nor the benchmark.
\subsection{City Similarity}
\label{sec:supp:similarity}

To verify that each city contributes distinct data and to prevent cities from the same regional survey from leaking across splits in our city-diversity experiment (\cref{tab:diversity}), we group cities by quantifying inter-city similarity across three distances in $[0, 1]$. For building geometry and label quality, we compute the mean Jensen--Shannon distance between city-level histograms of geometric attributes (footprint radius, height, area, relief, and roof planes) and quality metrics (delivered-mask IoU, confidence, and registration shift). For visual appearance, we run a nearest-neighbor two-sample test on frozen DINOv2 ViT-B/14~\cite{oquab2024dinov2} features extracted from \res{sim/image/n} unmasked evaluation views per city: within each city pair, every view is assigned the city label of its nearest neighbor, and the resulting accuracy $a$ defines the distance $\max(0, 2a - 1)$, ranging from $0$ (indistinguishable distributions) to $1$ (perfectly separable). We average the three distances into a combined metric and cluster cities via average linkage (\cref{fig:supp:similarity}).

The resulting distances confirm the need for cluster-level splits. The five North Rhine-Westphalia (NRW) cities, which share a single aerial survey and 3D model source, are the closest across every modality (geometry: \res{sim/geometry/nrw-min}--\res{sim/geometry/nrw-max}; images: \res{sim/image/nrw-min}--\res{sim/image/nrw-max}), so holding out entire clusters rather than single cities keeps four nearly identical NRW neighbors out of the training set. Beyond NRW, visual appearance is almost completely separable between cities: image distance ranges from \res{sim/image/other-min} to \res{sim/image/other-max} across different aerial programs, and reaches \res{sim/image/bs-zrh} even between Basel and Zurich, which share the same national survey. Each city thus contributes distinct imaging characteristics alongside its architectural geometry.

Cutting the combined dendrogram yields the six clusters used in \cref{tab:diversity} (\cref{fig:supp:similarity}d), two of which are driven by label quality rather than geometry or appearance. Specifically, Calgary is closest to Edmonton in both geometry (\res{sim/geometry/cgy-edm}) and imagery (\res{sim/image/cgy-edm}), but its large registration shifts and corpus-leading post-registration agreement (\cref{tab:supp:registration}) yield a mean label-quality distance of \res{sim/label/cgy-mean} to all other cities, isolating it as a singleton cluster. Conversely, Edmonton and Wellington pair through similar label quality (\res{sim/label/edm-wlg}) and building geometry (\res{sim/geometry/edm-wlg}), even though their images are almost fully separable (\res{sim/image/edm-wlg}).

\begin{figure*}[t]
  \centering
  \includegraphics[width=\textwidth]{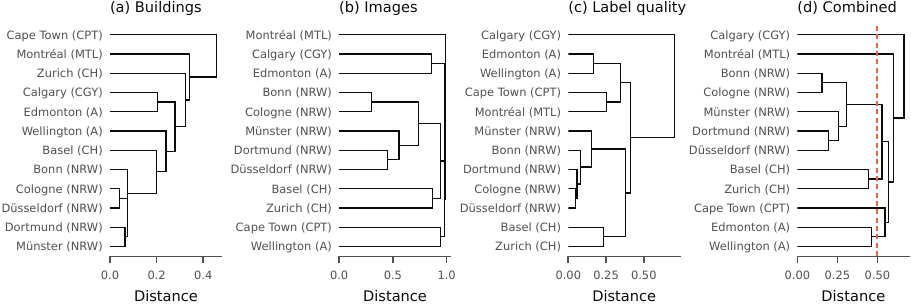}
  \caption{Inter-city distance matrices clustered by average linkage: (a) building geometry, (b) image appearance (frozen DINOv2), (c) label quality, and (d) their combined mean, with the dashed cut defining the six clusters of \cref{tab:diversity} (in brackets).}
  \label{fig:supp:similarity}
\end{figure*}

\section{Benchmark Details}
\label{sec:supp:benchmark}

\subsection{Input and Output}
\label{sec:supp:bench:task}

At test time, each method receives a north-up $32\,\text{m}$ RGB view ($256 \times 256$ pixels, cropped from the $48\,\text{m}$ patch) and the soft SAM2.1 mask, both centered on the mask centroid. Along with the image and mask, we provide the scale factor, source GSD, and orthophoto type. The reference lives in the frame of \cref{eq:frame}, centered on the footprint centroid, which differs from the mask-centered view by the offset between the two centroids. Because this offset is derived from the reference footprint, it only defines the scoring frame and is never an input: no method, including \method, receives it. The evaluation harness adds it to every prediction after inference, a pure translation that is equivalent to scoring prediction and reference in the mask-centered frame, so horizontal placement is still judged against the mask alone. All other metadata—including ground elevation, building height, and the cadastre footprint—are withheld; methods that consume the ground-truth footprint are reported separately as an oracle. Any spatial trimming of the output geometry must rely solely on the method's own predictions using an explicitly stated rule. For uniform evaluation, every submission is resampled to $10{,}000$ points: meshes via area-weighted surface sampling (seeded by the sample identifier), height fields on a jittered grid, interpolated bilinearly, inside the input mask where the method predicts at least 1\,m above ground (\cref{sec:supp:exp:baselines}), and point clouds via farthest-point sampling (submissions with fewer than $10{,}000$ points are rejected).

\subsection{Held-Out Protocol}
\label{sec:supp:bench:p2}

In our cross-city generalization protocol (P2), the held-out city cluster contributes no buildings to training or model selection, while models trained with and without the cluster share an identical architecture, training recipe, step count, and sampler. We hold out Cape Town for this protocol: it is among the most visually and geometrically distinct cities (\cref{sec:supp:similarity}), lies on a separate continent, and features the oldest imagery and shallowest roofs in the corpus. Unlike Basel and Zurich, none of Cape Town's test buildings exceed the 99th height percentile of the remaining training corpus, ensuring that height error measures domain shift to an unseen city rather than out-of-distribution building heights.

The zero-shot P2 evaluation set comprises \numheldoutper buildings from each of the \numheldoutregions Cape Town regions across every split, selected under the standard in-distribution (P1) filters. P2 reports both the standalone zero-shot score of the model trained without Cape Town and the generalization gap (the cost of the unseen city), defined as the per-building score difference between the models trained without and with Cape Town on the Cape Town roofs of the P1 test split (with $95\,\%$ bootstrap confidence intervals). As a control, we also verify that this difference remains near zero across the other eleven in-distribution cities. P2 thus measures full-scale zero-shot transfer on a single held-out city; the city-diversity study (\cref{tab:diversity}) evaluates transfer to further unseen city groups, but with scaled-down models rather than the full architecture.

\subsection{Metric Details}
\label{sec:supp:bench:metrics}

We first define the metrics and then verify that each responds to the error it is meant to measure, and that the F1 threshold does not decide the comparison.

\paragraph{Height.}
Let $\hat z_i$ and $z_j$ be the heights of the points of $\ptspred$ and
$\ptsref$, and $Q_q$ the $q$-quantile. Per building,
\begin{equation}
  \begin{gathered}
  e_{\mathrm{h}} = \bar{\hat z} - \bar z, \qquad
  e_{\mathrm{eave}} = Q_{0.1}(\hat z) - Q_{0.1}(z), \\
  e_{\mathrm{ridge}} = Q_{0.9}(\hat z) - Q_{0.9}(z),
  \end{gathered}
  \label{eq:supp:height}
\end{equation}
where the bar is the mean over points, an area-weighted mean since points are
sampled uniformly by area. We report the mean of $|e|$ over buildings and the
signed bias, the mean of $e_{\mathrm{h}}$.

Where a reference omits the eave overhang, $e_\text{eave}$ is biased downward for a correct prediction (Sec.~\ref{sec:supp:eaves_ortho}).

\paragraph{Vertical alignment.}
With $d_B(a) = \min_{b \in B} \lVert a - b \rVert$, the Chamfer distance of
\cref{eq:zshift} is
\begin{equation}
  \operatorname{CD}(A, B) = \frac{1}{|A|} \sum_{a \in A} d_B(a)^2
    + \frac{1}{|B|} \sum_{b \in B} d_A(b)^2 .
  \label{eq:supp:chamfer}
\end{equation}
$\zshift$ is found by a dense scan, as the objective has a local minimum
wherever a predicted plane snaps to a reference plane, over
\begin{equation}
  \begin{gathered}
  d \in [d_0 - w,\ d_0 + w], \qquad d_0 = \bar z - \bar{\hat z}, \\
  w = r(\ptspred) + r(\ptsref) + 0.5\,\mathrm{m},
  \end{gathered}
  \label{eq:supp:window}
\end{equation}
with $r(\cdot) = \max z - \min z$ the relief, on 1{,}024 points per cloud,
first with a step of at most 5\,cm and then of 0.5\,cm around the best
coarse shift. The window never clips the optimum, and the scan is exactly
equivariant to vertical translation.

\paragraph{Shape F1.}
On the aligned prediction $\ptspred' = \ptspred + \zshift \ez$,
\begin{equation}
  \begin{aligned}
  \mathrm{Pr}_\tau &= \frac{1}{|\ptspred'|} \sum_{\hat p \in \ptspred'}
    \mathbf{1}\bigl[d_{\ptsref}(\hat p) < \tau\bigr], \\
  \mathrm{Re}_\tau &= \frac{1}{|\ptsref|} \sum_{p \in \ptsref}
    \mathbf{1}\bigl[d_{\ptspred'}(p) < \tau\bigr],
  \end{aligned}
  \label{eq:supp:pr}
\end{equation}
and $\mathrm{F1}_\tau = 2\,\mathrm{Pr}_\tau \mathrm{Re}_\tau /
(\mathrm{Pr}_\tau + \mathrm{Re}_\tau)$, with $\tau = 25$\,cm, chosen as described below.

\paragraph{Orientation and pitch.}
For the unit normals $\nrmpred$ and $\nrmref$, all oriented upward, the
one-sided term of \cref{eq:orient} is
\begin{equation}
  \delta(A, B) = \frac{1}{|A|} \sum_{\mathbf a \in A}
    \min_{\mathbf b \in B} \arccos\bigl(\mathbf a^\top \mathbf b\bigr),
  \label{eq:supp:delta}
\end{equation}

A Chamfer distance between the Gaussian images of the two roofs, on 4{,}096
points per cloud. Opposite slopes are not merged. Predicted normals are fitted
by PCA over 16 neighbors; the reference keeps its exact face normals, since
PCA normals turn vertical along ridges. The pitch, descriptive and not scored,
is
\begin{equation}
  \begin{gathered}
  \theta(\mathbf n) = \arccos |n_z|, \\
  \mathrm{pitch} = \operatorname{median}\bigl\{\theta(\mathbf n) :
    \theta(\mathbf n) > 10^\circ\bigr\},
  \end{gathered}
  \label{eq:supp:pitch}
\end{equation}
and 0 for a roof with no face steeper than $10^\circ$.

\paragraph{Realism.}
KID (\cref{sec:benchmark:metrics}), with the uniform input of \cref{sec:supp:bench:kid}, is computed once over the relief roofs of all twelve cities, between the set of predictions and the set of references of the same buildings, with the unbiased estimator; its spread is the standard deviation over 20 random halves of the buildings. The real-roof floor draws training roofs, matched in number per city, against the same references.

\paragraph{What each metric responds to.}
\Cref{tab:supp:sensitivity} applies one controlled defect at a time to perfect predictions, fresh draws of 10{,}000 points from the reference mesh, of \res{sens/n} test roofs (\res{sens/n-per-city} per city), and scores them with the benchmark. Each metric responds to the error it is meant for. Height error is the only metric that sees a roof placed 1\,m too high (\res{sens/zshift/height}\,m), while F1, orientation and KID stay at their perfect values. Conversely, a flat roof at the true height keeps the height error of a perfect roof (\res{sens/flat/height}\,m) but lowers F1 to \res{sens/flat/f1} and raises the orientation error to \res{sens/flat/orient}$^\circ$. Only F1 sees a horizontal shift (\res{sens/xyshift/f1}), since the orientation distance is translation-invariant; orientation sees a rotation (\res{sens/rot90/orient}$^\circ$) and rounded ridges (\res{sens/smooth/orient}$^\circ$), which F1 notices only weakly (\res{sens/smooth/f1}). KID compares the set of predicted roofs with the set of references, each centered on its median, so it does not see placement, rotation or a roof taken from another building (\res{sens/other/kid-uniform}), which the other metrics penalize, but it reacts to every change of roof shape.

\begin{table}[t]
  \centering
  \footnotesize
  \setlength{\tabcolsep}{3.5pt}
  \resizebox{\columnwidth}{!}{\begin{tabular}{@{}llccccc@{}}
\toprule
 & Defect & Height (m) & F1@25\,cm & Orient.\ ($^\circ$) & KID (FPS) & KID \\
\midrule
 & None (perfect roof) & 0.01 & 0.999 & 0.3 & $-$2 & $-$2 \\
\midrule
Placement & 1\,m too high & \cellcolor{black!10}1.00 & 0.999 & 0.3 & $-$2 & $-$2 \\
 & 25\,cm sideways & 0.01 & 0.992 & 0.3 & $-$2 & $-$2 \\
 & 50\,cm sideways & 0.01 & \cellcolor{black!10}0.818 & 0.3 & $-$2 & $-$2 \\
 & Rotated by $15^\circ$ & 0.01 & \cellcolor{black!10}0.555 & \cellcolor{black!10}4.3 & $-$1 & $-$1 \\
 & Rotated by $90^\circ$ & 0.01 & \cellcolor{black!10}0.258 & \cellcolor{black!10}14.7 & $-$1 & $-$1 \\
\midrule
Shape & Relief $\times$0.75 & 0.01 & \cellcolor{black!10}0.767 & \cellcolor{black!10}4.0 & \cellcolor{black!10}30 & \cellcolor{black!10}31 \\
 & Relief halved & 0.01 & \cellcolor{black!10}0.518 & \cellcolor{black!10}8.5 & \cellcolor{black!10}178 & \cellcolor{black!10}178 \\
 & Flat, at the true height & 0.01 & \cellcolor{black!10}0.328 & \cellcolor{black!10}18.2 & \cellcolor{black!10}1355 & \cellcolor{black!10}1258 \\
 & Upside down & 0.01 & \cellcolor{black!10}0.202 & \cellcolor{black!10}2.6 & \cellcolor{black!10}591 & \cellcolor{black!10}544 \\
 & Ridges rounded & 0.01 & \cellcolor{black!10}0.962 & \cellcolor{black!10}2.7 & \cellcolor{black!10}7 & \cellcolor{black!10}5 \\
 & Ridges rounded, strongly & 0.02 & \cellcolor{black!10}0.906 & \cellcolor{black!10}3.4 & \cellcolor{black!10}41 & \cellcolor{black!10}33 \\
\midrule
Points & 5\,cm noise & 0.01 & 0.999 & \cellcolor{black!10}4.5 & \cellcolor{black!10}30 & \cellcolor{black!10}21 \\
 & 15\,cm noise & 0.01 & \cellcolor{black!10}0.935 & \cellcolor{black!10}13.1 & \cellcolor{black!10}264 & \cellcolor{black!10}128 \\
 & 0.5\,\% floaters & 0.01 & 0.997 & 0.4 & \cellcolor{black!10}707 & \cellcolor{black!10}23 \\
 & 2\,\% floaters & 0.03 & 0.989 & 0.7 & \cellcolor{black!10}1845 & \cellcolor{black!10}123 \\
 & 10\,\% floaters & \cellcolor{black!10}0.14 & \cellcolor{black!10}0.947 & \cellcolor{black!10}2.3 & \cellcolor{black!10}1645 & \cellcolor{black!10}538 \\
 & 25\,\% of the roof missing & \cellcolor{black!10}0.13 & \cellcolor{black!10}0.849 & 0.4 & \cellcolor{black!10}1 & \cellcolor{black!10}12 \\
 & 50\,\% of the roof missing & \cellcolor{black!10}0.18 & \cellcolor{black!10}0.579 & \cellcolor{black!10}1.2 & \cellcolor{black!10}25 & \cellcolor{black!10}65 \\
\midrule
Identity & Another building, same city & \cellcolor{black!10}3.08 & \cellcolor{black!10}0.171 & \cellcolor{black!10}13.9 & $-$2 & $-$2 \\
\bottomrule
\end{tabular}
}
  \caption{Response of each metric to one controlled defect of \res{sens/n} perfect roofs (\res{sens/n-per-city} per city). Height is the mean absolute error, KID is $\times 10^3$ with the uniform input used throughout, KID (FPS) the usual input (\cref{sec:supp:bench:kid}). Floaters replace points by uniform points in the bounding box widened by 2\,m and extended 3\,m upward; rounded ridges replace each height by the mean over its 64 horizontal neighbors; the missing part is one end of the roof along its long axis. Shaded: the metric moved, by more than 5\,cm for height, more than three half-sample standard deviations for KID, and more than 5\,\% of its change from the perfect to the flat roof otherwise.}
  \label{tab:supp:sensitivity}
\end{table}

\paragraph{Choice of $\tau$.}
F1 depends on the sampling as well as on the shape. Two independent draws of 10{,}000 points from the same surface do not coincide at small distances, so a perfect roof scores only \res{tau/ceiling/f1-5} at $\tau = 5$\,cm and \res{tau/ceiling/f1-10} at 10\,cm. The limit fades between 15\,cm (\res{tau/ceiling/f1-15}) and 25\,cm (\res{tau/ceiling/f1-25}), and we use $\tau = 25$\,cm, where it no longer affects F1. The choice does not decide the comparison: the ranking of the methods of \cref{tab:leaderboard} is the same at every threshold from \res{tau/min} to \res{tau/max}\,cm (\cref{fig:supp:tau} shows 15\,cm and above), and the area under the F1 curve from 5 to 50\,cm ranks them in the same order (Kendall's rank correlation with the ranking at 25\,cm: \res{tau/kendall-min} at every threshold, \res{tau/kendall-auc} for the area).

\begin{figure}[t]
  \centering
  \includegraphics[width=\columnwidth]{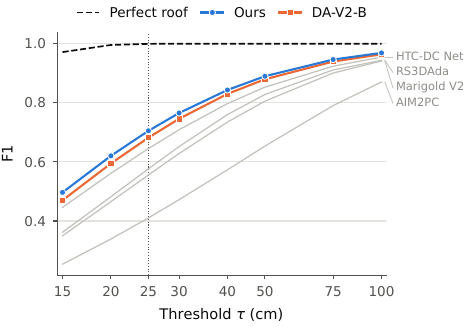}
  \caption{F1 against its threshold for the methods of \cref{tab:leaderboard} and for a perfect roof, a fresh draw of points from the reference mesh. The dotted line marks the benchmark threshold of 25\,cm.}
  \label{fig:supp:tau}
\end{figure}

\paragraph{Height and shape.}
Height and shape are scored separately because their errors are largely independent. Per building, the error of the roof's relief, the mean of its top 10\,\% of heights minus the mean of its bottom 10\,\%, correlates only weakly with the height error (Spearman \res{tau/rho-min}--\res{tau/rho-max} over the methods of \cref{tab:leaderboard}, except AIM2PC, which predicts no height).

\subsection{KID Input}
\label{sec:supp:bench:kid}

KID is usually computed on 1{,}024 farthest-point samples of each cloud, centered on their mean and scaled to the unit sphere by the farthest point. This input over-reacts to stray points: farthest-point sampling picks isolated points first, so almost every floater becomes a set-abstraction center, and a single far point sets the scale and shrinks the roof. In \cref{tab:supp:sensitivity}, replacing 0.5\,\% of a perfect roof's points by floaters raises this KID (FPS) from \res{sens/perfect/kid} to \res{sens/floaters05/kid}, and 2\,\% floaters score \res{sens/floaters2/kid}, more than a flat roof (\res{sens/flat/kid}), although their F1@25\,cm stays at \res{sens/floaters2/f1}.

We therefore draw the 1{,}024 points uniformly at random, center them on their median, and divide every roof by one fixed radius, the median radius of the test references; the encoder, its weights and the kernel are unchanged. Floaters then enter in proportion to their share of the cloud: 2\,\% floaters score \res{sens/floaters2/kid-uniform}, against \res{sens/flat/kid-uniform} for the flat roof, while changes of relief, rounded ridges and point noise still register (\cref{tab:supp:sensitivity}). This KID is used throughout the paper.

\subsection{Aggregation and Leakage}
\label{sec:supp:bench:aggregation}

Per-city means carry 95\,\% confidence intervals from 1{,}000 seeded
bootstrap resamples of the buildings. The headline is the mean over cities
with equal weights, as a mean over buildings would be dominated by Calgary,
Cape Town and Edmonton. Every scored building carries its city, relief class,
number of roof planes, height, area, radius, source GSD, orthophoto type,
registration IoU and confidence, so any subset can be evaluated without
scoring again. A sampled method also varies with its random seed; we report
this sampling noise for our model, and a difference below it is not a result.

The benchmark guards against leakage in three ways. The splits are
region-disjoint with a 48\,m buffer (\cref{sec:benchmark:protocols}); in P2 no
building of the held-out group is used for training or model selection; and
no setting is chosen on the scored test buildings. One source is shared by every method and
cannot be controlled: the pretraining data of image encoders such as DINOv2
may contain aerial images.

\section{Model Details}
\label{sec:supp:model}

This section provides the full architectural specifications, hyperparameters,
and design justifications supporting the method described in
\cref{sec:method,sec:method:encoder,sec:method:denoiser,sec:method:training,sec:method:sampling}.
\method outputs a dense point cloud rather than a watertight, polygonal LoD2
mesh; converting it into a compact CAD model requires downstream plane fitting
and topological surface assembly, which we do not address in this work.

\subsection{Resolutions}
\label{sec:supp:model:resolution}

\Cref{tab:supp:ladder} summarizes the spatial resolution at each stage of
\method across the $32 \times 32$\,m view. Because the point denoiser operates
in continuous 3D space with positional embeddings reaching down to $1.5$\,cm,
the convolutional upsampler only needs to decode image features to a $64^2$
grid ($0.5$\,m cells) rather than full image resolution.
\begin{table}[t]
  \centering
  \footnotesize
  \setlength{\tabcolsep}{4pt}
  \begin{tabular}{@{}lrl@{}}
    \toprule
    Stage & Grid & Cell \\
    \midrule
    Source image & $256^2$ & 12.5\,cm \\
    Encoder input (bilinear) & $448^2$ & 7.1\,cm \\
    ViT-B/14 patches, spatial tokens $\tokens$ & $32^2$ & 1.0\,m \\
    Upsampler output $\mathbf{D}$, $\hmap$, $\occmap$ & $64^2$ & 0.5\,m \\
    Height target & $64^2$ & 0.5\,m \\
    Positional embedding, $xy$ & -- & 55\,m to 3.4\,cm \\
    Positional embedding, relief & -- & 23\,m to 1.5\,cm \\
    Benchmark shape tolerance & -- & 25\,cm \\
    \bottomrule
  \end{tabular}
  \caption{Spatial resolution at each stage of \method, over the 32\,m
    view. For the positional embeddings, the range of wavelengths.}
  \label{tab:supp:ladder}
\end{table}

\subsection{Encoder and Adapter}
\label{sec:supp:model:encoder}

\textbf{Spatial Tokens and Adapter.}
Each input crop is resized to $448 \times 448$\,px, corresponding to $1$\,m per
ViT-B/14 patch on a $32 \times 32$ grid. We extract patch tokens from ViT
layers 3, 7, and 11 and concatenate them with the building mask (average-pooled
to the same $32 \times 32$ grid), yielding a $2{,}305$-channel representation
($3 \times 768 + 1$ mask channel). The adapter maps this tensor to the spatial
tokens $\tokens$ via a BatchNorm layer followed by two $3 \times 3$
convolutional blocks (reducing the width to 384 channels), each equipped with
GroupNorm and SiLU activations.

\textbf{Global Embedding.}
The global conditioning vector is computed by combining pooled spatial tokens
with multi-layer class tokens:
$\gemb = \mathrm{LN}\bigl(W_1\, \mathrm{avgpool}(\tokens) + W_2\,
[\mathrm{CLS}_3; \mathrm{CLS}_7; \mathrm{CLS}_{11}]\bigr)$. Applying LayerNorm
($\mathrm{LN}$) keeps $\gemb$ at unit scale; this normalization is critical for
training stability because $\gemb$ drives every adaLN modulation; an
unnormalized embedding contributed to an early divergence in our runs.

\textbf{Backbone Fine-Tuning.}
During training, the DINOv2 ViT backbone is fine-tuned at $0.1\times$ the base
learning rate with its gradients clipped separately at a maximum norm of $1.0$.
We keep the backbone in evaluation mode throughout training; because DINOv2
contains neither BatchNorm nor dropout layers, this ensures deterministic
feature extraction without freezing the weights.

\subsection{Convolutional Upsampler}
\label{sec:supp:model:head}

\textbf{Architecture and Predictions.}
\Cref{tab:supp:head} details the architecture of the convolutional upsampler.
A pixel-shuffle layer and two $3 \times 3$ convolutional blocks decode the
$1.0$\,m spatial tokens $\tokens$ into $0.5$\,m dense features $\mathbf{D}$.
From $\mathbf{D}$, two parallel $1 \times 1$ convolutions predict the height
map $\hmap$ and the occupancy map $\occmap$. Heights are predicted unbounded in
standardized units, $h_{\mathrm{std}} = (h - \mu_h)/\sigma_h$, using dataset
statistics $\mu_h = 5.55$\,m and $\sigma_h = 3.39$\,m. In the multi-scale
gradient term of \cref{eq:dense}, coarser residuals are computed as
occupancy-weighted averages of finer residuals, and finite differences are
evaluated solely between mutually occupied neighboring cells.

\textbf{Target Construction and Augmentation.}
The ground-truth height of each $0.5$\,m cell is defined as the highest
reference point falling within that cell. Because we rasterize this target on
the fly from the transformed 3D point cloud for every training sample, the
height map remains strictly registered with the image under arbitrary
continuous rotations and crop jitter, without requiring pre-computed rasters.
By contrast, the raster-based baselines in \cref{tab:leaderboard} rely on
pre-rendered unrotated target grids, restricting their geometric augmentation
to the eight discrete dihedral transforms of a square (\cref{tab:supp:dav2head}).
Note that taking the maximum height over a sloped cell yields a value slightly
higher than the true plane height at the cell center. While this constant
offset does not alter the slope of planar facets, reading the datum of
\cref{eq:datum} from $\hmap$ can introduce a minor upward shift on pitched
roofs.

\begin{table}[t]
  \centering
  \footnotesize
  \setlength{\tabcolsep}{3pt}
  \begin{tabular}{@{}llrr@{}}
    \toprule
    Step & Operation & Output & Cell \\
    \midrule
    In & Spatial tokens $\tokens$ & $384 \times 32^2$ & 1.0\,m \\
    1 & Conv $3\times3$, $384 \to 768$ & $768 \times 32^2$ & 1.0\,m \\
    2 & Pixel shuffle ($\times 2$), GN, SiLU & $192 \times 64^2$ & 0.5\,m \\
    3 & $2\times$[conv $3\times3$, GN, SiLU] $\to \mathbf{D}$ & $192 \times 64^2$ & 0.5\,m \\
    4a & Conv $1\times1$ $\to$ height $\hmap$ & $1 \times 64^2$ & 0.5\,m \\
    4b & Conv $1\times1$ $\to$ occupancy $\occmap$ & $1 \times 64^2$ & 0.5\,m \\
    \bottomrule
  \end{tabular}
  \caption{Layers of the convolutional upsampler and its two $1 \times 1$
    prediction layers. GN: GroupNorm.}
  \label{tab:supp:head}
\end{table}

\begin{table}[t]
  \centering
  \footnotesize
  \setlength{\tabcolsep}{3pt}
  \resizebox{\columnwidth}{!}{%
  \begin{tabular}{@{}lll@{}}
    \toprule
    & Depth Anything V2 (DPT) & \method upsampler \\
    \midrule
    Encoder grid & $37^2$ at 518\,px, 0.86\,m & $32^2$ at 448\,px, 1.0\,m \\
    Decoder & 4 layers, 4 scales, fusion & 1 level, 1 pixel shuffle \\
    Output cell & 12.5\,cm ($256^2$) & 0.5\,m ($64^2$) \\
    Mask & At the patch embedding & Pooled, after the ViT \\
    Target & Rendered mesh, 12.5\,cm & Highest point per cell \\
    Rotation augmentation & 8 dihedral transforms & Any angle \\
    \bottomrule
  \end{tabular}}
  \caption{The convolutional upsampler against the DPT head of the Depth
    Anything V2 baseline.}
  \label{tab:supp:dav2head}
\end{table}

\subsection{Point Denoiser}
\label{sec:supp:model:denoiser}

\textbf{Coordinate and Feature Embeddings.}
The positional embedding in \cref{eq:token} encodes each of the three spatial
axes using 16 log-spaced wavelengths ranging from $16$ to $0.01$ standardized
units. Applying sine and cosine functions yields a 96-dimensional vector
($3 \times 32$), which a linear layer projects to 384 channels. To perform the
2D feature lookups into $\tokens$ and $\mathbf{D}$, the standardized horizontal
coordinates $xy$ are rescaled by $\sxy / s$ (where $s$ is the frame scale from
\cref{eq:frame}) to map them into the image's $[-1, 1]$ normalized coordinate
frame. Dedicated MLPs then project the bilinearly sampled features from
$\tokens$ and $\mathbf{D}$ to 384 channels.

\textbf{Transformer Backbone and Initialization.}
For cross-attention, the image context consists of the spatial tokens $\tokens$
augmented with a 2D sine-cosine positional embedding and flattened into a
sequence of $1{,}024$ tokens. Within each Point-DiT block, self-attention is
computed densely across all $\npts$ points using fused attention kernels, and
the feedforward MLP uses a hidden dimension of $1{,}536$. Drop-path
regularization increases linearly with depth from $0$ to $0.1$. All adaLN
modulation layers and the final output projection are zero-initialized so that
every transformer block acts as an identity mapping at the start of training;
an earlier run without it diverged.
Finally, the auxiliary surface-normal prediction head (LayerNorm, SiLU, a
linear projection to 3 channels with bias initialized toward $+z$, and
$\ell_2$ normalization) is evaluated exclusively during training to compute
the normal loss.

\subsection{Diffusion Schedule and Loss Details}
\label{sec:supp:model:diffusion}

\textbf{Coordinate Normalization.}
The normalization constants in \cref{eq:relief} are $\sxy = 3.43$\,m (horizontal
coordinates are scaled without centering), $\mur = 1.10$\,m, and
$\sr = 1.45$\,m. Both the elevation datum and the dense height map are
standardized using $\mu_h = 5.55$\,m and $\sigma_h = 3.39$\,m.

\textbf{Noise Schedule.}
We use a linear variance schedule ranging from $\beta_1 = 10^{-5}$ to
$\beta_T = 8 \cdot 10^{-3}$ over $T = 1000$ diffusion steps, rescaled to enforce
a zero terminal signal-to-noise ratio (SNR). Enforcing zero terminal SNR is
essential: without it, the most corrupted state $\mathbf{x}_T$ retains a faint
residual of $\mathbf{x}_0$, allowing the network to infer building height from
residual noise rather than from the input image. Consequently, inference uses
trailing timestep spacing so that generation begins strictly from the terminal
noise level at $t = T - 1$.

\textbf{Plane Loss Stability.}
To compute the planar consistency loss in \cref{eq:loss}, we fit a plane
$z = ax + by + c$ at 2{,}048 sampled points, each to its 16 nearest neighbors, via ordinary least
squares rather than Principal Component Analysis (PCA), as the backward pass
through an eigendecomposition becomes numerically unstable on flat patches.

\textbf{Classifier-Free Guidance Dropout.}
To enable classifier-free guidance (CFG), we drop all image conditioning
simultaneously with probability $0.1$ per training sample. Specifically, the
global embedding $\gemb$, the spatial tokens $\tokens$ (affecting both
cross-attention and the per-point lookup in \cref{eq:token}), and the
per-point features sampled from $\mathbf{D}$ are replaced by learned null
embeddings. Because the building mask only enters the network through these
representations, an unconditioned sample receives neither image nor mask
information. We implement this replacement as an arithmetic blend,
$(1 - m)\,c + m\,c_{\varnothing}$ with $m \in \{0, 1\}$, rather than array
indexing, ensuring that the learned null embeddings receive valid gradients at every training step.

\subsection{Sampling}
\label{sec:supp:model:sampling}

At inference, the vertical datum $\basehat$ (\cref{eq:datum}) is estimated
across all $\npts$ generated points. Because it anchors the whole cloud, a
global bias in $\hmap$ shifts the entire reconstructed roof vertically even
when its relief is predicted accurately. We sample point clouds using 100
deterministic DDIM steps ($\eta = 0$) with trailing timestep spacing
($t = 999, 989, \ldots, 9$). Note that the activation threshold $t_c$ in
\cref{eq:hc} denotes a diffusion noise level rather than a sampling step index.
At each denoising step, the conditional and unconditional branches are
evaluated together in a single concatenated batch, and their predicted
velocities are combined across all three spatial coordinates using a uniform
guidance weight $w = 1.5$:
$\hat{\mathbf{v}} = \hat{\mathbf{v}}_{\varnothing} + w\,(\hat{\mathbf{v}}_c
- \hat{\mathbf{v}}_{\varnothing})$.

\subsection{Training Setup}
\label{sec:supp:model:training}

\Cref{tab:supp:train} summarizes our training hyperparameters and data
filtering criteria. Two practical design choices merit emphasis. First, the
photometric augmentation strength was calibrated so that a single random
augmentation perturbs the DINOv2 image embedding by roughly the same magnitude
as shifting between different cities in the dataset. Second, filtering out
buildings taller than $30$\,m keeps rare high-rise towers and spires, whose
elevations fall far into the tail of the relief distribution, out of
training.

\paragraph{Effective loss weights.}
$\mathcal{L}_{\mathrm{plane}}$ and $\mathcal{L}_{\mathrm{hc}}$ use only the samples whose diffusion step
lies below their threshold ($t < 150$ and $t < t_c = 200$; $\mathcal{L}_{\mathrm{hc}}$ also skips samples
whose conditioning was dropped) and average over those within each GPU's batch, so a batch without such
a sample contributes nothing. With steps drawn uniformly from $T = 1000$, a sample is used with
probability $p$ ($p_{\mathrm{plane}} = 0.15$, $p_{\mathrm{hc}} = 0.9 \times 0.2 = 0.18$), and with $b$
samples per GPU the loss is active on a fraction $1 - (1 - p)^b$ of the GPU batches. As gradients are
averaged over GPUs, its weight in expectation is
\begin{equation}
  \lambda_{\mathrm{eff}} = \lambda \bigl[ 1 - (1 - p)^{b} \bigr],
  \label{eq:supp:effweight}
\end{equation}
which for the final model ($b = 2$, $\lambda_p = \lambda_c = 1$) is 0.28 for $\mathcal{L}_{\mathrm{plane}}$
and 0.33 for $\mathcal{L}_{\mathrm{hc}}$. The same $\lambda$ weighs more at a larger per-GPU batch: 0.73
and 0.80 for the ablation models of \cref{sec:supp:model:ablation} ($b = 8$), and 0.48 for
$\mathcal{L}_{\mathrm{plane}}$ in the model without $\mathcal{L}_{\mathrm{hc}}$ of
\cref{tab:ablations}b ($b = 4$). The weights we state therefore hold for the per-GPU batch they were
trained with.

\begin{table}[t]
  \centering
  \footnotesize
  \setlength{\tabcolsep}{3pt}
  \begin{tabular}{@{}lp{0.62\columnwidth}@{}}
    \toprule
    Data & \numcities cities; footprint radius $\leq 14$\,m, pair confidence $\geq 0.8$ (\cref{eq:supp:confidence}), height $\leq 30$\,m \\
    City repeats & 1 (Calgary, Edmonton), 3 (Montr\'eal), 4 (Wellington), 2 (others) \\
    Geometric aug. & Rotation uniform in $[0, 360^\circ)$, crop jitter $\sigma = 1$\,m; the same transform for image, mask, points and normals \\
    Photometric aug. & Strength 1.5, $p = 0.9$: brightness, contrast, saturation, hue, gamma, channel gain, noise, blur and sharpening; RGB only \\
    Optimizer & AdamW, $\beta = (0.9, 0.999)$, weight decay $10^{-4}$ \\
    Learning rate & $10^{-4}$ (encoder $10^{-5}$), 6k warmup steps, cosine to $10^{-6}$ \\
    Clipping & Norm 1.0, separately for the encoder and the rest \\
    Update guard & Skip non-finite gradients and those $> 20\times$ the median of the last 200 \\
    Precision & bf16 autocast \\
    Batch & $2 \times 16$ GPUs (4 nodes $\times$ 4 NVIDIA L40S) $= 32$, no accumulation; effective weights of $\mathcal{L}_{\mathrm{plane}}$ and $\mathcal{L}_{\mathrm{hc}}$ by \cref{eq:supp:effweight} \\
    Steps & 250k; final checkpoint \\
    \bottomrule
  \end{tabular}
  \caption{Training setup of \method.}
  \label{tab:supp:train}
\end{table}

\subsection{Ablation Models}
\label{sec:supp:model:ablation}

To keep computational costs manageable, the component ablation in
\cref{tab:ablations}a uses a scaled-down Point-DiT backbone (depth 8, width 256,
and 4 attention heads) trained for 60k steps with a 1k-step linear warmup and
cosine learning rate decay, while maintaining the full batch size of 32 and all
other settings from \cref{tab:supp:train}. Every model variant is trained from
scratch on the full multi-city training split and evaluated using the exact
sampling protocol of \cref{tab:leaderboard} (100 DDIM steps, guidance scale
$1.5$, random seed $0$, and height-map datum alignment via \cref{eq:datum}
whenever the upsampler is present).

Starting from the base configuration (which already includes the surface-normal
loss $\mathcal{L}_{\mathrm{normal}}$), each subsequent row in
\cref{tab:ablations}a introduces a single modification over the preceding row:
\begin{enumerate}
  \item Adding the convolutional upsampler to predict $\mathbf{D}$, $\hmap$,
    and $\occmap$, supervised by the dense loss (\cref{eq:dense}) with a
    single-scale gradient term ($\lambda_g = 0.5$);
  \item Scaling the image encoder from ViT-S/14 to ViT-B/14;
  \item Expanding the gradient loss term in \cref{eq:dense} to four spatial
    scales with weight $\lambda_g = 2$;
  \item Enabling the local plane-fitting loss $\mathcal{L}_{\mathrm{plane}}$;
  \item Incorporating the height-consistency loss $\mathcal{L}_{\mathrm{hc}}$.
\end{enumerate}

\Cref{tab:ablations}b compares full-scale models (\cref{tab:supp:train},
250k steps). The second row is trained with the recipe of \method but without
the height-consistency loss and the spread term of \cref{eq:dense}
($\lambda_c = \lambda_s = 0$), and is placed by its own height map with
\cref{eq:datum}, as \method is. The first row reads out \method's height map
$\hmap$ and lifts it to points with the rule of the height regressors
(\cref{sec:supp:exp:baselines}).

\section{Experiment Details}
\label{sec:supp:exp}

\subsection{Height Regressors}
\label{sec:supp:exp:baselines}

\paragraph{Target isolation and supervision.}
All four monocular height regressors are trained on the exact filtered building
split of \method using top-down height rasters rendered from the reference roof
meshes at the native $12.5$\,cm image resolution. Because standard RGB-only
regressors have no explicit prompt indicating which building in a crop to
reconstruct, we design the supervision to isolate the target structure: each
ground-truth raster contains only the target roof and a surrounding $2$\,m
collar of ground pixels set to height zero, while all other pixels (including
neighboring buildings) are masked out of the training loss. Combined with
mask-centered cropping, this supervision teaches each regressor both which
building to reconstruct and where the local ground datum lies.

\paragraph{Input parity and model-specific fine-tuning.}
To ensure a fair comparison, we preserve each baseline's native architecture,
pretrained initialization, and training objective, adapting only the training
data and the post-processing rule used to lift 2D height maps into 3D point
clouds (\cref{tab:supp:baselines}). While HTC-DC Net, RS3DAda, and Marigold V2
operate on RGB images as originally published, we additionally equip the
strongest regressor, Depth Anything V2-B, with the building mask so that it
receives the exact same input modalities as \method:
\begin{itemize}
  \item \textbf{Depth Anything V2-B:} To inject the building mask without
    perturbing pretrained features at initialization, we add a parallel
    single-channel convolution (matching the kernel size and stride of the RGB
    patch embedding) initialized to zero. The model is fine-tuned from its
    official metric-depth checkpoint across the full training set using its
    native $\ell_1$ and gradient-matching losses on height above ground.
  \item \textbf{HTC-DC Net:} We train and fine-tune the model on the full
    training set following its published protocol and select the checkpoint
    with the lowest validation RMSE. We applied minor compatibility fixes to the
    public codebase (resolving a backbone check, a syntax error, and a loss
    $\mathrm{NaN}$ under modern PyTorch) that leave the architecture and training
    objective completely unchanged.
  \item \textbf{RS3DAda:} Starting from the authors' released synthetic-to-real
    checkpoint (DINOv2 ViT-L with a DPT head), we fine-tune the network using
    its native optimizer and loss on the same training targets and iteration
    budget as Depth Anything V2-B, selecting the best validation checkpoint.
  \item \textbf{Marigold V2:} Following its two-stage protocol, we adapt the
    diffusion transformer backbone (Qwen-Image-Edit with 4-bit QLoRA) to
    regress height above ground in a single deterministic step: Stage 1
    fine-tunes the transformer with the VAE frozen, and Stage 2 jointly
    fine-tunes the VAE decoder. We report results from the best Stage 2
    validation checkpoint.
\end{itemize}

\begin{table}[t]
  \centering
  \tighttable
  \footnotesize
  \setlength{\tabcolsep}{3pt}
  \begin{tabular}{@{}lll@{}}
    \toprule
    Method & Input & Output to points \\
    \midrule
    HTC-DC Net & RGB & Lifting rule \\
    Depth Anything V2-B & RGB + mask$^\ast$ & Lifting rule \\
    RS3DAda & RGB & Lifting rule \\
    Marigold V2 & RGB & Lifting rule \\
    AIM2PC & RGB + mask + edges & Placed at the mask centroid \\
    \method & RGB + mask & Its own points \\
    \bottomrule
  \end{tabular}
  \caption{Inputs of each method and how its output becomes the 10{,}000
    points that are scored. $^\ast$Zero-initialized extra channel of the patch
    embedding. Every method sees the same crop, centered on the mask.}
  \label{tab:supp:baselines}
\end{table}

\paragraph{Lifting height maps to 3D point clouds.}
Because 2D regressors output dense height predictions over the entire image crop
(including background ground and adjacent structures), evaluating them on 3D
roof reconstruction requires extracting $10{,}000$ target points. We apply a
single, uniform lifting rule across all four regressors that relies strictly on
test-time inputs and the model's own predictions: a mask-aware bilinear sampler
draws $10{,}000$ points within the SAM2 building mask at locations where the
predicted height is at least $1$\,m above ground. As shown in
\cref{tab:supp:lift}, this $1$\,m height threshold actively benefits the
baselines. Sampling across the entire SAM2 mask without height filtering causes
background ground pixels along soft mask boundaries to be lifted as roof
points, degrading Depth Anything V2-B's F1@25\,cm from \res{lift/fg/f1} to
\res{lift/mask/f1} while worsening height MAE, orientation error, and KID.
The lifting itself is not the source of the regressors' orientation error: the
reference height raster pushed through the same rule scores
\res{lift/gt/height}\,m, F1@25\,cm \res{lift/gt/f1} and
\res{lift/gt/orient}$^\circ$ (\cref{tab:supp:lift}, oracle), so the orientation
gap of the raster rows in \cref{tab:leaderboard} comes from their predicted
surfaces, not from the conversion to points.

\begin{table}[t]
  \centering
  \tighttable
  \resizebox{\columnwidth}{!}{\begin{tabular}{lcccc}
\toprule
Lifting rule & Height MAE (m) $\downarrow$ & F1@25\,cm $\uparrow$ & Orient. ($^\circ$) $\downarrow$ & KID $\downarrow$ \\
\midrule
Mask and own height $\geq 1$\,m (used) & 0.64 & 0.682 & 5.0 & 225.3 \\
Mask only & 0.85 & 0.458 & 6.0 & 380.0 \\
\midrule
Reference height map, same rule (oracle) & 0.06 & 0.981 & 0.5 & 1.7 \\
\bottomrule
\end{tabular}
}
  \caption{Turning a height map into points: the Depth Anything V2-B
    checkpoint of \cref{tab:leaderboard} on the P1 test roofs,
    sampled inside the SAM2 mask where it predicts at least 1\,m above ground,
    as for every regressor of \cref{tab:leaderboard}, or inside the mask
    only. Oracle: the reference height raster lifted with the rule used.}
  \label{tab:supp:lift}
\end{table}

\subsection{Point Diffusion: AIM2PC}
\label{sec:supp:exp:aim2pc}

\paragraph{Architecture and training adaptations.}
We retrain AIM2PC while keeping its core generative
pipeline intact: its point-voxel denoiser, frozen image encoder, multi-modal
inputs (RGB, building mask, and edge map), and $1{,}000$-step DDPM sampler. To
give AIM2PC the strongest possible footing on our benchmark, we introduce two
targeted adaptations: we train it on the exact multi-city data mixture of
\method, and we replace its approximated perspective camera with the exact
orthographic projection of the aerial orthophotos, centered on the SAM2 mask.

\paragraph{World-frame placement and metric fairness.}
Unlike \method, AIM2PC denoises a canonical, zero-mean roof point cloud and
therefore predicts neither horizontal translation nor absolute building
elevation above the ground. For evaluation in \cref{tab:leaderboard}, we place
each generated point cloud in the world frame using only test-time information
by aligning its horizontal center with the input SAM2 mask centroid and resting
its lowest points on the ground plane ($z = 0$). Neither our shape metrics nor
our reporting choices penalize AIM2PC for this canonical representation:
\begin{itemize}
  \item \textbf{Insensitivity to placement:} Replacing the test-time
    mask centroid with an oracle that snaps the generated cloud to the
    ground-truth 3D roof centroid shifts F1@25\,cm only marginally (from
    \res{aimplace/mask/f1} to \res{aimplace/gtc/f1}) and leaves orientation
    error unchanged at \res{aimplace/mask/orient}$^\circ$, as F1 optimizes over
    vertical shifts while both orientation error and KID are translation-invariant.
  \item \textbf{Omission of Height MAE:} Because AIM2PC models only the roof
    shell without predicting wall height, resting its lowest points on the
    ground yields a height MAE of \res{aimplace/mask/height}\,m that merely
    measures the missing wall elevation rather than roof reconstruction error.
    We therefore omit Height MAE for AIM2PC in \cref{tab:leaderboard}.
\end{itemize}
\subsection{Per-City Results}
\label{sec:supp:exp:percity}

\Cref{tab:supp:percity} breaks down the P1 evaluation metrics by city. The
relative difficulty of each city is consistent across all evaluated methods:
Calgary and Edmonton yield the best scores overall, whereas Wellington,
M\"unster, and Bonn prove the most challenging. Note that the test splits for
Calgary and Montr\'eal span only two and three geographic regions,
respectively, so their city-level averages reflect a smaller sample of
neighborhoods.

\begin{table*}[t]
  \centering
  \small
  \begin{tabular}{lrccccccccc}
\toprule
 &  & \multicolumn{3}{c}{F1@25\,cm $\uparrow$} & \multicolumn{3}{c}{Orient. ($^\circ$) $\downarrow$} & \multicolumn{3}{c}{Height MAE (m) $\downarrow$} \\
\cmidrule(lr){3-5} \cmidrule(lr){6-8} \cmidrule(lr){9-11}
City & $n$ & \method & DAv2-B & HTC-DC & \method & DAv2-B & HTC-DC & \method & DAv2-B & HTC-DC \\
\midrule
Calgary & 1{,}380 & \textbf{0.912} & 0.895 & 0.875 & \textbf{1.88} & 3.55 & 3.86 & 0.38 & \textbf{0.35} & 0.41 \\
Cape Town & 591 & \textbf{0.800} & 0.796 & 0.757 & \textbf{2.93} & 4.16 & 4.98 & \textbf{0.36} & \textbf{0.36} & 0.38 \\
Edmonton & 672 & \textbf{0.882} & 0.865 & 0.850 & \textbf{3.01} & 4.48 & 4.67 & \textbf{0.29} & 0.33 & 0.32 \\
Montr\'eal & 585 & \textbf{0.767} & 0.727 & 0.718 & \textbf{2.36} & 4.84 & 3.82 & \textbf{0.77} & 0.83 & 0.90 \\
Dortmund & 618 & \textbf{0.679} & 0.658 & 0.609 & \textbf{3.15} & 4.88 & 4.90 & \textbf{0.57} & \textbf{0.57} & 0.59 \\
Cologne & 457 & \textbf{0.691} & 0.676 & 0.627 & \textbf{3.38} & 5.14 & 5.03 & 0.61 & \textbf{0.57} & 0.59 \\
Basel & 768 & \textbf{0.642} & 0.607 & 0.561 & \textbf{3.09} & 5.17 & 5.35 & 0.82 & \textbf{0.78} & 0.85 \\
D\"usseldorf & 531 & \textbf{0.650} & 0.608 & 0.574 & \textbf{4.13} & 5.41 & 5.26 & \textbf{0.82} & 0.84 & 0.88 \\
M\"unster & 629 & \textbf{0.623} & 0.592 & 0.548 & \textbf{3.91} & 5.33 & 5.38 & 0.70 & \textbf{0.64} & 0.70 \\
Zurich & 833 & \textbf{0.665} & 0.634 & 0.599 & \textbf{3.37} & 5.83 & 5.27 & 0.99 & \textbf{0.93} & 1.05 \\
Wellington & 804 & 0.537 & \textbf{0.551} & 0.495 & \textbf{4.48} & 5.93 & 6.30 & 0.95 & \textbf{0.89} & 1.10 \\
Bonn & 472 & \textbf{0.614} & 0.576 & 0.529 & \textbf{4.09} & 5.84 & 5.75 & 0.70 & \textbf{0.62} & 0.72 \\
\bottomrule
\end{tabular}

  \caption{P1 results per city on the test roofs with relief, for \method
    and the two raster baselines. Best per city and
    metric in bold, compared at the printed precision.}
  \label{tab:supp:percity}
\end{table*}

\subsection{Sampling Steps, Inference Cost and Seeds}
\label{sec:supp:exp:cost}

\paragraph{Sampling steps vs.\ reconstruction quality.}
\Cref{fig:supp:steps} evaluates the accuracy of \method as a function of DDIM
sampling steps, alongside the latency measurements in \cref{tab:supp:cost}.
Halving the sampling schedule from our default 100 steps to 50 steps keeps
every metric within the 95\% confidence intervals (F1@25\,cm:
\res{steps/50/f1} vs.\ \res{steps/100/f1}; orientation error:
\res{steps/50/orient}$^\circ$ vs.\ \res{steps/100/orient}$^\circ$; height MAE:
\res{steps/50/height}\,m vs.\ \res{steps/100/height}\,m; KID:
\res{steps/50/kid} vs.\ \res{steps/100/kid}) while cutting inference time in
half (\res{steps/50/time}\,s vs.\ \res{steps/100/time}\,s per building). At 25
steps, accuracy degrades only marginally, and \method still surpasses both 2D
regressors in F1, orientation error, and KID. Reducing the schedule to 10
steps, however, noticeably degrades all metrics (F1: \res{steps/10/f1}, KID:
\res{steps/10/kid}), causing \method to fall below Depth Anything V2-B in F1
and behind both regressors in height MAE.

\paragraph{Computational cost.}
As detailed in \cref{tab:supp:cost}, iterative 3D point denoising is inherently
more compute-intensive than single-pass 2D height regression: \method requires
\res{steps/100/time}\,s per building at 100 steps (and \res{steps/10/time}\,s
at 10 steps), compared to \res{steps/dav2/time}--\res{steps/htcdc/time}\,s for
the feed-forward regressors. Its peak GPU memory, \res{steps/100/mem}\,GB, is
independent of the step count and modestly above that of the regressors
(\res{steps/htcdc/mem}--\res{steps/dav2/mem}\,GB), and it uses
\res{steps/100/params}\,M parameters compared to
\res{steps/dav2/params}\,M and \res{steps/htcdc/params}\,M. Even at 50 steps,
which keep the accuracy (\res{steps/50/time}\,s per building), diffusion
sampling remains a bottleneck for city-scale mapping.

\begin{figure}[t]
  \centering
  \includegraphics[width=\columnwidth]{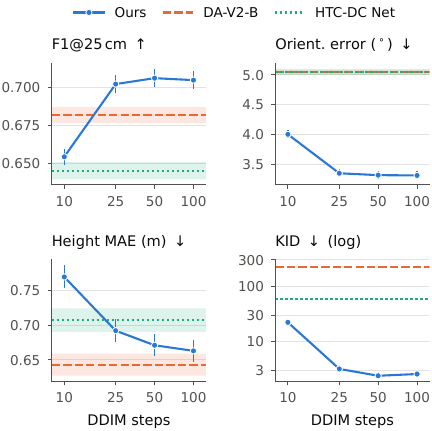}
  \caption{Accuracy of \method on the P1 test roofs against the number of
    DDIM steps (100 throughout the paper), with the two raster regressors of
    \cref{tab:supp:cost} as horizontal lines; the two coincide in
    orientation error. Bars and bands: 95\% confidence intervals. KID on a
    logarithmic axis.}
  \label{fig:supp:steps}
\end{figure}

\begin{table}[t]
  \centering
  \tighttable
  \resizebox{\columnwidth}{!}{\begin{tabular}{lcccc}
\toprule
Method & Steps & Time (s) $\downarrow$ & Memory (GB) $\downarrow$ & Params (M) \\
\midrule
\method & 10 & 0.50 & 1.26 & 161 \\
 & 25 & 1.25 & 1.26 & 161 \\
 & 50 & 2.50 & 1.26 & 161 \\
 & 100 & 5.02 & 1.26 & 161 \\
\midrule
Depth Anything V2-B & -- & 0.008 & 0.81 & 98 \\
HTC-DC Net & -- & 0.018 & 0.63 & 121 \\
\bottomrule
\end{tabular}
}
  \caption{Inference cost on one \res{steps/gpu} at batch size 1: time per
    building, peak GPU memory and parameters. Times are measured after
    warm-up with the inputs already on the GPU; for the regressors they
    include the conversion of the height field to 10{,}000 points, and for
    \method both passes of classifier-free guidance and the datum of
    \cref{eq:datum}.}
  \label{tab:supp:cost}
\end{table}

\paragraph{Variance across random seeds.}
\Cref{tab:supp:seeds} evaluates the stochastic variance of \method across five
random seeds on the first \res{seeds/per-city} relief test buildings of each
city (\res{seeds/n} buildings in total, excluding tuning buildings). Across the
five seeds, the standard deviation is only \res{seeds/std/height}\,m in height
MAE, \res{seeds/std/f1} in F1, and \res{seeds/std/orient}$^\circ$ in
orientation error. The five samples of a building are not identical, however:
choosing the best of the five per building and per metric would lower height MAE
to \res{seeds/oracle/height}\,m and orientation error to
\res{seeds/oracle/orient}$^\circ$ and raise F1 to \res{seeds/oracle/f1}, so the
small standard deviation reflects averaging over \res{seeds/n} buildings rather
than a sampler that always returns the same roof. Because the run-to-run
variation of these averages is far smaller than the
performance gaps between methods in \cref{tab:leaderboard}, a single seed (seed
0) reliably represents model performance.

\begin{table}[t]
  \centering
  \tighttable
  \footnotesize
  \begin{tabular}{lccc}
\toprule
 & Height MAE (m) $\downarrow$ & F1@25\,cm $\uparrow$ & Orient. ($^\circ$) $\downarrow$ \\
\midrule
Seed 0 (reported) & 0.66 & 0.709 & 3.35 \\
Seed 1000 & 0.66 & 0.709 & 3.36 \\
Seed 2000 & 0.66 & 0.708 & 3.36 \\
Seed 3000 & 0.66 & 0.710 & 3.34 \\
Seed 4000 & 0.66 & 0.709 & 3.36 \\
\midrule
Mean over seeds & 0.66 & 0.709 & 3.35 \\
Std over seeds & 0.001 & 0.0006 & 0.009 \\
\midrule
Oracle: best of 5 & 0.62 & 0.735 & 2.92 \\
\bottomrule
\end{tabular}

  \caption{\method sampled with five seeds on \res{seeds/n} test buildings
    (the first \res{seeds/per-city} with relief per city, tuning buildings
    excluded). Seed 0 is the sample reported throughout; the values differ
    from \cref{tab:leaderboard} because they cover a subset. Oracle: per
    building and per metric, the best of the five seeds.}
  \label{tab:supp:seeds}
\end{table}
\subsection{Generative Capacity}
\label{sec:supp:exp:generative}
\Cref{sec:exp:generative} tests whether \method, as a generative model, can be extended beyond prediction from the image. This section details the fine-tune, the sampling from known points and the full results.

\paragraph{Fine-tune.}
We fine-tune the final \method checkpoint for 35k steps in total at learning rate $3\times10^{-5}$; the model used here is the result of the last 15k steps, in which the image is replaced by uniform gray in 25\,\% of the samples, 15--60\,\% of the building is occluded in 20\,\%, image-free samples also replace the upsampler's point features by their learned null, and the whole condition is dropped in 20\,\% of the samples instead of 10\,\%.

\paragraph{Known points and sampling.}
The known points are a fresh sample of the reference roof mesh, drawn independently of the point cloud used for scoring and perturbed with Gaussian noise of 10\,cm standard deviation. They enter at sampling time only. At diffusion times $t \le 500$ (of 1{,}000), the predicted clean sample is moved vertically toward them, by the median height residual between the known points and their horizontally nearest generated points, and locally by these residuals weighted with a Gaussian of 1\,m radius; both corrections use weight 0.5. We sample with 200 stochastic DDIM steps ($\eta = 1$) and guidance scale 1.5. The mask is the footprint or the convex hull of the points widened by 0.5\,m; without a mask, no condition is given and the points alone guide the sampling. Each of 360 test buildings (30 per city) is sampled four times; \cref{fig:generative} shows the best of the four by F1@25\,cm, and \cref{fig:supp:genpoints_samples} all four for six buildings chosen without regard to their scores.

\paragraph{Results.}
\Cref{tab:supp:genpoints} lists every metric. For every mask, more points raise F1@25\,cm and lower the orientation error, the height error and the spread. The outline of the points serves as well as the footprint (F1@25\,cm \res{genpoints_full/outline-32/f1} vs.\ \res{genpoints_full/footprint-32/f1} with 32 points, \res{genpoints_full/outline-128/f1} vs.\ \res{genpoints_full/footprint-128/f1} with 128), so the known points need no footprint. Without a mask, the extent of the roof is open: F1@25\,cm drops to \res{genpoints_full/none-32/f1} and \res{genpoints_full/none-128/f1}, and the spread grows to \res{genpoints_full/none-32/spread} and \res{genpoints_full/none-128/spread}\,m. Accuracy concentrates near the known points: with the outline of 32 points, F1@25\,cm is \res{genpoints_full/outline-32/f1-near} within 2\,m of a known point and \res{genpoints_full/outline-32/f1-far} farther away, where the samples are plausible roofs but not the reference one and differ more from each other (spread \res{genpoints_full/outline-32/spread-near} vs.\ \res{genpoints_full/outline-32/spread-far}\,m). Although the known points carry 10\,cm of noise, the generated surfaces are planar to \res{genpoints_full/outline-32/planarity}\,cm (references: \res{genpoints_full/reference/planarity}\,cm), the property a denoising use would rely on.

\paragraph{Limitations.}
From points alone, the orientation error (\res{genpoints_full/outline-128/orient}$^\circ$ with the outline of 128 points) stays above that of \method with the image (\res{leaderboard/ours/orient}$^\circ$, \cref{tab:leaderboard}). The samples are flat less often than the references (flat share \res{genpoints_full/outline-32/flat} vs.\ \res{genpoints_full/reference/flat}) and have a higher median relief (\res{genpoints_full/outline-32/relief} vs.\ \res{genpoints_full/reference/relief}\,m), so the fine-tuned model favors pitched roofs. The known points are resampled from the reference mesh rather than measured by a sensor. We read these results as first evidence that the model can be extended to such tasks, not as a method for roof completion or denoising.

\begin{table*}[t]
  \centering
  \small
  \tighttable
  \begin{tabular}{llccccccccccc}
\toprule
 & & \multicolumn{3}{c}{F1@25\,cm} & & & \multicolumn{3}{c}{Spread (m)} & & & \\
\cmidrule(lr){3-5}\cmidrule(lr){8-10}
Mask & Points & all & near & far & Or.\,($^\circ$) & Height (m) & all & near & far & Relief (m) & Flat & Plan.\,(cm) \\
\midrule
Footprint & 32 & 0.591 & 0.621 & 0.244 & 7.1 & 0.23 & 0.27 & 0.23 & 0.58 & 3.62 & 0.07 & 0.6 \\
 & 128 & 0.808 & 0.811 & 0.117 & 4.8 & 0.10 & 0.17 & 0.17 & 0.82 & 3.32 & 0.10 & 0.5 \\
\addlinespace
Outline of the points & 32 & 0.581 & 0.608 & 0.167 & 7.0 & 0.23 & 0.24 & 0.22 & 0.51 & 3.35 & 0.08 & 0.5 \\
 & 128 & 0.820 & 0.822 & 0.086 & 4.6 & 0.10 & 0.17 & 0.17 & 0.81 & 3.42 & 0.10 & 0.5 \\
\addlinespace
None & 32 & 0.380 & 0.428 & 0.095 & 8.6 & 0.31 & 0.71 & 0.52 & 1.50 & 3.49 & 0.05 & 0.5 \\
 & 128 & 0.532 & 0.556 & 0.029 & 6.3 & 0.16 & 0.59 & 0.47 & 2.00 & 3.37 & 0.06 & 0.5 \\
\bottomrule
\end{tabular}

  \caption{\method without the image (fine-tuned, \cref{sec:supp:exp:generative}), from 32 or 128 known roof points, by mask. 360 test buildings, four samples each, macro over cities. Near / far: within 2\,m of a known point / farther from every known point. With 128 points, few buildings have a far region: F1 far averages \res{genpoints_full/outline-128/nfar-f1} buildings, and spread far \res{genpoints_full/footprint-128/nfar-spread}, \res{genpoints_full/outline-128/nfar-spread} and \res{genpoints_full/none-128/nfar-spread} (footprint, outline, none). Height: median vertical error of the reference points to the horizontally nearest generated point. Spread: mean nearest-neighbor distance between two samples of a building. Relief and flat: median roof relief and share of flat roofs over all samples. Plan.: planarity, the median smallest principal deviation of 16-point neighborhoods.}
  \label{tab:supp:genpoints}
\end{table*}

\begin{figure*}[t]
  \centering
  \includegraphics[width=\textwidth]{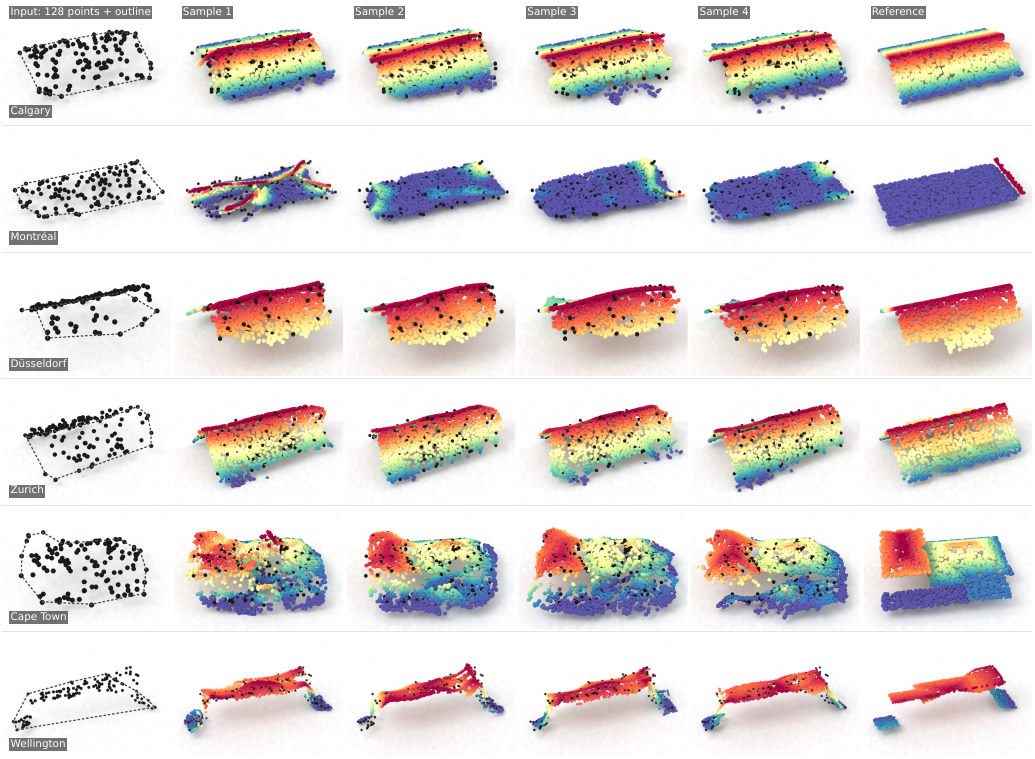}
  \caption{\method without the image, from 128 known roof points (black) with their outline as the mask: all four samples of six buildings, colored by height. One building per city group, the first eligible test building of the city: the buildings are not selected by score, and the quality is mixed. Calgary, D\"usseldorf and Zurich match their references; on the near-flat Montr\'eal roof, three samples are flat and one adds ridges; in Wellington, the main roof is right but the small detached part is not; the multi-part Cape Town roof fails, its parts blended.}
  \label{fig:supp:genpoints_samples}
\end{figure*}

\subsection{Qualitative Comparison}
\label{sec:supp:exp:qualitative}

\Cref{fig:supp:qualitative,fig:supp:qualitative2} present additional qualitative
comparisons on test roofs across all cities for the methods in
\cref{tab:leaderboard}. Following \cref{fig:qualitative}, all reconstructions
in a given row share a common camera viewpoint and height color scale, with
each predicted point cloud rendered at the vertical shift used to evaluate its
F1@25\,cm score.

Across these examples, the visual differences reflect each method's underlying
representation. The 2D height regressors tend to smooth sharp ridges and step
edges into sloped ramps while scattering spurious points below the roof eaves.
Meanwhile, AIM2PC, which operates without metric height supervision, frequently
collapses pitched structures into nearly flat roofs. By contrast, \method
preserves crisp ridge lines, hip intersections, and discrete elevation steps between adjacent roof levels.

\begin{figure*}[p]
  \centering
  \includegraphics[width=\textwidth]{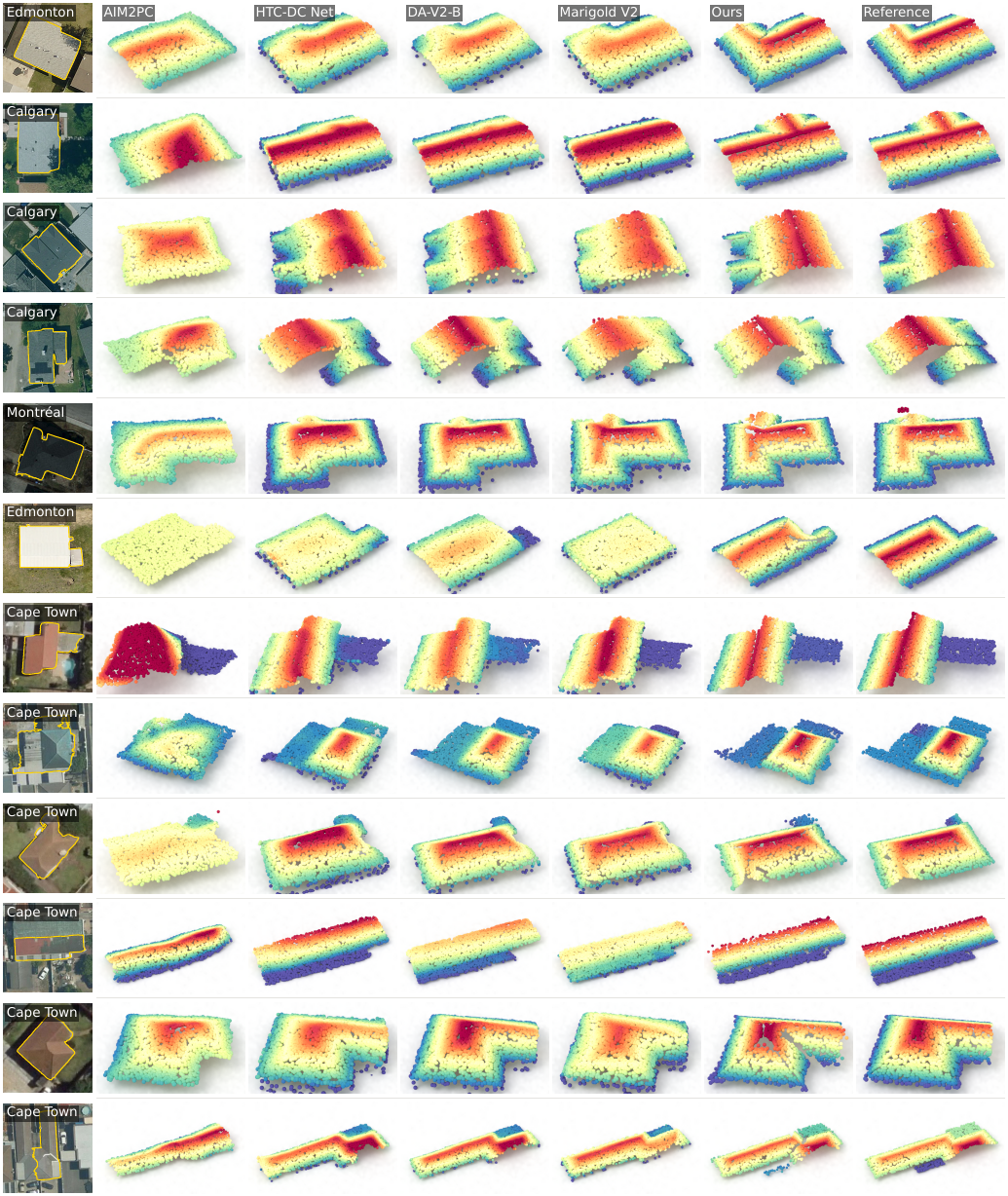}
  \caption{Additional test roofs from Edmonton, Calgary, Montr\'eal, and Cape
    Town, reconstructed by the methods of \cref{tab:leaderboard} and rendered
    using the same conventions as \cref{fig:qualitative}.}
  \label{fig:supp:qualitative}
\end{figure*}

\begin{figure*}[p]
  \centering
  \includegraphics[width=\textwidth]{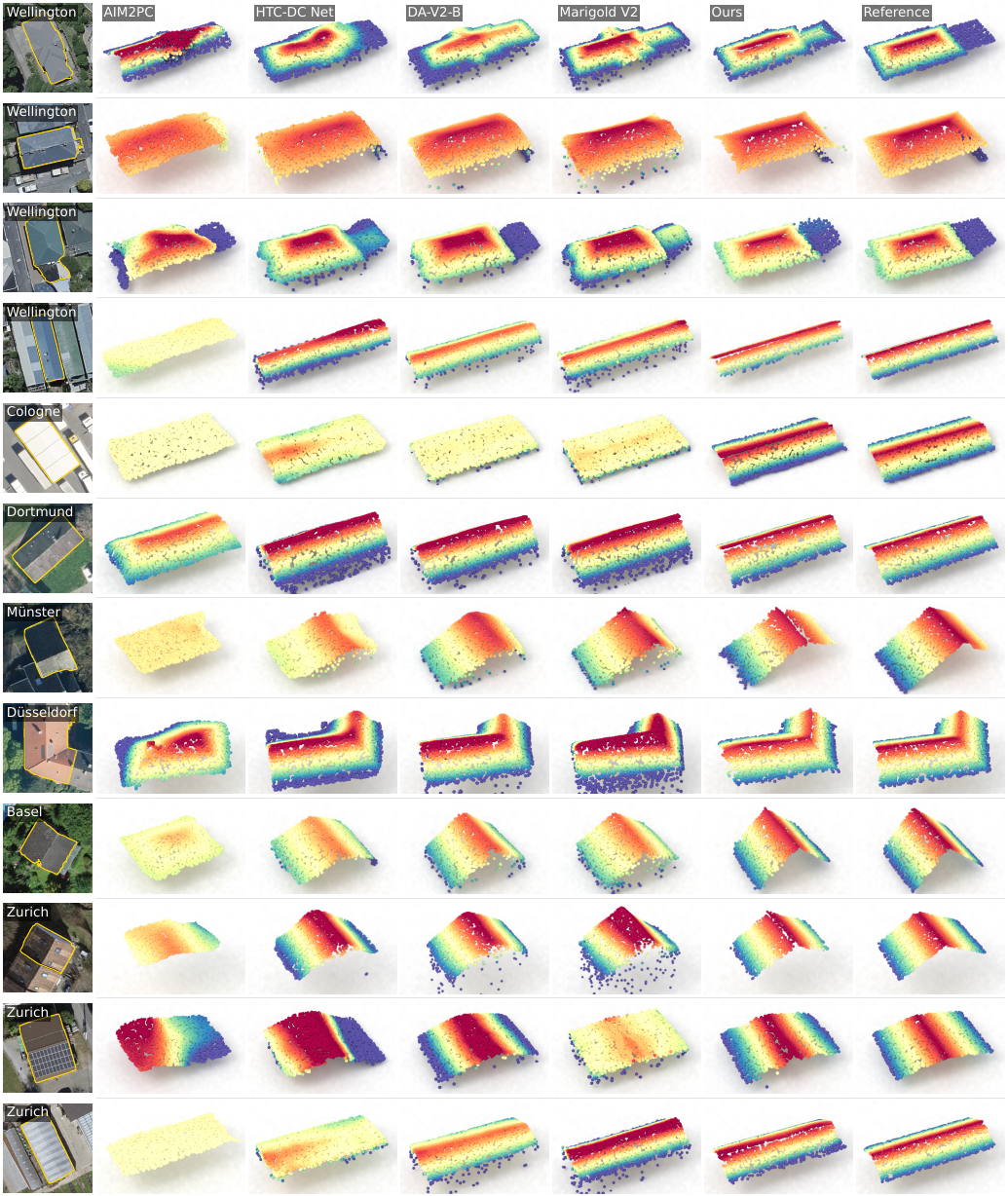}
  \caption{Additional test reconstructions following
    \cref{fig:supp:qualitative}, covering Wellington, Cologne, Dortmund,
    M\"unster, D\"usseldorf, Basel, and Zurich.}
  \label{fig:supp:qualitative2}
\end{figure*}

\subsection{Zero-Shot Transfer Implementation Details}
\label{sec:supp:exp:ren}

\paragraph{Test set and evaluation protocol.}
We evaluate zero-shot transfer on the benchmark of Ren~\etal~\cite{ren2021roof}
(preprocessed following AIM2PC~\cite{turki2025aim2pc}) using the exact test
split and unmodified evaluation code of GeoPriorPC~\cite{korny2026geopriorpc}.
In this benchmark, ground-truth references represent complete building volumes
(roof, vertical walls, and ground base) in pixel coordinates, and each point
cloud is normalized independently prior to scoring: F1 and DCD shift the origin
to zero and scale by the overall bounding-box extent, whereas EMD rescales each
axis independently to $[0, 1]$. While isotropic bounding-box
normalization removes absolute position and scale, it preserves the ratio of
building height to footprint extent, meaning that F1 and DCD still penalize
predictions whose height-to-footprint proportions differ from the ground-truth
convention. In \cref{tab:ren}, results for in-domain baselines trained on
Ren~\etal (top block) are reported directly from GeoPriorPC, while all
remaining rows are evaluated through our unified pipeline.

\paragraph{Inference and building-shell completion.}
\method takes the same test inputs as AIM2PC and GeoPriorPC, the RGB image and
roof mask, resampled to its native $12.5$\,cm grid and centered on the mask,
using an edge-padding rule calibrated on \res{ren/calib/n} training buildings
from Ren~\etal. Predicted 3D points are mapped back to the evaluation coordinate
frame by inverting the crop transform and converting elevations from meters to
pixels via the imagery's ground sampling distance (\res{ren/gsd}\,m/px, derived
from footprint areas and official aerial orthophotos). Because the benchmark
references are whole buildings (roof, walls and base) whereas \method reconstructs only the
roof surface, we complete each predicted roof by extruding vertical walls along
the mask boundary down to a flat base and sampling points uniformly by surface
area across the roof, walls, and base. (The \emph{flat prism} baseline in
\cref{tab:supp:rentracks} applies this exact extrusion to a flat roof.) Resampling
the reference meshes of Ren~\etal through this pipeline yields an F1 of \res{ren/full/ceiling/f1}, confirming that the conversion itself
introduces negligible error.

\paragraph{Bridging the synthetic height convention.}
Unlike real cities, the dataset of Ren~\etal assigns every building a fixed,
synthetic body height and roof relief (\res{ren/const/body}\,px and
\res{ren/const/relief}\,px). In-domain models trained on Ren~\etal memorize
this convention: GeoPriorPC predicts median eave and relief heights of
\res{ren/h/geopriorpc/eave}\,px and \res{ren/h/geopriorpc/relief}\,px, closely
matching the ground-truth medians of \res{ren/h/gt/eave}\,px and
\res{ren/h/gt/relief}\,px. By contrast, when applied zero-shot, \method
predicts realistic metric heights learned from real-world cities: across
\res{ren/hr/n} calibration buildings, its median predicted eave and relief
heights are \res{ren/hr/pred-eave}\,px and \res{ren/hr/pred-relief}\,px
(versus \res{ren/hr/gt-eave}\,px and \res{ren/hr/gt-relief}\,px in the synthetic
references). To prevent this synthetic dataset convention from confounding
geometric evaluation, our height alignment rule ($\dagger$) maps any method's
predicted elevations onto the canonical scale using only the predicted cloud
and input mask (never the test reference). Specifically, it extracts the
predicted cloud's ground level (5th percentile of $z$), eave height (median $z$
along the mask boundary), and apex (99th percentile of $z$), and maps them
piecewise-linearly to $0$, $E = \res{ren/calib/E}$\,px, and $E + R$ (with
$R = \res{ren/calib/R}$\,px), where $E$ and $R$ are obtained by applying the
same percentile estimator to the training calibration references. We apply this
identical rule across all evaluated methods; notably, it also boosts the
in-domain GeoPriorPC baseline by
\res{ren/full/d/geopriorpc_aligned_minus_geopriorpc/f1} F1 by eliminating
inter-building height variance. Because every method is aligned to the
dataset's constants, this experiment validates cross-dataset roof geometry
rather than absolute metric height.

\paragraph{Whole-building vs.\ top-surface evaluation tracks.}
\Cref{tab:supp:rentracks,tab:supp:renpaired} report performance across two
evaluation tracks: the \emph{whole building} (roof, walls, and base, matching
\cref{tab:ren}) and the \emph{top surface} (the upper surface visible from
nadir, extracted identically from predictions and references). Separating these
tracks reveals a critical property of the benchmark: vertical walls and the
flat base heavily dominate whole-building metrics, so much so that a trivial
\emph{flat prism} extruded solely from the 2D input mask matches the in-domain GeoPriorPC
baseline on the whole-building track. Isolating the top surface directly
evaluates roof geometry: here, zero-shot aligned \method statistically ties the
in-domain aligned GeoPriorPC model in F1 (a paired difference of
\res{ren/top/d/orthodit_hr_aligned_minus_geopriorpc_aligned/f1}, with a 95\%
bootstrap confidence interval of
$[\res{ren/top/d/orthodit_hr_aligned_minus_geopriorpc_aligned/f1-lo},
\res{ren/top/d/orthodit_hr_aligned_minus_geopriorpc_aligned/f1-hi}]$), while on
the whole-building track aligned \method leads by
\res{ren/full/d/orthodit_hr_aligned_minus_geopriorpc_aligned/f1} F1. All
GeoPriorPC rows are computed directly from the authors' released predictions
using this unified scoring pipeline.

\begin{table*}[t]
  \centering
  \tighttable
  \footnotesize
  \begin{tabular}{lcccccc}
\toprule
 & \multicolumn{3}{c}{Whole building} & \multicolumn{3}{c}{Top surface} \\
\cmidrule(lr){2-4} \cmidrule(lr){5-7}
 & F1 $\uparrow$ & EMD$\times 10^{3}$ $\downarrow$ & DCD $\downarrow$ & F1 $\uparrow$ & EMD$\times 10^{3}$ $\downarrow$ & DCD $\downarrow$ \\
\midrule
GeoPriorPC & \cbest{0.715} & \cbest{1.38} & \cbest{0.612} & \cbest{0.535} & \cbest{1.62} & \cbest{0.683} \\
\method & 0.650 & 5.09 & 0.636 & 0.171 & 9.03 & 0.885 \\
\midrule
GeoPriorPC\alnmark & 0.769 & \cbest{1.37} & 0.589 & 0.661 & \cbest{1.59} & \cbest{0.627} \\
{\method}\alnmark & \cbest{0.880} & 2.30 & \cbest{0.523} & \cbest{0.675} & 1.93 & 0.635 \\
\midrule
Flat prism & 0.720 & 23.64 & 0.596 & 0.269 & 42.63 & 0.831 \\
Reference, resampled & 0.997 & 0.67 & 0.447 & 0.955 & 0.54 & 0.473 \\
\bottomrule
\end{tabular}

  \captionof{table}{Zero-shot transfer to Ren~\etal on the whole building and
    on its top surface. GeoPriorPC: its released predictions, scored with our
    pipeline. \alnmark: heights aligned to the dataset's convention. Flat
    prism: the input mask extruded with a flat roof. Best of each pair in
    bold.}
  \label{tab:supp:rentracks}
  \vspace{0.8em}
  \begin{tabular}{lcc}
\toprule
 & Whole building & Top surface \\
\midrule
$\Delta$\,F1 $\uparrow$ & +0.111 [+0.079, +0.142] & +0.014 [$-$0.037, +0.064] \\
$\Delta$\,EMD$\times 10^{3}$ $\downarrow$ & +0.93 [+0.58, +1.29] & +0.33 [$-$0.09, +0.92] \\
$\Delta$\,DCD $\downarrow$ & $-$0.066 [$-$0.079, $-$0.051] & +0.009 [$-$0.011, +0.029] \\
\bottomrule
\end{tabular}

  \captionof{table}{Aligned \method minus aligned GeoPriorPC on the tracks of
    \cref{tab:supp:rentracks}, paired per building, with 95\% bootstrap
    intervals. An interval containing zero is a tie.}
  \label{tab:supp:renpaired}
\end{table*}

\section{Limitations}
\label{sec:supp:limitations}

This section examines the limitations of both our benchmark dataset and
\method. While our preprocessing pipeline registers ground-truth 3D models to
the visible roof in each aerial image (\cref{sec:supp:registration}, validated
on synthetic renders in \cref{tab:supp:regsynth}), certain geometric
discrepancies between aerial imagery and municipal LoD2 models cannot be
removed by 2D rigid alignment alone (\cref{sec:supp:eaves_ortho}).

\subsection{Reference Eaves and Orthophoto Type}
\label{sec:supp:eaves_ortho}

\paragraph{Unmodeled eave overhangs in LoD2 references.}
While aerial imagery captures the full visible extent of a roof, including eave
overhangs that project beyond the supporting exterior walls, some municipal LoD2
references end at the wall line and omit overhangs. Because an overhang extends outward on opposite
sides of a building simultaneously, no rigid 2D translation during registration
can align a wall-bounded LoD2 reference with the wider roof visible in the
image. Consequently, an image-conditioned model that faithfully reconstructs
the visible overhang is slightly penalized when evaluated against a truncated
wall-line reference.

To quantify how often this occurs, we sampled \res{synth/eave/n} test buildings
using pre-specified selection criteria and measured, for each building, the
fraction of the SAM2.1 image roof outline that extends more than $25$\,cm
outside the registered LoD2 reference. In North Rhine-Westphalia (NRW), this
median excess share reaches \res{synth/eave/nrw-pitched/share}\,\% on pitched
roofs ($n=\res{synth/eave/nrw-pitched/n}$), compared to only
\res{synth/eave/nrw-flat/share}\,\% on NRW flat roofs
($n=\res{synth/eave/nrw-flat/n}$) and \res{synth/eave/other-pitched/share}\,\%
on pitched roofs across all other cities ($n=\res{synth/eave/other-pitched/n}$;
\res{synth/eave/p}). This confirms that NRW references terminate at the wall
line, leaving an unmodeled overhang band of
\res{synth/eave/band-lo}--\res{synth/eave/band-hi}\,cm along opposite eaves
(\cref{fig:supp:eavecity}).
To estimate how much this discrepancy penalizes an ideal prediction, we scored
exact synthetic roofs with overhangs against identical roofs truncated at the
walls (\cref{tab:supp:eavesynth}). While a $0.5$\,m missing overhang
reduces F1@25\,cm to \res{synth/eavesynth/0.5/f1} and shifts apparent eave
height by roughly \res{synth/eave/eave-drop-05}\,cm, the empirically measured
\res{synth/eave/band-lo}--\res{synth/eave/band-hi}\,cm band in NRW corresponds
closely to the $0.25$\,m synthetic row, where F1@25\,cm remains high at
\res{synth/eavesynth/0.25/f1}. Although NRW cities also exhibit a lower test F1
overall (\res{synth/eave/f1-nrw} vs.\ \res{synth/eave/f1-other} elsewhere),
regional architecture, roof complexity, and sensor characteristics are
confounded, so we do not attribute that performance gap solely to eave
truncation.

\paragraph{Camera tilt in conventional vs.\ true orthophotos.}
True orthophotos warp aerial imagery using a full 3D surface model so that
roofs appear directly above their ground footprints in strict nadir projection.
In contrast, conventional orthophotos rectify imagery using only a bare-earth
terrain model; as a result, when a camera views a building at an off-nadir tilt
angle $\theta$, a roof point at height $z$ is horizontally displaced by
$z\tan\theta$ relative to its ground footprint, exposing the building's
fa\c{c}ade (\cref{fig:supp:tilt}). Although our registration pipeline shifts
the 3D reference to track the displaced roof, strong camera tilt still alters
apparent roof proportions and reveals vertical walls in the image crop.

To measure how off-nadir viewing angles affect \method, we rendered
\res{synth/n} synthetic buildings (\res{synth/n-main} main residential houses
and \res{synth/n-annex} small single-storey annexes) both as true orthophotos
($0^\circ$) and under viewing tilts ranging from $3^\circ$ to $20^\circ$
(\res{synth/tilt/n-images} images total), evaluating the same model across each
pair. Because the model exhibits a domain gap on synthetic renders relative to
real photography, we analyze only the paired change relative to the $0^\circ$
true orthophoto. When references are registered to the visible roof, the height
MAE of main houses changes by at most \res{synth/tilt/main-max10}\,m for tilts
up to $10^\circ$ and by \res{synth/tilt/main-20}\,m at $20^\circ$
(\cref{tab:supp:tilt}), while small annexes prove more sensitive to severe
obliquity (changing by up to \res{synth/tilt/annex-20}\,m at $20^\circ$).
F1@25\,cm remains stable across tilt angles
(\res{synth/tilt/f1-roof}) when the reference is registered to the roof,
whereas leaving the reference anchored to the ground footprint causes F1@25\,cm
to drop by up to \res{synth/tilt/f1-footprint}, which supports our
roof-registration stage (\cref{sec:supp:registration}). We note, however,
that these synthetic scenes use a single illumination angle and few distinct
building heights.

\begin{figure}[t]
  \centering
  \includegraphics[width=\columnwidth]{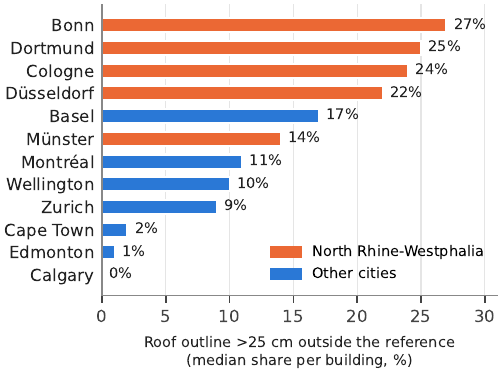}
  \caption{Median share of the SAM2.1 roof outline lying more than 25\,cm
    outside the registered LoD2 roof outline, per city (\res{synth/eave/n} test buildings).}
  \label{fig:supp:eavecity}
\end{figure}

\begin{table}[t]
  \centering
  \footnotesize
  \setlength{\tabcolsep}{4pt}
  \begin{tabular}{@{}lccc@{}}
\toprule
Overhang & F1@25\,cm & $e_{\mathrm{h}}$ (cm) & $e_{\mathrm{eave}}$ (cm) \\
\midrule
none & 0.999 & -- & -- \\
0.25\,m & 0.987 & $-$6 to $-$9 & $-$12 \\
0.5\,m & 0.943 & $-$12 to $-$17 & $-$23 to $-$24 \\
1.0\,m & 0.859 & $-$25 to $-$34 & $-$45 to $-$48 \\
\bottomrule
\end{tabular}

  \caption{An exact synthetic roof with an overhang, scored against the same
    roof without it (\cref{eq:supp:height}). Ranges span the roof types.}
  \label{tab:supp:eavesynth}
\end{table}

\begin{table}[t]
  \centering
  \footnotesize
  \setlength{\tabcolsep}{4pt}
  \begin{tabular}{@{}lcccc@{}}
\toprule
 & \multicolumn{2}{c}{Main houses} & \multicolumn{2}{c}{Annexes} \\
\cmidrule(lr){2-3}\cmidrule(lr){4-5}
Tilt & axis & diagonal & axis & diagonal \\
\midrule
3$^\circ$ & +0.03 & +0.03 & $-$0.05 & $-$0.00 \\
6$^\circ$ & +0.06 & +0.05 & $-$0.11 & $-$0.00 \\
10$^\circ$ & +0.05 & +0.10 & $-$0.02 & +0.01 \\
15$^\circ$ & +0.04 & +0.07 & +0.18 & +0.23 \\
20$^\circ$ & +0.09 & +0.17 & +0.42 & +0.52 \\
\bottomrule
\end{tabular}

  \caption{Change in height MAE (m) from the true orthophoto to a tilted view
    of the same building, reference registered to the roof; positive is worse. Main houses: the residential buildings (\res{synth/n-main}); annexes: small single-storey garages and sheds (\res{synth/n-annex}).}
  \label{tab:supp:tilt}
\end{table}

\begin{figure*}[t]
  \centering
  \includegraphics[width=\textwidth]{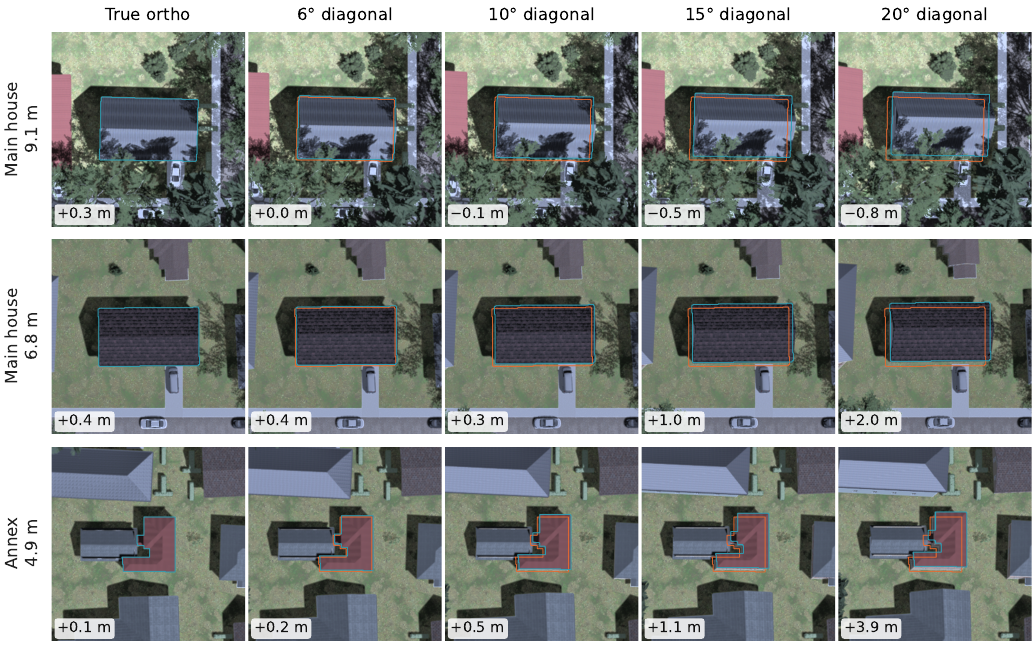}
  \caption{Three buildings rendered as a true orthophoto and as views tilted
    along the diagonal. The roof and the exposed fa\c{c}ade move away from the
    footprint (orange), while the reference registered to the roof (cyan)
    follows it. Labels: height error of the model (prediction minus
    reference).}
  \label{fig:supp:tilt}
\end{figure*}

\subsection{Benchmark Coverage}
\label{sec:supp:lim:coverage}

\begin{itemize}
  \item \textbf{Geographic distribution:} While \dataset spans twelve cities
    across five countries and four continents, cities in Asia and Latin America
    are currently unrepresented.
  \item \textbf{Building scale and urban density:} Dense high-rise cores fall
    outside the scope of the benchmark. By
    design, buildings taller than $60$\,m are excluded in Calgary and
    Montr\'eal, every building footprint must fit within a $14$\,m radius of
    its centroid, and per-region sampling caps prevent dense commercial zones
    from dominating city splits (\cref{sec:supp:selection}). Furthermore,
    because \method is trained strictly on buildings up to $30$\,m tall
    (\cref{tab:supp:train}), high-rise structures are absent from its training
    distribution.
  \item \textbf{Temporal acquisition gaps:} Aerial imagery and 3D city models
    were acquired within one year of each other in every city except Calgary,
    which has a three-year gap (\cref{sec:supp:sources}). Buildings constructed
    or renovated during that interval can introduce label noise if the change
    is subtle enough to pass our registration consistency filters.
\end{itemize}

{
    \small
    \bibliographystyle{ieeenat_fullname}
    \bibliography{refs}
}
\else
\twocolumn[{%
  \renewcommand\twocolumn[1][]{#1}%
  \maketitle
  \begin{center}
    \centering
    \includegraphics[width=\textwidth]{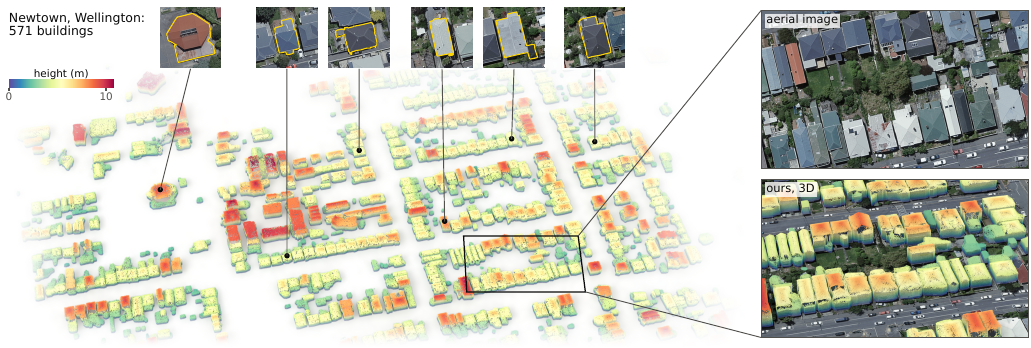}
    \captionof{figure}{From one aerial image and building masks, \method
      generates every roof of a Wellington neighborhood as a metric point
      cloud. Top: crops with their masks. Right: the image and \method's points
      for the boxed block (walls drawn down for display).}
    \label{fig:teaser}
  \end{center}
  \vspace{0.5em}
}]
\begin{abstract}
Monocular reconstruction of metric LoD2 roofs is vital for urban digital twins, yet it lacks multi-city benchmarks and faces a vertical scale gap between building elevation (meters) and roof relief (decimeters). We introduce \dataset, a cross-city benchmark that pairs centimeter nadir orthophotos with registered metric LoD2 roof surfaces for \numbuildings buildings in \numcities cities across \numcountries countries, standardized from heterogeneous municipal sources into a common metric frame. It defines region-disjoint splits, an unseen-city protocol, and decoupled metrics for height, surface shape, facet orientation and realism, and evaluates four adapted depth regressors and a point diffusion baseline. We further propose \method, a height-consistent point diffusion model: a height-supervised upsampler places the roof at its metric elevation, while a point denoiser generates the relief above an eave datum and learns the upsampler's heights through a height-consistency loss. \method reaches a height error comparable to depth foundation models (\res{leaderboard/ours/height}\,m), the best F1@25\,cm (\res{leaderboard/ours/f1}) and orientation error (\res{leaderboard/ours/orient}$^\circ$), and an order-of-magnitude lower KID, preserving the sharp facets that regressors smooth away. Controlled experiments suggest that geographic diversity improves generalization to unseen cities more than additional samples at a fixed budget, and a small experiment that \method, being generative, can be extended to tasks such as roof completion or potentially denoising. \ifdefined\arxivbuild Code, data, and benchmark will be released shortly, and this preprint will be updated accordingly.\else Data, benchmark, and code will be released.\fi
\end{abstract}

\section{Introduction}
\label{sec:intro}

Reconstructing city-scale 3D buildings at Level of Detail 2 (LoD2)~\cite{groger2012citygml}, with planar roof facets, sharp ridges, and eaves, is foundational to urban digital twins, solar energy modeling, and microclimate simulation~\cite{peters2022automated,rottensteiner2012isprs}. While existing 3D building corpora pair airborne laser scanning (ALS) with LoD2 meshes~\cite{wichmann2018roofn3d,wang2023building3d,huang2026buildingworld}, none links this geometry to high-resolution aerial imagery. Consequently, despite the wide availability of overhead imagery, reconstructing metric 3D roofs from a single monocular view remains an open problem.

Existing remote sensing benchmarks~\cite{bosch2019semantic,vanetten2018spacenet} focus on satellite elevation estimation, where coarse resolution (30--50\,cm GSD), off-nadir tilt, and shadows obscure decimeter roof morphology~\cite{li20243d}. Municipal aerial orthophotos provide centimeter detail (5--10\,cm GSD), yet learning metric 3D roofs from them faces three core obstacles:
(1)~\textit{Data and representation gaps}: Because large LoD2 corpora lack registered imagery~\cite{huang2026buildingworld} and standard aerial mosaics exhibit perspective lean~\cite{habib2007true}, prior single-image roof generators~\cite{turki2025aim2pc,korny2026geopriorpc} are confined to synthetic, scale-normalized cubes without physical elevation. Moreover, multi-stage pipelines like GeoPriorPC~\cite{korny2026geopriorpc} require full-dataset Stable Diffusion inference, making them prohibitive at city scale (we thus compare on its native benchmark in \cref{sec:exp:ren}).
(2)~\textit{Vertical scale mismatch}: Building heights span tens of meters, whereas roof structures span decimeters. Dense height regressors~\cite{chen2023htcdc,yang2024depthanythingv2} estimate global elevation well, but their continuous rasters blur step edges and round sharp eaves into domes.
(3)~\textit{Cross-city domain shifts}: Roof typology varies widely across regions, from steep European gables to low-pitched North American hip roofs~\cite{alidoost2019image}.

To address these challenges, we introduce \textbf{\dataset}, a benchmark of \numbuildings buildings across \numcities cities and \numcountries countries on four continents (Europe, North America, Africa, and Oceania; excluding Asia, Latin America, and dense high-rise cores). Our curation pipeline (\cref{sec:benchmark}) standardizes disparate municipal surveys into uniform $48\times48\,\text{m}^2$ metric crops, pairing nadir orthophotos with registered, ground-anchored LoD2 roof surfaces. This unified corpus enables zero-shot cross-city evaluation under region-disjoint splits, an unseen-city protocol, and decoupled metrics for elevation (MAE), surface shape (F1@25\,cm), facet slope (orientation error), and structural realism (KID).

We further propose \textbf{\method}, a metric point diffusion model that bridges the vertical scale gap to reconstruct dense 3D roofs from single aerial crops (\cref{fig:teaser}). Our key insight is to decouple global elevation from local roof geometry: dense height supervision reliably anchors metric position, while point diffusion preserves planar facets, sharp ridges, and step edges. Specifically, \method decodes DINOv2 features into height-supervised 0.5\,m feature maps that condition a Point-DiT denoiser to model roof relief above a local datum. During training, a height-consistency loss aligns the denoised points with the predicted height map, teaching the generator geometrically consistent relief; at inference, the height map simply sets a scalar vertical offset. Across twelve cities, \method outperforms point generators~\cite{turki2025aim2pc} and adapted depth foundation models~\cite{chen2023htcdc,yang2024depthanythingv2}, reaching an F1@25\,cm of \res{leaderboard/ours/f1}, reducing facet orientation error to \res{leaderboard/ours/orient}$^\circ$, and cutting KID by an order of magnitude. Beyond image-conditioned reconstruction, a brief fine-tuning experiment shows that \method can also complete roof point clouds from sparse points without imagery (\cref{sec:exp:generative}). Finally, controlled scaling experiments show that under a fixed budget, geographic diversity drives unseen-city generalization far more effectively than adding instances from fewer regions. In summary, we contribute: (1)~\textbf{\dataset}, a multi-continent corpus pairing centimeter orthophotos with metric LoD2 roofs; (2)~a decoupled cross-city evaluation protocol; (3)~\textbf{\method}, a height-consistent point diffusion model for metric roof reconstruction; and (4)~empirical insights showing that city diversity is critical to zero-shot 3D generalization.

\section{Related Work}
\label{sec:related}

\paragraph{Building and roof datasets.}
As summarized in \cref{tab:datasets}, existing building benchmarks fall into three categories, none pairing multi-city optical imagery with metric 3D roofs. First, large-scale 3D corpora pair airborne laser scanning (ALS) point clouds with LoD2 models, wireframes, or meshes for millions of buildings across continents~\cite{wichmann2018roofn3d,huang2022city3d,wang2023building3d,huang2026buildingworld,peters2022automated}, but lack co-registered optical imagery. Second, overhead image benchmarks either store elevation as localized 2.5D DSM rasters and building heights~\cite{bosch2019semantic,baier2022geonrw,persello2023dfc2023,yadav2025m4heights,li2023omnicity}, or delineate structures through 2D footprints and roof graphs~\cite{vanetten2018spacenet,wang2023bonai,nauata2020vectorizing,schuegraf2023roof3d,amrullah2026roofvip}. Third, the few datasets combining imagery with 3D roofs lack scale or realism: the ISPRS benchmark~\cite{rottensteiner2012isprs} spans only a few test tiles, ZRG~\cite{corley2024zrg} is restricted to local drone flights, and the synthetic corpus of Ren \etal~\cite{ren2021roof} relies on uncalibrated procedural height rules. Scaling real aerial pairs has been hindered by the radial perspective lean of conventional orthomosaics, which displaces elevated roofs from their cadastral footprints. \dataset fills this gap with a standardized, multi-national benchmark of centimeter nadir orthophotos and registered, metric LoD2 roofs across \numcities cities.

\paragraph{Height and roof reconstruction from images.}
Classical LoD2 pipelines reconstruct polyhedral roofs from airborne LiDAR~\cite{sohn2008bsp,jung2017implicit}, optionally fused with optical imagery~\cite{sohn2007fusion,jung2019line}, and thus require LiDAR or a precomputed DSM~\cite{schuegraf2024planes4lod2} at test time. From a single image, monocular height estimators regress continuous DSMs via encoder-decoders~\cite{srivastava2017joint,mou2018im2height,ghamisi2018img2dsm,mahmud2020boundary}, height-bin classification-regression~\cite{chen2023htcdc}, synthetic domain adaptation~\cite{song2024synrs3d}, fine-tuned foundation models~\cite{yang2024depthanythingv2,hong2025depth2elevation,pavlovic2026marigoldv2}, or conditional diffusion~\cite{corley2023heightdiffusion}. When adapted and lifted to 3D points, depth foundation models capture gross elevation well, but their continuous rasters blur step boundaries and smooth sharp eaves into domes, losing crisp multi-planar facets. Meanwhile, off-nadir methods estimate cross-city building heights only as flat-roofed LoD1 prisms~\cite{li20243d,wang2023bonai,li2024mlsbrn,shao2024singlerecon}, while structured pipelines largely recover LoD2 geometry as 2D graphs, wireframes, or polygons~\cite{zhang2020convmpn,chen2022heat,amrullah2025polyroof,mei2025polygonizing,panangian2026roofdit,abdelhedi2026lod2former,zhao2020boundary,sheikholeslami2024oricorner}. Closer to our work, other monocular methods segment planar 3D roof sections~\cite{lussange2025kibs}, fit 3D roof meshes~\cite{yu2025rooformer,alidoost2019image}, or predict roof point clouds~\cite{rezaei2023sat2pc}. Single-image point diffusion models such as AIM2PC~\cite{turki2025aim2pc} and GeoPriorPC~\cite{korny2026geopriorpc} denoise coordinates directly in 3D, but operate only within synthetic, scale-normalized cubes without physical elevation; moreover, GeoPriorPC requires intermediate surface-normal supervision unavailable in heterogeneous cadastres. We therefore benchmark raster regressors (HTC-DC Net, RS3DAda, Depth Anything V2, and Marigold V2) alongside the point generator AIM2PC on single buildings in meters.

\paragraph{Point cloud diffusion.}
Diffusion models generate 3D point clouds~\cite{luo2021dpm,zhou2021pvd,zeng2022lion} and reconstruct them from a single image by prepending visual tokens~\cite{nichol2022pointe} or projecting 2D features onto noisy points via camera geometry~\cite{melaskyriazi2023pc2,tyszkiewicz2023gecco,di2023ccd3dr}. In urban modeling, diffusion completes corrupted roof height maps from point data~\cite{lo2024roofdiffusion}, while building point diffusion models~\cite{wei2023buildiff,turki2025aim2pc,korny2026geopriorpc} generate shapes strictly within scale-normalized cubes, leaving metric elevation unaddressed. Recent works also guide diffusion training with structural constraints: geometric losses on predicted clean samples shape human motion~\cite{tevet2023mdm}, 3D priors regularize single-image point diffusion~\cite{jiang2025consistency}, and coupled diffusion processes fuse reconstruction with a shape prior~\cite{xu2024bdm}. Building on both lines of work, \method conditions a Point-DiT denoiser~\cite{peebles2023dit,mo2023dit3d,huang2024pointinfinity} on sub-meter features from its height-supervised upsampler via orthographic projection. Rather than relying on a fixed external prior, our height-consistency loss supervises the predicted clean points using the model's own metric height map, learned jointly with the generator. To our knowledge, \method is the first model to generate metric-scale roof point clouds from real aerial images across multiple cities.

\section{The \dataset Benchmark}
\label{sec:benchmark}

\begin{figure*}[t]
  \centering
  \includegraphics[width=0.85\textwidth]{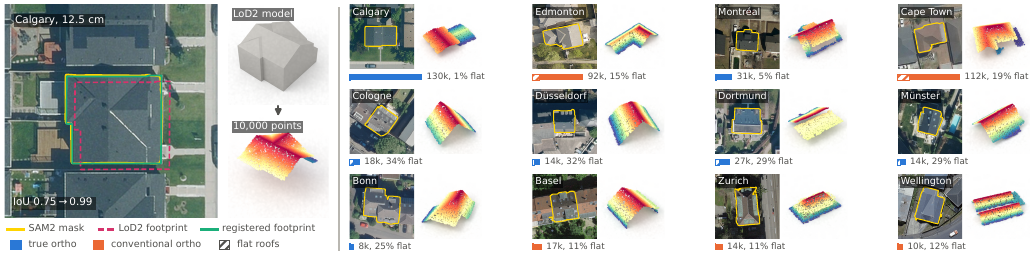}
  \caption{\dataset at a glance. Left: a Calgary crop with its SAM2 mask, the
    LoD2 footprint before (dashed) and after (solid) registration, and the
    sampled roof points. Right: one building per city and its building count
    by orthophoto type (flat roofs hatched).}
  \label{fig:pipeline}
\end{figure*}

Unlike the corpora of \cref{tab:datasets}, which lack imagery or store elevation as 2.5D rasters or unscaled synthetic primitives, \dataset provides for every building a standardized orthophoto crop, an aligned instance mask and a metric 3D roof point cloud anchored at ground level (\cref{fig:pipeline}).

\begin{table}[t]
  \centering
  \tighttable
  \resizebox{0.9\columnwidth}{!}{%
  \begin{tabular}{@{}llccr@{}}
    \toprule
    Dataset & Imagery & 3D roof target & Metric & Buildings \\
    \midrule
    RoofN3D~\cite{wichmann2018roofn3d}     & --                 & ALS, roof models   & \checkmark & -- \\
    Building3D~\cite{wang2023building3d}   & --                 & ALS, wireframes    & \checkmark & 160k \\
    BuildingWorld~\cite{huang2026buildingworld} & --            & ALS, LoD2 meshes   & \checkmark & 5M \\
    3DBAG~\cite{peters2022automated}       & --                 & LoD1.2--2.2 models & \checkmark & 10M \\
    \midrule
    US3D~\cite{bosch2019semantic}          & satellite          & DSM raster         & \checkmark & -- \\
    SpaceNet~\cite{vanetten2018spacenet}   & satellite          & 2D footprints      & --         & 800k \\
    BONAI~\cite{wang2023bonai}              & off-nadir aerial   & 2D roofs, offsets  & --         & 269k \\
    Ren~\etal~\cite{ren2021roof}           & aerial             & roof meshes        & --         & 2.5k \\
    ZRG~\cite{corley2024zrg}               & drone              & 3D wireframes      & \checkmark & 22k \\
    \midrule
    \dataset                               & nadir aerial       & roof point clouds  & \checkmark & 487k \\
    \bottomrule
  \end{tabular}}
  \caption{\dataset against building datasets without imagery (top) and with imagery but 2D/2.5D or synthetic 3D labels (middle).}
  \label{tab:datasets}
\end{table}

\subsection{Data Sources and Heterogeneity}
\label{sec:benchmark:sources}

The corpus spans twelve metropolitan regions across Canada, South Africa, New Zealand, Germany, and Switzerland (\cref{fig:pipeline}, right), on four continents (North America, Africa, Oceania, and Europe), capturing diverse architectural traditions, climatic roof styles, and urban densities. Asia and Latin America are not represented, and dense high-rise districts are not covered: buildings taller than 30\,m are excluded from training and evaluation, every footprint must lie within 14\,m of its centroid, and per-region caps keep dense commercial districts from dominating a city (\cref{sec:supp:selection}). Ground-truth LoD2 geometries come from two streams: municipal models aggregated by BuildingWorld~\cite{huang2026buildingworld} for Calgary, Edmonton, Montréal, Cape Town, and Wellington, and open government cadastre from North Rhine-Westphalia, swisstopo, and the City of Zurich for the remaining European centers.

Corresponding optical imagery is gathered from seven public aerial survey programs at native resolutions between 5 and 10\,cm GSD (\cref{tab:supp:sources}). These collections encompass both true orthophotos (seven cities), where building lean is photogrammetrically eliminated, and conventional orthomosaics (five cities), where perspective projection causes elevated structures to lean radially away from their nadir footprints. To prevent structural mismatch from urban redevelopment, each CAD model is matched to the closest flight campaign: image and model years agree within one year in every city except Calgary (three years), and only a minority of Cape Town and North Rhine-Westphalia buildings has larger gaps.

\subsection{Multimodal Standardization Pipeline}
\label{sec:benchmark:pipeline}

Raw municipal assets cannot be combined directly due to mismatched native resolutions (5--10\,cm), coordinate datums, and flight epochs. We design a unified pipeline that canonicalizes these heterogeneous sources into a consistent spatial and metric representation. For each candidate building in the municipal cadastre, we extract a north-up $48 \times 48\,\text{m}^2$ aerial crop centered on the footprint centroid (resampled to 12.5\,cm/pixel) and segment its roof mask with SAM2.1~\cite{ravi2024sam2}, prompted with the bounding box of its footprint and keeping the candidate that best matches the footprint (mask strategies compared in \cref{sec:supp:masks}). To ensure clean learning targets, we prune invalid CAD meshes, discard structures with a footprint area $< 20\,\text{m}^2$, and keep only footprints whose vertices lie within 14\,m of their centroid; this radius bound ensures that any building rotated within our $32 \times 32\,\text{m}^2$ evaluation window retains an isotropic safety margin of at least 2\,m inside the crop. To resolve georeferencing drift between models and images~\cite{jung2016matching}, we register every CAD model to its image by maximizing cross-correlation against the SAM2 mask over a $\pm 8\,\text{m}$ search window, pruning pairs with post-registration $\text{IoU} < 0.5$ or a shift beyond a per-city cap (registration accuracy in \cref{sec:supp:registration}).

Every sample in \dataset retains its underlying registered LoD2 CAD mesh, allowing practitioners to extract closed meshes, wireframes, or continuous elevation rasters in the same coordinate frame. For our benchmark, we represent roofs as surface point clouds, which naturally capture multi-level structures and intersecting pitches without imposing a fixed polygon topology. We sample 10{,}000 surface points with their CAD face normals (\cref{sec:supp:points}) and canonicalize them into a local metric frame:
\begin{equation}
  x' = \frac{x - c_x}{s}, \qquad
  y' = \frac{y - c_y}{s}, \qquad
  z' = \frac{z - z_g}{s},
  \label{eq:frame}
\end{equation}
where $(c_x, c_y)$ is the footprint centroid, $z_g$ is terrain ground elevation, and $s = 16\,\text{m}$ is a fixed dataset-wide isotropic scaling factor. This formulation preserves true roof slopes while anchoring $z'=0$ at ground level, so that vertical predictions are physical meters above terrain.

\subsection{Task Formulation and Evaluation Protocols}
\label{sec:benchmark:protocols}

\paragraph{Task.}
Given a nadir image and a building mask, a method reconstructs the roof surface in the metric frame of \cref{eq:frame}. The input is a $32 \times 32$\,m crop ($256 \times 256$ pixels) centered on the mask, given as a soft probability map; terrain elevation and building height are withheld, so absolute height must be inferred together with shape, and the footprint is not an input: it only prompts and selects the mask and fixes the evaluation frame. Every prediction, whether points, a mesh, polygons or a height field, is resampled to 10{,}000 surface points with the reference sampler, and any post-processing may use only the method's own outputs and the mask (\cref{sec:supp:bench:task}).

\paragraph{Splits and protocols.}
Roofs range from low-pitch hips in Cape Town and Edmonton to steep gables in the European cities, and \pctflat are flat (relief $<10$\,cm; \cref{fig:pipeline}, right). As three cities hold \pctbigthree of the buildings, all metrics are averaged over cities. To prevent leakage through shared flight dates, sensors and local styles, the splits follow 1--1.5\,km tiles (\numregions in total) with a 48\,m buffer between splits, giving \numtrain training, \numval validation and \numtest test buildings. \textbf{P1} (in-distribution) trains on all \numcities cities and tests on held-out tiles of the same cities. \textbf{P2} (cross-city) removes Cape Town from training and validation and tests on \numheldoutper buildings from each of its \numheldoutregions regions. Cape Town's heights lie within those of the other cities, so P2 measures transfer to an unseen city, not to unseen heights; its cost is measured on the P1 Cape Town roofs (city choice and cost in \cref{sec:supp:bench:p2}).

\subsection{Decoupled Evaluation Metrics}
\label{sec:benchmark:metrics}

A global Chamfer distance mixes a vertical offset with surface shape, so we score absolute height, surface shape, facet orientation and population realism separately; \cref{sec:supp:bench:metrics} gives the full definitions, shows that each metric responds to the error it targets, and justifies the 25\,cm threshold.

\paragraph{Height.}
The mean absolute error (MAE) between the area-weighted mean heights of the predicted points $\ptspred$ and the reference points $\ptsref$, in world coordinates and without alignment, with the errors at the eaves (10th percentile of $z$) and the ridge (90th percentile).

\paragraph{Shape (F1@25\,cm).}
To separate shape from vertical bias, the prediction is first shifted vertically onto the reference,
\begin{equation}
  \zshift = \argmin_{d} \operatorname{CD}\bigl(\ptspred + d\,\ez,\ \ptsref\bigr),
  \label{eq:zshift}
\end{equation}
with $\operatorname{CD}$ the bidirectional Chamfer distance, found by a 1D grid search. On the aligned clouds, F1 is the harmonic mean of precision and recall at $\tau = 25$\,cm. F1 measures whether points lie near the reference surface; the orientation error and KID capture facet planarity and ridge sharpness.

\paragraph{Orientation.}
Roof pitch and facet direction are scored independently of position by the orientation distance between unit normals,
\begin{equation}
  D_{\mathrm{or}} = \tfrac{1}{2} \bigl[ \delta(\nrmpred, \nrmref) + \delta(\nrmref, \nrmpred) \bigr],
  \label{eq:orient}
\end{equation}
where $\delta(A, B)$ is the mean angle from each normal in $A$ to its nearest in $B$; predicted normals come from local PCA over 16 neighbors, reference normals from the mesh faces.

\paragraph{Realism (KID).}
To penalize mode collapse and over-smoothed average roofs, we compute the KID ($\times 10^3$)~\cite{binkowski2018kid} between the predicted and reference test roofs on the 256-d pre-logit features of a PointNet++~\cite{qi2017pointnet2} pretrained on ModelNet40~\cite{wu2015shapenets}, with a cubic kernel. Each roof enters as 1{,}024 uniformly drawn points, median-centered and divided by one fixed radius: with the usual farthest-point samples in the unit sphere, a few stray points set the input and 2\,\% floaters score a higher KID than a flat roof (\res{sens/floaters2/kid} vs.\ \res{sens/flat/kid}; analysis in \cref{sec:supp:bench:kid}). The encoder never saw a roof and the centering removes position and height, so KID compares roof shapes; random training roofs from other neighbourhoods score \res{leaderboard/realroofs/kid} (test-region roofs: \res{leaderboard/other/kid}), so conditional entries can score lower.

\section{Method: OrthoDiT}
\label{sec:method}

\begin{figure*}[t]
  \centering
  \includegraphics[width=0.9\textwidth]{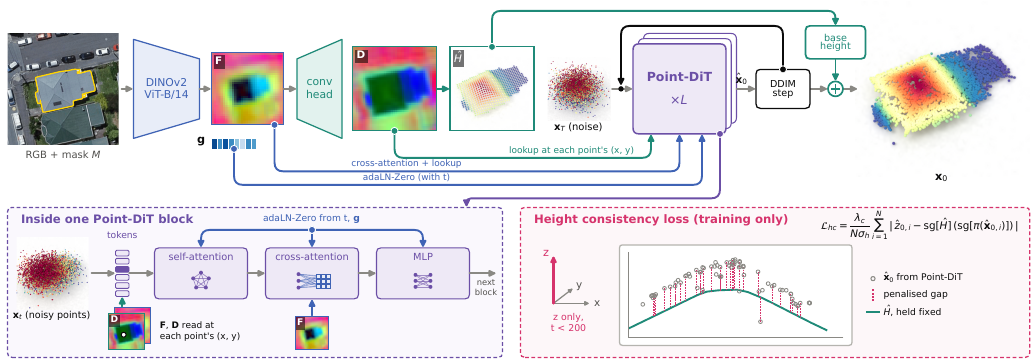}
  \caption{\textbf{Overview of \method}, with its outputs for one building. A
    fine-tuned DINOv2 maps the crop and mask $\xmask$ to tokens $\tokens$ and
    an embedding $\gemb$; a convolutional head upsamples $\tokens$ to features
    $\mathbf{D}$ and a 0.5\,m height map $\hmap$. The Point-DiT denoises
    $\mathbf{x}_T$, and a base height read from $\hmap$ places the cloud.
    Bottom: one of its $\nblocks$ blocks (left) and the height-consistency loss
    against a fixed $\hmap$ (right).}
  \label{fig:arch}
\end{figure*}

Given a nadir aerial crop $\ximg$ ($32 \times 32$\,m at 12.5\,cm GSD) and an aligned instance mask $\xmask$, \method reconstructs the 3D roof surface as a point cloud $\cloud \in \R^{\npts \times 3}$ ($\npts = 10{,}000$) in canonical metric coordinates (\cref{fig:arch}). So that tens of meters of building height do not drown decimeter relief, we decouple elevation~\cite{zhu2026foundations} into two pathways: a \textbf{convolutional upsampler} decodes denser features under metric height supervision, while a \textbf{Point Diffusion Transformer (Point-DiT)} models fine roof relief relative to a local base datum. A height-consistency loss ties the two together during training; at inference, the height map only places the generated relief at its absolute elevation.

\subsection{Image Encoder and Convolutional Upsampler}
\label{sec:method:encoder}

\paragraph{Encoder.} A DINOv2 ViT~\cite{oquab2024dinov2}, fine-tuned end to end to adapt foundation features to overhead geometry, encodes the crop at $1$\,m per patch. Features from intermediate layers are combined with the building mask and projected into spatial tokens $\tokens \in \R^{\dmodel \times 32 \times 32}$ and a global conditioning embedding $\gemb \in \R^{\dmodel}$, where $\dmodel$ matches the denoiser width.

\paragraph{Convolutional upsampler.} Rather than querying coarse $1$\,m patch tokens, a lightweight upsampler with pixel shuffle~\cite{shi2016real} decodes $\tokens$ into height-supervised 0.5\,m features $\mathbf{D}$ ($64 \times 64$), which condition the point denoiser and predict the metric height above ground $\hmap$ and the building occupancy $\occmap$. Unlike depth regressors, which predict at full image resolution, $\hmap$ is deliberately coarse: it captures the roof's overall elevation and leaves the fine relief to the denoiser.

\subsection{Point Diffusion Transformer}
\label{sec:method:denoiser}

The point denoiser is a DiT~\cite{peebles2023dit} operating directly on point coordinates as tokens:
\begin{equation}
  \mathbf{h}_i = W \mathbf{x}_i + \mathrm{PE}(\mathbf{x}_i)
    + \phi_F(\tokens[\proj(\mathbf{x}_i)])
    + \phi_D(\mathbf{D}[\proj(\mathbf{x}_i)]),
  \label{eq:token}
\end{equation}
where $\phi_F$ and $\phi_D$ are MLPs, $\mathrm{PE}$ is a multi-frequency sinusoidal positional encoding, $\proj$ is the orthographic projection onto $(x, y)$, and $[\cdot]$ denotes bilinear sampling.

The backbone stacks $\nblocks$ blocks of width $\dmodel$ with $\nheads$ attention heads. Each block applies full self-attention across all $\npts$ points, cross-attention to visual tokens $\tokens$, and an MLP, modulated by adaLN-Zero conditioning on diffusion timesteps and global embedding $\gemb$. The denoiser predicts velocity $\hat{\mathbf{v}}$ under $\mathbf{v}$-parameterization~\cite{salimans2022progressive}, with an auxiliary MLP predicting per-point surface normals during training.

\subsection{Training Objective}
\label{sec:method:training}

\paragraph{Diffusion target.} We diffuse horizontal coordinates scaled by a dataset-wide constant while isolating vertical relief relative to a base datum $\base$:
\begin{equation}
  \mathbf{x}_0 = \left(\frac{x}{\sxy},\ \frac{y}{\sxy},\ \frac{z - \base - \mur}{\sr}\right),
  \quad \base = Q_{0.05}(z),
  \label{eq:relief}
\end{equation}
where $Q_{0.05}(z)$ is the 5th percentile of reference heights (eave level), and $\sxy = 3.43$, $\mur = 1.10$ and $\sr = 1.45$\,m are fixed dataset-wide constants. Datum $\base$ is computed from ground truth and used only during training; the denoiser never receives or predicts it. We use $T = 1000$ steps with a linear schedule rescaled to zero terminal SNR~\cite{lin2024common}.

\paragraph{Dense height loss.} Target grid $H$ is rasterized on the fly as the maximum height in each 0.5\,m cell, with $V$ denoting occupied cells. Supervised by residual $r = \hmap - H$, the upsampler loss is:
\begin{equation}
  \begin{split}
    \mathcal{L}_{\mathrm{dense}} ={}&
    \frac{1}{|V|} \sum_{c \in V} |r(c)|
    + \frac{\lambda_g}{K} \sum_{k=0}^{K-1} \mathcal{L}_{\mathrm{grad}}\bigl(r^{(k)}\bigr) \\
    &+ \lambda_o \mathrm{BCE}(\occmap, V)
    + \lambda_s |\sigma_V(\hmap) - \sigma_V(H)|,
  \end{split}
  \label{eq:dense}
\end{equation}
where $\mathcal{L}_{\mathrm{grad}}$ penalizes multi-scale gradient errors~\cite{ranftl2022midas} across $K=4$ resolutions ($0.5$--$4$\,m) to enforce sharp slope transitions, and $\sigma_V$ is the standard deviation of a roof's heights over its occupied cells ($\lambda_g = 2.0$, $\lambda_o = 0.5$, $\lambda_s = 1$).

\paragraph{Height consistency.} Let $\hat{\mathbf{x}}_0$ be the clean points estimated from $\hat{\mathbf{v}}$ at step $t$, decoded to meters with the reference datum $\base$ (\cref{eq:relief}). For $t < t_c$, we pull the height of each point toward the height map at its position (\cref{fig:arch}, bottom right):
\begin{equation}
  \mathcal{L}_{\mathrm{hc}} = \frac{1}{N \sigma_h} \sum_{i=1}^{N} \bigl|\hat{z}_{0,i} - \mathrm{sg}[\hmap]\bigl(\mathrm{sg}[\proj(\hat{\mathbf{x}}_{0,i})]\bigr)\bigr|,
  \label{eq:hc}
\end{equation}
where $\mathrm{sg}$ is the stop-gradient, $\sigma_h$ the dataset-wide standard deviation of the datum, and $t_c = 200$. The stop-gradients make the map a teacher: the loss moves only the generated heights, and points cannot slide sideways onto matching cells. Comparing $\hat{z}_0$, decoded with $\base$, to the predicted $\hmap$ limits upsampler bias: $\hmap$ is a $1\times1$ projection of $\mathbf{D}$, which conditions the denoiser, so $\mathcal{L}_{\mathrm{hc}}$ keeps the generator consistent with its own conditioning, and a per-building offset absorbed into the relief cancels in \cref{eq:datum}. The last term of \cref{eq:dense} keeps the teacher from flattening the relief. Samples with dropped conditioning are excluded.

\paragraph{Total objective.} \method is optimized end to end via
\begin{equation}
    \mathcal{L} ={}\mathcal{L}_{\mathrm{diff}}
    + \lambda_n \mathcal{L}_{\mathrm{normal}} \\
    + \mathcal{L}_{\mathrm{dense}}
    + \lambda_p \mathcal{L}_{\mathrm{plane}}
    + \lambda_c \mathcal{L}_{\mathrm{hc}},
  \label{eq:loss}
\end{equation}
where $\mathcal{L}_{\mathrm{diff}}$ is the Min-SNR weighted velocity error ($\gamma = 5$)~\cite{hang2023efficient}, $\mathcal{L}_{\mathrm{normal}}$ is cosine error weighted by $0.1 + (1 - |n_z|)$ to prioritize sloped facets, and $\mathcal{L}_{\mathrm{plane}}$ fits local planes over 16 nearest neighbors on clean estimates $\hat{\mathbf{x}}_0$ at low noise ($t < 150$), with $\lambda_n = 0.2$ and $\lambda_p = \lambda_c = 1$. Conditioning is dropped with probability 0.1 for classifier-free guidance~\cite{ho2022classifierfree}.

\subsection{Inference}
\label{sec:method:sampling}

The Point-DiT generates relief only; its absolute elevation is read from the height map with a single number. With $\rho_i = \sr \tilde{z}_i + \mur$ the generated relief of point $i$ in meters, i.e., its height above the datum (\cref{eq:relief}), we estimate the datum $\basehat$ as the median vertical gap between the map and the relief at the points' horizontal positions:
\begin{equation}
  \basehat = \operatorname*{median}_i\bigl[\hmap(\proj(\mathbf{x}_i)) - \rho_i\bigr],
  \qquad z_i = \rho_i + \basehat,
  \label{eq:datum}
\end{equation}
and shift all points by it (\cref{fig:arch}, top right). The horizontal coordinates and the generated relief are left unchanged, so the map sets where the roof sits, not its shape.

\paragraph{Implementation details.}
Our default architecture uses a DINOv2 ViT-B/14 backbone and a Point-DiT of $\nblocks = 16$ blocks with width $\dmodel = 384$ and $\nheads = 6$ heads. We train for 250k steps with AdamW (learning rate $10^{-4}$ for the denoiser/upsampler, $10^{-5}$ for the unfrozen ViT, 6k warmup, cosine decay) with batch size 32 on 16 NVIDIA L40S GPUs, $b = 2$ per GPU. $\mathcal{L}_{\mathrm{plane}}$ and $\mathcal{L}_{\mathrm{hc}}$ average over the low-noise samples on each GPU, so their effective weights are 0.28 and 0.33 (derived in \cref{sec:supp:model:training}). We keep pairs with confidence $\ge 0.8$ (registration IoU discounted by the image--model time gap) and elevation $\le 30$\,m. \Cref{sec:supp:model} details every module.

\section{Experiments}
\label{sec:experiments}
\subsection{Experimental Setup}
\label{sec:exp:setup}
\begin{table*}[t]
  \centering
  \tighttable\renewcommand{\arraystretch}{0.8}
  \resizebox{\textwidth}{!}{\begin{tabular}{lcccccccc}
\toprule
 & \multicolumn{4}{c}{P1: \numcities cities} & \multicolumn{4}{c}{P2: held-out Cape Town} \\
\cmidrule(lr){2-5}\cmidrule(lr){6-9}
 & Height MAE (m) $\downarrow$ & F1@25\,cm $\uparrow$ & Orient. ($^\circ$) $\downarrow$ & KID $\downarrow$ & Height MAE (m) $\downarrow$ & F1@25\,cm $\uparrow$ & Orient. ($^\circ$) $\downarrow$ & KID $\downarrow$ \\
\midrule
HTC-DC Net~\cite{chen2023htcdc} & 0.71 & 0.645 & \csecond{5.0} & 59.5 & 1.07 \pgap{+0.32} & 0.590 \pgap{$-$0.139} & 6.70 \pgap{+0.84} & 90.1 \\
Depth Anything V2-B~\cite{yang2024depthanythingv2} & \cbest{0.64} & \csecond{0.682} & \csecond{5.0} & 225.3 & 1.09 \pgap{+0.92} & \csecond{0.696} \pgap{$-$0.133} & \csecond{5.96} \pgap{+1.21} & 241.5 \\
RS3DAda~\cite{song2024synrs3d} & 0.69 & 0.577 & 8.0 & 378.3 & \csecond{0.98} \pgap{+0.64} & 0.619 \pgap{$-$0.151} & 9.56 \pgap{+1.36} & 460.4 \\
Marigold V2~\cite{pavlovic2026marigoldv2} & 0.95 & 0.556 & 7.1 & 356.0 & 1.06 \pgap{+0.12} & 0.685 \pgap{$-$0.043} & 6.55 \pgap{$-$0.92} & 346.6 \\
\midrule
AIM2PC~\cite{turki2025aim2pc} & -- & 0.410 & 7.9 & \csecond{21.4} & -- & 0.503 \pgap{$-$0.030} & 8.25 \pgap{+0.89} & \csecond{29.9} \\
\oursrow \method & \csecond{0.66} & \cbest{0.705} & \cbest{3.3} & \cbest{2.6} & \cbest{0.90} \pgap{+0.51} & \cbest{0.703} \pgap{$-$0.141} & \cbest{4.35} \pgap{+1.13} & \cbest{3.9} \\
\bottomrule
\end{tabular}
}
  \caption{P1: \numtestrelief relief test roofs, \numcities cities. P2:
    \res{p2/n} roofs from \numheldoutregions Cape Town regions, trained without
    Cape Town; gray: cost of the unseen city, paired per building on P1's Cape
    Town roofs. AIM2PC has no absolute height (--). Best bold, second underlined.}
  \label{tab:leaderboard}
  \label{tab:p2}
\end{table*}

\begin{figure*}[t]
  \centering
  \includegraphics[width=\textwidth]{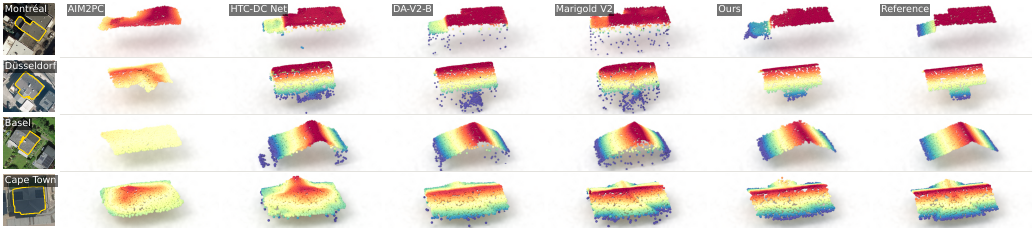}
  \caption{Qualitative comparison on four test roofs, one camera and height
    scale per row, each prediction at its F1 vertical shift. The rows favor
    \method: it is at or above its median F1 and gains most in orientation.
    Regressors round ridges and scatter points below the eaves; \method keeps
    planar facets and sharp ridges.}
  \label{fig:qualitative}
\end{figure*}

\begin{table}[t]
  \centering
  \tighttable
  \scalebox{0.65}{\begin{tabular}{llccc}
\toprule
Method & Trained on & F1 $\uparrow$ & EMD$\times 10^{3}$ $\downarrow$ & DCD $\downarrow$ \\
\midrule
PC$^2$~\cite{melaskyriazi2023pc2} & Ren~\etal & 0.484 & 3.10 & 0.730 \\
CCD-3DR~\cite{di2023ccd3dr} & Ren~\etal & 0.512 & 2.80 & 0.711 \\
AIM2PC~\cite{turki2025aim2pc} & Ren~\etal & 0.524 & 2.55 & 0.696 \\
GeoPriorPC~\cite{korny2026geopriorpc} & Ren~\etal & \cbest{0.754} & \cbest{1.31} & \cbest{0.598} \\
\oursrow \method & \dataset & 0.650 & 5.09 & 0.636 \\
\midrule
GeoPriorPC\alnmark & Ren~\etal & 0.769 & \cbest{1.37} & 0.589 \\
\oursrow {\method}\alnmark & \dataset & \cbest{0.880} & 2.30 & \cbest{0.523} \\
\bottomrule
\end{tabular}
}
  \caption{Zero-shot transfer to Ren~\etal~\cite{ren2021roof} on GeoPriorPC's
    test split; rows trained on Ren~\etal as published by GeoPriorPC.
    \alnmark: heights aligned to the dataset's constants. Best per block bold.}
  \label{tab:ren}
\end{table}

\begin{table*}[t]
  \centering
  \tighttable
  \resizebox{\textwidth}{!}{\begin{tabular}{lrrlccccccccccccccccccccc}
\toprule
 &  &  &  & \multicolumn{3}{c}{\grphead{A}{A}} & \multicolumn{3}{c}{\grphead{CGY}{CGY}} & \multicolumn{3}{c}{\grphead{MTL}{MTL}} & \multicolumn{3}{c}{\grphead{NRW}{NRW}} & \multicolumn{3}{c}{\grphead{CH}{CH}} & \multicolumn{3}{c}{\grphead{CPT}{CPT}} & \multicolumn{3}{c}{Mean} \\
\cmidrule(lr){5-7} \cmidrule(lr){8-10} \cmidrule(lr){11-13} \cmidrule(lr){14-16} \cmidrule(lr){17-19} \cmidrule(lr){20-22} \cmidrule(lr){23-25}
Run & Steps & Rows & Training & F1 $\uparrow$ & Or. $\downarrow$ & H. $\downarrow$ & F1 $\uparrow$ & Or. $\downarrow$ & H. $\downarrow$ & F1 $\uparrow$ & Or. $\downarrow$ & H. $\downarrow$ & F1 $\uparrow$ & Or. $\downarrow$ & H. $\downarrow$ & F1 $\uparrow$ & Or. $\downarrow$ & H. $\downarrow$ & F1 $\uparrow$ & Or. $\downarrow$ & H. $\downarrow$ & F1 $\uparrow$ & Or. $\downarrow$ & H. $\downarrow$ \\
\midrule
R1 & 80k & 40{,}000 & \grpdot{A}\nogrpdot\nogrpdot\nogrpdot\nogrpdot\nogrpdot & \grpcell{A}{\cbest{0.667}} & \grpcell{A}{\cbest{3.97}} & \grpcell{A}{\cbest{0.71}} & 0.521 & 5.31 & 0.64 & 0.626 & 3.17 & 5.54 & 0.395 & 9.47 & 1.61 & 0.405 & 6.68 & 3.00 & 0.557 & 5.01 & 1.19 & 0.485 & 6.84 & 1.90 \\
R2 & 80k & 40{,}000 & \grpdot{A}\grpdot{CGY}\grpdot{MTL}\nogrpdot\nogrpdot\nogrpdot & \grpcell{A}{\csecond{0.637}} & \grpcell{A}{\csecond{4.22}} & \grpcell{A}{\csecond{0.72}} & \grpcell{CGY}{\cbest{0.845}} & \grpcell{CGY}{\csecond{2.19}} & \grpcell{CGY}{\cbest{0.44}} & \grpcell{MTL}{\cbest{0.743}} & \grpcell{MTL}{\cbest{2.46}} & \grpcell{MTL}{\cbest{0.82}} & 0.427 & 6.23 & 2.59 & 0.445 & 5.60 & \csecond{1.75} & 0.553 & 5.02 & 1.43 & 0.537 & 5.04 & 1.72 \\
R3 & 80k & 40{,}000 & \grpdot{A}\grpdot{CGY}\grpdot{MTL}\grpdot{NRW}\grpdot{CH}\nogrpdot & \grpcell{A}{0.611} & \grpcell{A}{4.44} & \grpcell{A}{0.74} & \grpcell{CGY}{0.818} & \grpcell{CGY}{2.26} & \grpcell{CGY}{\csecond{0.47}} & \grpcell{MTL}{0.724} & \grpcell{MTL}{\csecond{2.74}} & \grpcell{MTL}{\csecond{0.87}} & \grpcell{NRW}{\cbest{0.570}} & \grpcell{NRW}{\cbest{4.19}} & \grpcell{NRW}{\cbest{0.98}} & \grpcell{CH}{\cbest{0.598}} & \grpcell{CH}{\cbest{3.61}} & \grpcell{CH}{\cbest{1.15}} & \csecond{0.605} & \csecond{4.52} & \csecond{1.03} & \cbest{0.618} & \csecond{3.88} & \cbest{0.92} \\
R4 & 80k & 40{,}000 & \grpdot{A}\grpdot{CGY}\grpdot{MTL}\grpdot{NRW}\nogrpdot\grpdot{CPT} & \grpcell{A}{0.632} & \grpcell{A}{4.28} & \grpcell{A}{\csecond{0.72}} & \grpcell{CGY}{\csecond{0.829}} & \grpcell{CGY}{\cbest{2.17}} & \grpcell{CGY}{\csecond{0.47}} & \grpcell{MTL}{\csecond{0.729}} & \grpcell{MTL}{2.75} & \grpcell{MTL}{0.89} & \grpcell{NRW}{\csecond{0.551}} & \grpcell{NRW}{\csecond{4.27}} & \grpcell{NRW}{\csecond{1.00}} & \csecond{0.500} & \csecond{4.06} & 2.00 & \grpcell{CPT}{\cbest{0.708}} & \grpcell{CPT}{\cbest{3.51}} & \grpcell{CPT}{\cbest{0.41}} & \csecond{0.607} & \cbest{3.87} & \csecond{1.01} \\
\midrule
R1$^\prime$ & 160k & 90{,}645 & \grpdot{A}\nogrpdot\nogrpdot\nogrpdot\nogrpdot\nogrpdot & \grpcell{A}{\csecond{0.665}} & \grpcell{A}{\csecond{3.87}} & \grpcell{A}{\csecond{0.68}} & 0.507 & 5.59 & 0.61 & 0.628 & 3.11 & 5.08 & 0.410 & 8.74 & 1.55 & 0.414 & 6.40 & 2.91 & 0.562 & 4.83 & 1.13 & 0.492 & 6.48 & 1.81 \\
R3$^\prime$ & 160k & 90{,}645 & \grpdot{A}\grpdot{CGY}\grpdot{MTL}\grpdot{NRW}\grpdot{CH}\nogrpdot & \grpcell{A}{0.641} & \grpcell{A}{4.09} & \grpcell{A}{0.70} & \grpcell{CGY}{\csecond{0.840}} & \grpcell{CGY}{\csecond{2.04}} & \grpcell{CGY}{\csecond{0.42}} & \grpcell{MTL}{\cbest{0.737}} & \grpcell{MTL}{\cbest{2.58}} & \grpcell{MTL}{\csecond{0.79}} & \grpcell{NRW}{\csecond{0.596}} & \grpcell{NRW}{\csecond{3.96}} & \grpcell{NRW}{\csecond{0.87}} & \grpcell{CH}{\csecond{0.623}} & \grpcell{CH}{\cbest{3.37}} & \grpcell{CH}{\csecond{1.04}} & \csecond{0.602} & \csecond{4.52} & \csecond{0.96} & \csecond{0.641} & \csecond{3.65} & \csecond{0.83} \\
R5 & 160k & 336{,}209 & \grpdot{A}\grpdot{CGY}\grpdot{MTL}\grpdot{NRW}\grpdot{CH}\nogrpdot & \grpcell{A}{\cbest{0.693}} & \grpcell{A}{\cbest{3.84}} & \grpcell{A}{\cbest{0.60}} & \grpcell{CGY}{\cbest{0.901}} & \grpcell{CGY}{\cbest{1.90}} & \grpcell{CGY}{\cbest{0.38}} & \grpcell{MTL}{\csecond{0.736}} & \grpcell{MTL}{\csecond{2.96}} & \grpcell{MTL}{\cbest{0.73}} & \grpcell{NRW}{\cbest{0.635}} & \grpcell{NRW}{\cbest{3.63}} & \grpcell{NRW}{\cbest{0.70}} & \grpcell{CH}{\cbest{0.635}} & \grpcell{CH}{\csecond{3.54}} & \grpcell{CH}{\cbest{0.88}} & \cbest{0.682} & \cbest{3.70} & \cbest{0.73} & \cbest{0.679} & \cbest{3.46} & \cbest{0.69} \\
\bottomrule
\end{tabular}
}
  \caption{City diversity and data scale (smaller model, depth 8, width 256;
    \cref{sec:exp:diversity}). Groups by inter-city similarity (\cref{sec:supp:similarity}): A =
    Edmonton, Wellington; CGY = Calgary; MTL = Montr\'eal; NRW = 5 German
    cities; CH = Basel, Zurich; CPT = Cape Town. Tinted: training groups. R1,
    R3, R1$^\prime$, R3$^\prime$: means of two seeds. Best bold, second
    underlined, per step count.}
  \label{tab:diversity}
\end{table*}

\begin{table}[t]
  \centering
  \tighttable
  \resizebox{\columnwidth}{!}{\begin{tabular}{lcccc}
\toprule
 & Height MAE (m) $\downarrow$ & F1@25\,cm $\uparrow$ & Orient. ($^\circ$) $\downarrow$ & KID $\downarrow$ \\
\midrule
\multicolumn{5}{l}{\textit{(a) Components: smaller model, 60k steps}} \\
Fine-tuned DINOv2-S$^\dagger$ & 0.99 & 0.362 & 9.1 & 84.9 \\
$+$ conv.\ upsampler & 0.75 & 0.490 & 6.3 & 23.6 \\
$+$ ViT-B encoder & 0.70 & 0.516 & 6.1 & 25.0 \\
$+$ multi-scale gradient loss & 0.68 & 0.549 & 5.5 & 19.4 \\
$+$ plane loss & 0.73 & 0.518 & 5.1 & 22.4 \\
$+$ height-consistency loss & 0.73 & 0.635 & 3.9 & 13.9 \\
\midrule
\multicolumn{5}{l}{\textit{(b) Height source: final model, 250k steps}} \\
Height map only & 0.66 & 0.710 & 5.3 & 80.7 \\
\method w/o height consistency & 0.67 & 0.631 & 3.8 & 6.7 \\
\method (full) & 0.66 & 0.705 & 3.3 & 2.6 \\
\bottomrule
\end{tabular}
}
  \caption{%
    Ablations on P1. (a) Components, smaller model (depth 8, width 256, 60k
    steps); each row adds one. $^\dagger$Heights from an MLP head on $\gemb$.
    (b) Height source, final model (250k steps).
  }
  \label{tab:ablations}
\end{table}

We compare with two representation classes, all trained on \dataset:
(1)~\textit{Metric height regressors} (\cref{sec:supp:exp:baselines}): HTC-DC Net~\cite{chen2023htcdc}, RS3DAda~\cite{song2024synrs3d} (DINOv2 ViT-L), and fine-tuned foundation models Depth Anything V2-B~\cite{yang2024depthanythingv2} and Marigold V2~\cite{pavlovic2026marigoldv2} (diffusion transformer adapted as a dense predictor). On mask-centered crops, their loss sees only the target roof and a 2\,m ground collar, with neighboring buildings masked out. Raster predictions are converted to 10{,}000 surface points with the reference sampler, inside the input mask where the method itself predicts at least 1\,m above ground.
(2)~\textit{Point diffusion} (\cref{sec:supp:exp:aim2pc}): AIM2PC~\cite{turki2025aim2pc}, retrained with its network unchanged. As AIM2PC diffuses scale-normalized coordinates without metric elevation, we place its prediction at the input mask's centroid and score it only on placement-independent metrics (F1@25\,cm at its best vertical shift, orientation, KID). For \method, we use a single seed, 100 DDIM steps and a guidance scale of 1.5. Across five seeds, the standard deviation of F1 is \res{seeds/std/f1} and that of the orientation error \res{seeds/std/orient}$^\circ$; at 100 steps, \method takes \res{steps/100/time}\,s per building on one \res{steps/gpu}, against \res{steps/dav2/time}--\res{steps/htcdc/time}\,s for the raster regressors, and 50 steps give the same accuracy in half the time (timings and seeds in \cref{sec:supp:exp:cost}).
\subsection{Comparison on All Cities}
\label{sec:exp:p1}

As shown in \cref{tab:leaderboard}, \method achieves the best F1@25\,cm (\res{leaderboard/ours/f1}) and orientation error of all methods across the twelve cities, with a height MAE comparable to Depth Anything V2-B~\cite{yang2024depthanythingv2} (\res{leaderboard/ours/height}\,m vs.\ \res{leaderboard/dav2/height}\,m; per city in \cref{sec:supp:exp:percity}).

The primary advantage of point diffusion is structural fidelity (\cref{fig:qualitative}; further roofs from eleven cities in \cref{sec:supp:exp:qualitative}). \method reduces orientation error to \res{leaderboard/ours/orient}$^\circ$, improving by over $1.3^\circ$ against regressors whose continuous fields round eaves and ridges. This sharpness also shows in KID: \method achieves \res{leaderboard/ours/kid}, an order of magnitude below rasters (\res{leaderboard/htcdc/kid}--\res{leaderboard/rs3dada/kid}), which introduce artificial slopes at building boundaries. Unscaled point diffusion (AIM2PC) reaches only \res{leaderboard/aim2pc/f1} F1 and predicts no metric elevation.

\subsection{Transfer to an Unseen City}
\label{sec:exp:p2}

\Cref{tab:p2} evaluates zero-shot transfer with Cape Town withheld from training (\cref{sec:benchmark:protocols}). \method achieves the lowest height MAE (\res{p2/ours/height}\,m) and orientation error (\res{p2/ours/orient}$^\circ$), while tying Depth Anything V2-B on F1 (\res{p2/ours/f1} vs.\ \res{p2/dav2/f1}).

The cost of the unseen city reveals that most of the height-predicting models incur similar F1 drops (\res{p2/dav2/f1-gap} to \res{p2/rs3dada/f1-gap}), indicating that transfer degradation stems primarily from regional architectural shifts rather than model capacity. \method nonetheless keeps the lowest height and orientation errors on the unseen city.
\subsection{Zero-Shot Transfer to \texorpdfstring{Ren~\etal}{Ren et al.}}
\label{sec:exp:ren}

We evaluate cross-dataset transfer on Ren~\etal~\cite{ren2021roof}, unseen New Zealand cities, on the test split of GeoPriorPC~\cite{korny2026geopriorpc} (\cref{tab:ren}). At native scale (top), \method falls behind the models trained on Ren~\etal, which we attribute largely to the dataset's height convention: every roof is synthesized with constant body and relief heights (\res{ren/const/body}\,px and \res{ren/const/relief}\,px), which supervised models can learn. We therefore map every method's heights onto this convention with one rule that reads only the predicted cloud and its input mask, akin to the scale alignment of zero-shot depth evaluation~\cite{ranftl2022midas} but without test references (\alnmark; full rule in \cref{sec:supp:exp:ren}). Once aligned (bottom), zero-shot \method is competitive with the in-domain GeoPriorPC\alnmark: it is better on F1 (\res{ren/full/orthodit_hr_aligned/f1} vs.\ \res{ren/full/geopriorpc_aligned/f1}) and DCD but worse on EMD. Walls and base dominate these whole-building scores; on the roof's top surface alone, the two are statistically tied. As the alignment uses the dataset's height constants, these results concern roof geometry, not metric height. We read them as evidence that geometry learned on \dataset transfers once the target height convention is matched, not as a replacement for in-domain training.

\subsection{City Diversity and Data Scale}
\label{sec:exp:diversity}
To decouple geographic diversity from sample volume, we train compact models under controlled settings (\cref{tab:diversity}). At fixed budgets of \res{c3v2/R1/rows} rows and \res{c3v2/R1/steps} steps, R1--R3 vary city groups from one to five (excluding Cape Town), while R4 swaps Switzerland for Cape Town. At \res{c3v2/R5/steps} steps, R1$^\prime$ and R3$^\prime$ repeat R1 and R3 on \res{c3v2/R1-91k/rows} rows, and R5 uses all \res{c3v2/R5/rows} instances of R3's groups.
\textbf{Diversity drives generalization.}
Broader geographic groups aid unseen cities unevenly: Cape Town improves only when all five groups are present (F1 \res{c3v2_f1/R1/CPT} vs.\ \res{c3v2_f1/R3/CPT}). Exposure dictates performance: omitting a group degrades its F1 (Switzerland: \res{c3v2_f1/R3/CH} $\to$ \res{c3v2_f1/R4/CH}), and R5 yields a higher Cape Town height error than R4 which observed it (\res{c3v2_height/R5/CPT} vs.\ \res{c3v2_height/R4/CPT}\,m). Regional exposure is thus vital for unseen height estimation.
\textbf{Diversity outweighs raw volume.}
Even with increased rows and steps, R1$^\prime$ trails R3 on unseen Cape Town (F1 \res{c3v2_f1/R1-91k/CPT} vs.\ \res{c3v2_f1/R3/CPT}) and twelve-city mean (\res{c3v2_f1/R1-91k/mean} vs.\ \res{c3v2_f1/R3/mean}). Volume accelerates performance once diversity is established: R5 achieves the highest overall scores, reaching a Cape Town F1 of \res{c3v2_f1/R5/CPT}.

\subsection{Ablation Studies}
\label{sec:exp:ablation}
\textbf{Model components.}
\Cref{tab:ablations}a evaluates architectural additions over a baseline regressing datums from $\gemb$ via an MLP head (\cref{sec:supp:model:ablation}). The height-supervised upsampler yields the largest gain (height MAE \res{ablation_components_v2/D/height} $\to$ \res{ablation_components_v2/upsampler/height}\,m, F1@25\,cm \res{ablation_components_v2/D/f1} $\to$ \res{ablation_components_v2/upsampler/f1}), while ViT-B with multi-scale gradient loss enhances all geometric metrics. Adding $\mathcal{L}_{\mathrm{plane}}$ sharpens facets (\res{ablation_components_v2/normal/orient}$^\circ$) at the expense of F1, height, and KID; however, $\mathcal{L}_{\mathrm{hc}}$ recovers and exceeds that F1 (\res{ablation_components_v2/hcons/f1}), while reducing orientation error to \res{ablation_components_v2/hcons/orient}$^\circ$ and KID to \res{ablation_components_v2/hcons/kid}.
\textbf{Height source.}
\Cref{tab:ablations}b isolates the height map from the denoiser at full scale. Lifted directly to points like the regressors (\cref{sec:exp:setup}), $\hmap$ matches \method in height and F1@25\,cm but retains raster orientation error (\res{height_source/map/orient}$^\circ$ vs.\ \res{height_source/full/orient}$^\circ$) and KID (\res{height_source/map/kid} vs.\ \res{height_source/full/kid}): the map localizes the roof, whereas the denoiser defines its geometry. Removing $\mathcal{L}_{\mathrm{hc}}$ preserves height error but degrades F1@25\,cm (\res{height_source/no-hcons/f1}), orientation (\res{height_source/no-hcons/orient}$^\circ$), and KID (\res{height_source/no-hcons/kid}). Since both follow the same datum rule (\cref{eq:datum}), performance hinges on the structural relief learned under $\mathcal{L}_{\mathrm{hc}}$. Height error alone would thus miss what the denoiser adds: its gain lies in facet orientation and realism.

\subsection{Generative Capacity}
\label{sec:exp:generative}
Unlike depth and height estimators in \cref{tab:leaderboard} that map images to a single height raster, \method learns a full distribution over roof point clouds, which may extend it to completion or denoising. After briefly fine-tuning the final model while selectively dropping conditioning inputs (\cref{sec:supp:exp:generative}), it synthesizes roofs from a few known points without image context, using footprints, point outlines, or no mask (\cref{tab:genpoints}, \cref{fig:generative}). From a 32-point outline, samples achieve F1@25\,cm of \res{genpoints/outline/f1-32} and orientation error of \res{genpoints/outline/orient-32}$^\circ$, improving to \res{genpoints/outline/f1-128} and \res{genpoints/outline/orient-128}$^\circ$ with 128 points; even mask-free 128 points yield an F1@25\,cm of \res{genpoints/none/f1-128}. Samples converge where constrained by known points and diverge where unconstrained: with 32 points, sample spread is \res{genpoints/outline/spread-near-32}\,m within 2\,m of a reference point and \res{genpoints/outline/spread-far-32}\,m further away. This behavior suggests that \method could serve as a spatial prior for roof completion, which we leave to future work.

\begin{table}[t]
  \centering
  \tighttable
  \resizebox{\columnwidth}{!}{\begin{tabular}{lcccccc}
\toprule
 & \multicolumn{3}{c}{32 points} & \multicolumn{3}{c}{128 points} \\
\cmidrule(lr){2-4}\cmidrule(lr){5-7}
Mask & F1$\uparrow$ & Or.$\downarrow$ & Spread & F1$\uparrow$ & Or.$\downarrow$ & Spread \\
\midrule
Footprint & 0.591 & 7.1 & 0.27 & 0.808 & 4.8 & 0.17 \\
Outline of the points & 0.581 & 7.0 & 0.24 & 0.820 & 4.6 & 0.17 \\
None & 0.380 & 8.6 & 0.71 & 0.532 & 6.3 & 0.59 \\
\bottomrule
\end{tabular}
}
  \caption{\method without the image, from 32 or 128 known roof points, by mask: F1@25\,cm, orientation error (Or., $^\circ$) and spread between the four samples of a building (m). 360 test buildings, macro over cities.}
  \label{tab:genpoints}
\end{table}

\begin{figure}[t]
  \centering
  \includegraphics[width=\columnwidth]{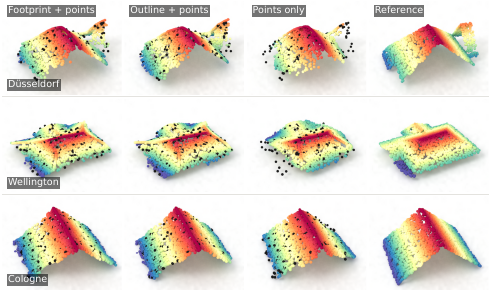}
  \caption{\method without the image, from 128 known roof points: with the footprint as the mask, with the outline of the points as the mask, from the points alone, and the reference. Each panel is the best of four samples. Black points represent the known points.}
  \label{fig:generative}
\end{figure}

\section{Conclusion}
\label{sec:conclusion}

We introduced \dataset, pairing nadir orthophotos with registered, metric roof surfaces for \numbuildings buildings across \numcities cities, alongside a benchmark that separately evaluates height, shape, roof form, and realism across seen and unseen cities. We also proposed \method, a metric point diffusion model that outperforms all height-regressor baselines on F1@25\,cm and orientation error at comparable height accuracy, while achieving the lowest height and orientation errors on the held-out city. A preliminary experiment further suggests that \method can be extended to generative tasks such as roof completion and potentially denoising. Scaling across cities improves unseen-city generalization more than adding buildings, making \dataset's geographic breadth its primary asset. We will release \dataset (release plan and licenses in \cref{sec:supp:sources}), the benchmark, and \method's code and weights.

\paragraph{Limitations.}
Two reference discrepancies remain beyond 2D planar registration. First, some municipal LoD2 meshes terminate at the wall line and omit eave overhangs visible in the imagery, penalizing predictions that recover them. Second, off-nadir tilt in standard orthophotos makes elevated roofs lean from their footprints; planar registration aligns the displaced roof but cannot undo the distortion. We quantify both on synthetic renders (Sec.~\ref{sec:supp:eaves_ortho}) rather than alter the meshes, and leave their correction to future work.

\section*{LLM Usage Statement}
During the preparation of this work, the authors used Claude (Anthropic) and Gemini (Google) models. The affected parts are: (i) code for data curation, training, and evaluation, which underlies the dataset (Sec.~3), the method (Sec.~4), and all experiments (Sec.~5 and the supplementary); (ii) help running experiments; (iii) discussion of ideas for the method and experimental design; (iv) language editing of all sections; and (v) critical reading of drafts. All scientific claims, mathematical formulations, experimental analyses, and final text were manually verified, reviewed, and finalized by the authors, who take full responsibility for the contents of this paper.

{
    \small
    \bibliographystyle{ieeenat_fullname}
    \bibliography{refs}
}

\fi
\end{document}